\documentclass[10pt,twocolumn,letterpaper]{article}

\PassOptionsToPackage{table}{xcolor}
\usepackage[pagenumbers]{cvpr}

\newcommand{\paragrapht}[1]{\noindent\textbf{#1}}
\newcommand{\ours}{ManyUp\xspace}

\usepackage{cuted}
\usepackage{booktabs,graphicx,amssymb,multirow,pifont}

\definecolor{tabfirst}{HTML}{C4C5E6}
\definecolor{tabsecond}{HTML}{E6E7F4}
\newcommand{\fst}{\cellcolor{tabfirst}}
\newcommand{\snd}{\cellcolor{tabsecond}}
\newcommand{\rg}[1]{\textcolor{gray}{#1}}

\definecolor{cvprblue}{rgb}{0.21,0.49,0.74}
\usepackage[pagebackref,breaklinks,colorlinks,allcolors=cvprblue]{hyperref}

\def\confName{CVPR}
\def\confYear{2027}

\title{ManyUp: Multi-View Any Feature Upsampling}

\author{
  Hyeonseo Yu\textsuperscript{*} \quad
  Hyunah Ko\textsuperscript{*} \quad
  Mungyeom Kim\textsuperscript{*} \quad
  Jaewoo Jung \quad
  Honggyu An \\
  Minseop Kwak \quad
  Jisang Han \quad
  Yeji Choi \quad
  Minkyeong Jeon \quad
  Seungryong Kim\textsuperscript{\textdagger} \\[10pt]
  KAIST AI \\
  {\tt \url{https://cvlab-kaist.github.io/ManyUp}}
}

\begin{document}
\maketitle
\begin{strip}
  \vspace{-40pt}
  \centering
  \includegraphics[width=\linewidth]{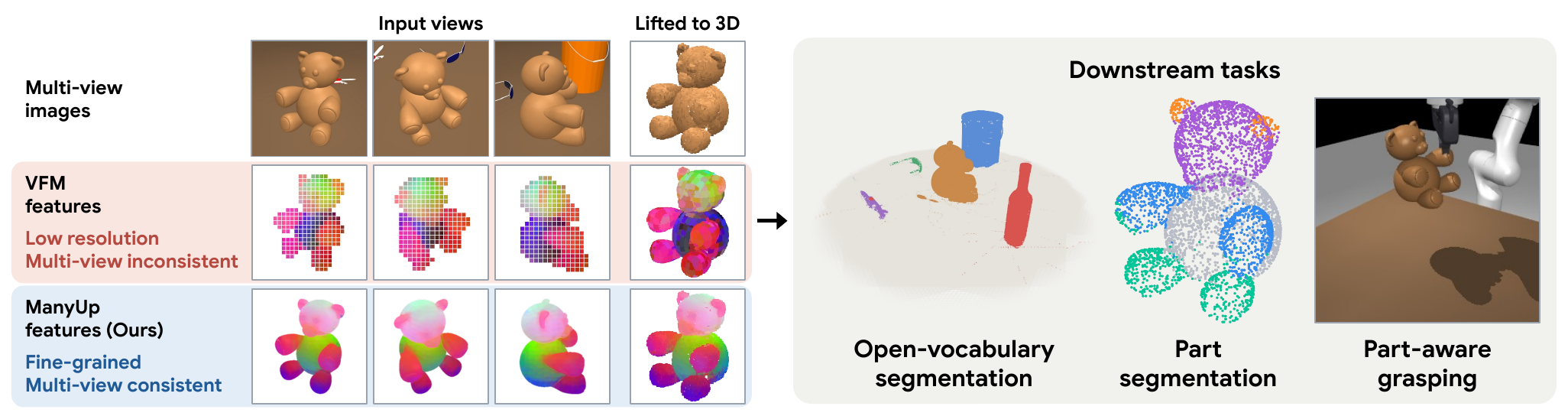}
  \vspace{-20pt}
  \captionsetup{hypcap=false}
  \captionof{figure}{\textbf{Teaser.} 2D visual foundation models (VFMs)~\cite{dong2023maskclip, tschannen2025siglip, oquab2023dinov2, simeoni2025dinov3} produce low-resolution and view-inconsistent features. \textbf{ManyUp} jointly upsamples and aggregates multi-view features from any frozen VFM in a single feed-forward pass, yielding fine-grained, view-consistent representations. These representations can be readily applied to downstream 3D tasks such as open-vocabulary segmentation, part segmentation, and part-aware grasping.}
  \label{fig:teaser}
\end{strip}

\begingroup
  \renewcommand{\thefootnote}{\fnsymbol{footnote}}
  \footnotetext[1]{Equal contribution.}
  \footnotetext[2]{Corresponding author.}
\endgroup

\begin{abstract}
Lifting 2D features from pretrained visual foundation models (VFMs) onto reconstructed 3D geometry is a compelling paradigm for open-world 3D scene understanding, yet it faces two tightly coupled challenges: coarse patch resolution and cross-view inconsistency.
Existing approaches address these issues in isolation.
We introduce \textbf{\ours{}} (\textbf{M}ulti-view \textbf{Any} Feature \textbf{Up}sampling), a feature-agnostic framework that jointly upsamples and aggregates multi-view features from any frozen VFM in a single feed-forward pass.
Learning correspondences implicitly via all-to-all cross-view attention scales poorly to dense pixel queries and tends to overfit to a specific backbone.
Instead, we use dense 3D pointmaps readily available from geometric foundation models as an explicit geometric bridge across views.
Specifically, \ours{} extends the local 2D window attention to a multi-view 3D neighborhood, in which each high-resolution pixel query attends to its $K$ nearest 3D patches across all views.
Trained once, \ours{} generalizes zero-shot to unseen VFMs while preserving their native feature spaces.
Across 2D and 3D tasks including open-vocabulary segmentation, mask transfer, part segmentation, part-aware grasping, and robot manipulation policy learning, \ours{} consistently outperforms prior upsampling and lifting baselines, and matches or surpasses recent self-supervised 3D foundation models under 3D linear probing.
\end{abstract}
\section{Introduction}
\label{sec:intro}

\begin{figure*}[t]
  \centering
  \includegraphics[width=\linewidth]{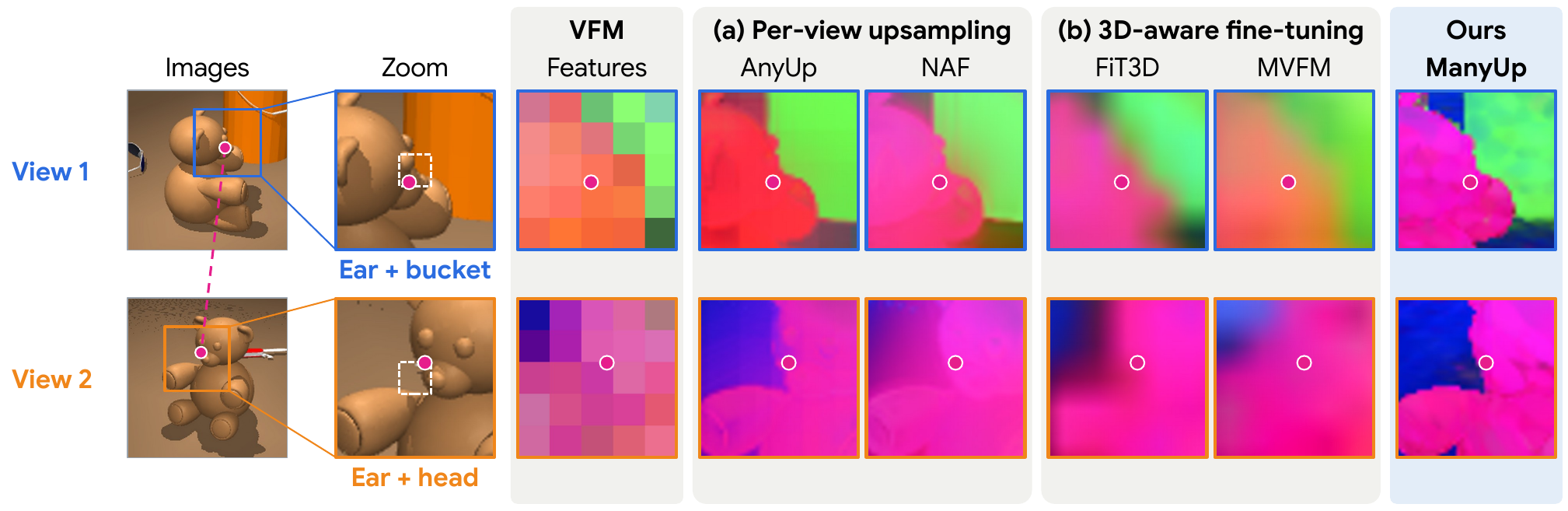}
  \vspace{-20pt}
  \caption{\textbf{Limitations of existing approaches.} \textcolor{red}{Red} dots mark corresponding points near object boundaries across views. (a) Methods that upsample each view independently (AnyUp~\cite{wimmer2026anyup}, NAF~\cite{chambon2026naf}) capture fine details in each region, but break multi-view consistency, where the features at corresponding points differ between views. (b) 3D-aware encoders~\cite{yue2024improving, segre2026multi} increase feature similarity at corresponding points, but their features remain blurry around boundaries and fail to separate fine details.}
  \label{fig:limitations}\vspace{-10pt}
\end{figure*}

3D scene understanding from multi-view images is a longstanding goal in computer vision, enabling applications in autonomous driving~\cite{behley2019semantickitti}, augmented reality~\cite{baruch2021arkitscenes}, and robotic manipulation~\cite{wilcox2025adapt3r}. As individual images often capture only partial observations, holistic scene understanding typically proceeds in two stages: recovering the underlying 3D geometry and endowing it with rich semantic representations. 

While advances in feed-forward geometric foundation models like VGGT~\cite{wang2025vggt} and Depth Anything 3~\cite{lin2025depth} make it possible to obtain dense, pixel-aligned 3D pointmaps directly from unposed multi-view images, learning generalizable semantic representations directly in 3D remains bottlenecked mostly due to the limited scalability of 3D scan data~\cite{man2024lexicon3d}. To bridge this gap, the standard paradigm is to lift 2D features from pretrained visual foundation models (VFMs), such as CLIP~\cite{radford2021learning}, SigLIP~\cite{zhai2023sigmoid}, and DINOv2/v3~\cite{oquab2023dinov2,simeoni2025dinov3}, onto the reconstructed 3D point clouds~\cite{knaebel2026dino, lee2025cf, peng2023openscene}. Trained on web-scale 2D image and image-text corpora without requiring 3D annotations, these VFMs capture rich, transferable semantic priors that support a wide range of downstream tasks~\cite{el2024probing,dong2023maskclip}.

Despite their strong semantic priors, directly lifting pretrained VFM features to multi-view 3D scenes exposes a fundamental mismatch between dense 3D geometry and patch-level 2D features, introducing two challenges: \textbf{\textit{coarse spatial resolution}} and \textbf{\textit{cross-view inconsistency}}. First, VFMs often encode images on coarse patch grids (e.g., $14 \times 14$ or $16 \times 16$ pixels per token), where a single patch token often spans multiple distinct objects or thin boundaries. When lifted to fine-grained 3D point clouds, spatially distinct 3D structures within the same patch inherit identical, over-smoothed features. Second, because VFMs process each image independently, features corresponding to the exact same 3D surface often vary across viewpoints due to changes in camera perspective, occlusion, and illumination~\cite{yue2024improving}, leading to noisy and conflicting representations when aggregated in 3D.

We observe that while these two challenges are tightly coupled and should be addressed jointly, existing approaches have only tackled them independently~\cite{fu2024featup, huang2025loftup, yue2024improving, you2025multiview}. On one hand, feature-agnostic upsamplers such as AnyUp~\cite{wimmer2026anyup} and NAF~\cite{chambon2026naf} recover pixel-level spatial details from coarse VFM tokens while preserving their pretrained semantic space. However, because they operate strictly on single images, applying them to multi-view scenes requires upsampling each view independently, which ignores complementary multi-view observations and amplifies cross-view discrepancies (Fig.~\ref{fig:limitations}-(a)). On the other hand, 3D-aware encoders such as FiT3D~\cite{yue2024improving} and MVFM~\cite{segre2026multi} adapt 2D backbones to enforce cross-view consistency by increasing the similarity of corresponding features. Yet, operating at the coarse patch level forces entire patches that share only partial 3D overlap to become similar, blurring object boundaries and causing the transformed features to drift away from the VFM's original semantic space (Fig.~\ref{fig:limitations}-(b)).

In this work, we argue that spatial upsampling and cross-view aggregation are synergistic and should be solved simultaneously: resolving fine-grained pixel boundaries disambiguates which exact 3D surfaces correspond across views, while aggregating multi-view observations provides complementary cues to sharpen local details. Building on this insight, we introduce \textbf{ManyUp} (\textbf{M}ulti-view \textbf{Any} Feature \textbf{Up}sampling), a lightweight, feature-agnostic framework that jointly upsamples and aggregates multi-view VFM features in a single feed-forward pass. Revisiting the local query-key attention formulation of AnyUp~\cite{wimmer2026anyup}, we elevate the upsampling operation from a 2D intra-image neighborhood to a 3D multi-view neighborhood. Specifically, high-resolution target queries attend not only to local patches within the same view, but also to patch tokens across all views simultaneously.

Crucially, rather than relying on costly all-to-all multi-view attention to implicitly learn cross-view correspondences from scratch as in prior alignment networks~\cite{segre2026multi}, we directly exploit the 3D pointmaps from off-the-shelf GFMs as an explicit geometric guide. Specifically, for each high-resolution target query pixel, we use the pointmap coordinates to restrict cross-attention solely to the $K$-nearest patch tokens in 3D space across all views. We then guide the attention weights with two complementary geometric cues from the pointmaps: relative 3D position, injected via \textit{3D Rotary Positional Embeddings (3D RoPE)} between the query point and each patch centroid, and \textit{3D patch extent}, modeled via the 3D covariance of points within each patch to favor compact surface patches over those straddling depth boundaries. This pointmap-driven formulation substantially reduces computational overhead by pruning irrelevant cross-view tokens, accurately resolves fine 3D object boundaries across views, and seamlessly preserves AnyUp's feature-agnostic architecture.

Without per-backbone fine-tuning, \ours{} serves as a general-purpose, zero-shot multi-view upsampler for arbitrary frozen VFMs. Because \ours{} outputs pixel-dense, view-consistent feature maps, the resulting features can be evaluated directly on 2D multi-view tasks or seamlessly lifted onto 3D point clouds without coarse-to-fine resolution mismatches. In 2D, \ours{} consistently outperforms single-view upsamplers and multi-view feature baselines on open-vocabulary semantic segmentation, multi-view mask transfer, and cross-view correspondence. When lifted to 3D across diverse downstream tasks, including 3D part segmentation, part-aware grasping, and robot manipulation policy learning, our representations yield substantial gains over prior feature lifting schemes. Most notably, under 3D linear probing on ScanNet200~\cite{rozenberszki2022language} and ScanNet++~\cite{yeshwanth2023scannet++}, \ours{}'s lifted 2D features achieve competitive or superior performance compared to recent self-supervised 3D point cloud foundation models~\cite{wu2025sonata, zhang2026concerto, zhang2026utonia}, demonstrating its effectiveness in unlocking a wide range of 3D applications from existing 2D foundation models.

\section{Related work}
\label{sec:related_work}

\paragrapht{3D representation learning and feature lifting.}
Generalizable 3D representations are typically acquired either by pretraining directly on 3D point clouds or by lifting 2D visual foundation models (VFMs)~\cite{radford2021learning,zhai2023sigmoid,oquab2023dinov2,simeoni2025dinov3} into 3D. Native 3D encoders such as Sonata~\cite{wu2025sonata}, Concerto~\cite{zhang2026concerto}, and Utonia~\cite{zhang2026utonia} learn point transformers via self-distillation on curated 3D scans (with Concerto and Utonia further distilling 2D VFM features), yet remain bounded by 3D dataset scale and lack native language alignment. Conversely, 2D-to-3D feature lifting transfers web-scale VFM priors into 3D for open-vocabulary scene/part understanding~\cite{peng2023openscene, jatavallabhula2023conceptfusion, garosi20253d, liu2023partslip} and manipulation~\cite{wilcox2025adapt3r, shen2023distilled} by pooling back-projected per-view features (OpenScene~\cite{peng2023openscene}, ConceptFusion~\cite{jatavallabhula2023conceptfusion}, COPS~\cite{garosi20253d}), distilling features into per-scene radiance fields~\cite{kobayashi2022decomposing,zhou2024feature}, or regressing 3D Gaussian features in a feed-forward pass (LSM~\cite{fan2024large}, C3G~\cite{an2026learning}). However, projection- and field-based pipelines aggregate independently extracted per-view features in 3D, whereas feed-forward lifters require VFM-specific training. \ours{} instead performs geometry-guided cross-view aggregation during upsampling across arbitrary VFMs, seamlessly supporting both direct 2D multi-view tasks and 3D feature-lifting pipelines.

\paragrapht{3D-aware foundation features.}
Because 2D VFMs (e.g., CLIP~\cite{radford2021learning}, SigLIP~\cite{zhai2023sigmoid}, DINOv2/v3~\cite{oquab2023dinov2,simeoni2025dinov3}) are trained on single images, their patch representations suffer from cross-view inconsistency under viewpoint changes and occlusions~\cite{el2024probing,yue2024improving}. To address this problem, several prior works attempt to instill 3D awareness into the backbone. FiT3D~\cite{yue2024improving} distills scene-optimized 3D Gaussian features into 2D encoders, You~\etal~\cite{you2025multiview} fine-tune backbones for multi-view equivariance, and MVFM~\cite{segre2026multi} inserts pose-conditioned cross-view attention adapters. Yet, modifying or adapting the encoder requires per-backbone training, risks drifting from the original VFM embedding space, and still outputs coarse patch-level tokens. \ours{} instead keeps the VFM frozen and enforces cross-view consistency at pixel resolution during upsampling, better preserving the native feature space.

\paragrapht{Feature upsampling.}
To recover pixel-level detail from coarse VFM patch grids, learned upsamplers such as FeatUp~\cite{fu2024featup}, LoftUp~\cite{huang2025loftup}, and JAFAR~\cite{couairon2026jafar} improve upon classical non-parametric guided filtering~\cite{kopf2007joint,he2012guided} using high-resolution RGB guidance, while AnyUp~\cite{wimmer2026anyup}, NAF~\cite{chambon2026naf}, and PixelUp~\cite{singh2026pixelup} further generalize across arbitrary VFM backbones with a single feature-agnostic model. However, all existing upsamplers process each image independently, ignoring multi-view cues and offering limited gains over standard interpolation when lifted to 3D~\cite{xiao2026spectral}. To bridge this gap, \ours{} generalizes feature-agnostic upsampling to process multiple views jointly, integrating cross-view aggregation directly into the upsampling process.
\begin{figure*}[t]
  \centering
  \includegraphics[width=\linewidth]{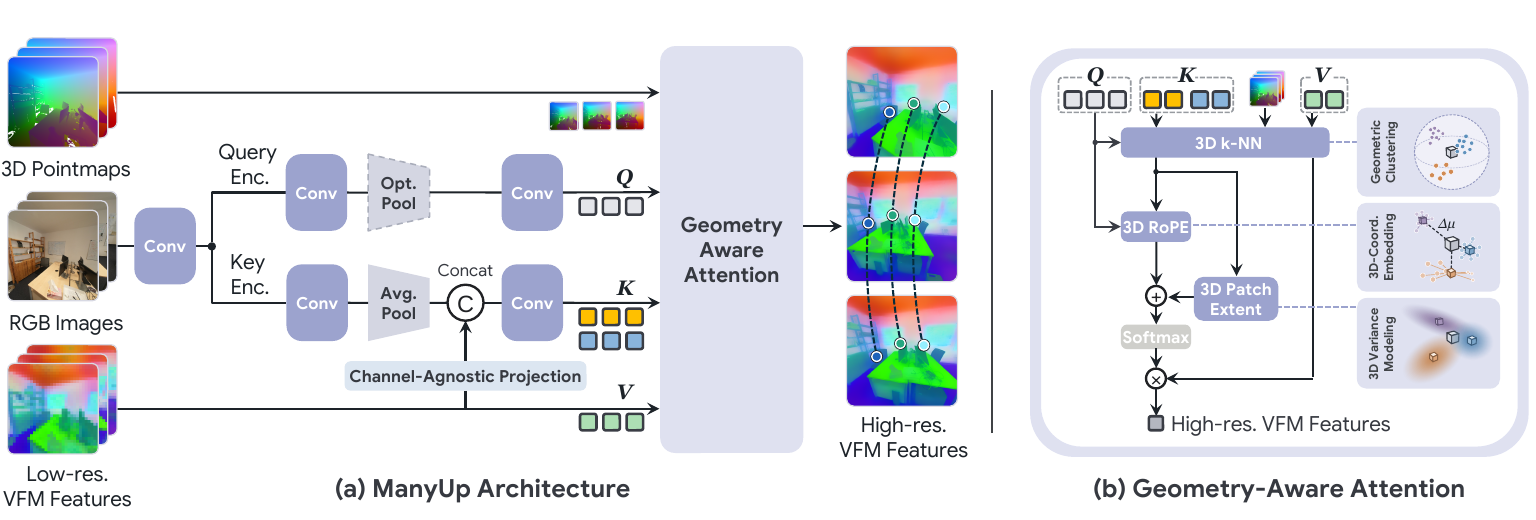}
  \vspace{-20pt}
  \caption{\textbf{Architecture overview.}
(a)~Given multi-view RGB images, low-resolution VFM features, and 3D pointmaps, \ours{} encodes the RGB images into pixel-level queries, fuses RGB and projected VFM features into patch-level keys, and uses the raw VFM tokens directly as values. Each pixel-level query then attends over the patch-level keys to aggregate its corresponding VFM features.
(b)~Since each query must aggregate features across multiple views, we retrieve its $K$ nearest patches in 3D space using the pointmaps, and employ 3D RoPE and 3D variance modeling so that the query attends to the corresponding multi-view features.}
  \label{fig:architecture}
  \vspace{-10pt}
\end{figure*}

\section{Methodology}
\label{sec:method}
We introduce \ours{}, a lightweight, feature-agnostic framework that jointly upsamples and aggregates low-resolution features from any frozen VFM across multiple views of a scene.
We first revisit single-view feature-agnostic upsampling~(\textbf{\S~\ref{sec:preliminary}}) and formulate the multi-view feature upsampling problem~(\textbf{\S~\ref{sec:problem}}).
We then describe our architecture~(\textbf{\S~\ref{sec:architecture}}) and finally present our training objectives~(\textbf{\S~\ref{sec:training}}).
The overall architecture is illustrated in Fig.~\ref{fig:architecture}.

\subsection{Preliminary: Single-view feature upsampling}
\label{sec:preliminary}
Given a high-resolution RGB image $I \in \mathbb{R}^{H \times W \times 3}$ and a frozen pretrained vision encoder $\mathcal{E}(\cdot)$, extracting features yields a coarse, patch-level feature map \mbox{$p := \mathcal{E}(I) \in \mathbb{R}^{h \times w \times c}$}, where $h = H/s$ and $w = W/s$ for a patch stride $s$, and $c$ denotes the feature dimension specific to $\mathcal{E}(\cdot)$. The goal of single-view feature upsampling~\cite{fu2024featup,huang2025loftup,wimmer2026anyup,chambon2026naf} is to learn an upsampler $f_{\text{single}}$ that recovers a pixel-dense feature map \mbox{$q := f_{\text{single}}(p, I) \in \mathbb{R}^{H \times W \times c}$} while preserving the semantics of the original feature space.

To generalize across arbitrary encoders $\mathcal{E}(\cdot)$ with varying channel dimensions $c$, AnyUp~\cite{wimmer2026anyup} formulates upsampling as a local window cross-attention operation over the raw VFM features. Specifically, using lightweight convolutional stems and a channel-agnostic projection layer, AnyUp extracts pixel-level query features $Q \in \mathbb{R}^{H \times W \times d}$ from $I$ and patch-level key features $K \in \mathbb{R}^{h \times w \times d}$ from the downsampled image and $p$, where $d$ is a fixed internal hidden dimension independent of $c$. Let \mbox{$u \in \{1, \dots, H\} \times \{1, \dots, W\}$} index a high-resolution pixel coordinate and \mbox{$v \in \{1, \dots, h\} \times \{1, \dots, w\}$} index a coarse patch on the low-resolution grid (each covering an $s \times s$ pixel block). For each query pixel $u$, the upsampled feature $q(u) \in \mathbb{R}^c$ is computed by attending over a local 2D spatial window $\mathcal{N}_{\text{2D}}(u)$ of surrounding coarse patches $v$ while using the unprocessed VFM patch tokens $p(v)$ directly as values, i.e., $q(u) = \sum_{v \in \mathcal{N}_{\text{2D}}(u)} \alpha_{u,v} \, p(v)$, with attention weights:
\begin{equation}
    \alpha_{u,v} = \operatorname{softmax}_{v \in \mathcal{N}_{\text{2D}}(u)} \left( \frac{\phi(Q(u), u)^\top \phi(K(v), v)}{\sqrt{d}} \right),
    \label{eq:anyup}
\end{equation}
where $\phi(\cdot, \cdot)$ denotes 2D relative positional encoding~\cite{su2024roformer}.

\subsection{Multi-view feature upsampling}
\label{sec:problem}
Extending feature upsampling to multi-view scenes, we consider a set of $N$ RGB images $\{I_i \in \mathbb{R}^{H \times W \times 3}\}_{i=1}^N$ observing a 3D scene and their corresponding low-resolution VFM feature maps $\{p_i := \mathcal{E}(I_i) \in \mathbb{R}^{h \times w \times c}\}_{i=1}^N$. Rather than upsampling each view $i$ in isolation via $f_{\text{single}}(p_i, I_i)$, which ignores complementary observations from other viewpoints and fails to enforce cross-view consistency, our goal is to learn a single feature-agnostic multi-view upsampler $f_{\text{multi}}$ that jointly processes all $N$ views:
\begin{equation}
    \{q_i\}_{i=1}^N = f_{\text{multi}}\big(\{p_i\}_{i=1}^N, \, \{I_i\}_{i=1}^N\big), \quad q_i \in \mathbb{R}^{H \times W \times c}.
    \label{eq:manyup_task}
\end{equation}
Specifically, $f_{\text{multi}}$ aims to recover pixel-dense feature maps $\{q_i\}_{i=1}^N$ that are both spatially sharp and consistent across views for any pixels observing the same 3D surface, while remaining within the pretrained feature space of $\mathcal{E}(\cdot)$ across arbitrary channel dimensions $c$.

\subsection{Architecture}
\label{sec:architecture}
\paragrapht{Bridging views via off-the-shelf 3D pointmaps.}
To realize $f_{\text{multi}}$ in Eq.~\eqref{eq:manyup_task}, each target query pixel $(i, u)$ must aggregate patch features not only from its own view $i$, but also from corresponding regions across all other views. In single-view upsampling (Eq.~\eqref{eq:anyup}), candidate patches $v$ are easily selected using a local 2D window $\mathcal{N}_{\text{2D}}(u)$ because pixel queries and patch keys share the same 2D image grid. Across multiple views, however, 2D coordinates no longer share a common reference frame and provide no direct correspondence. 

To bypass this issue, prior multi-view adapters~\cite{segre2026multi} often apply all-to-all cross-view attention to implicitly learn correspondences from scratch. However, while all-to-all attention is feasible at the coarse patch grid ($h \times w$), we observe that scaling it to dense pixel-level queries ($H \times W$) quickly becomes computationally prohibitive, severely restricting the number of input views and output resolution. Furthermore, training an upsampler to implicitly discover cross-view correspondences often becomes backbone-specific, restricting general utilization. Instead, we observe that recent feed-forward geometric foundation models (GFMs) such as VGGT-$\Omega$~\cite{wang2026vggt} already excel at robustly estimating dense, pixel-aligned 3D pointmaps $\{X_i \in \mathbb{R}^{H \times W \times 3}\}_{i=1}^N$ and confidence maps $\{\omega_i \in \mathbb{R}^{H \times W}\}_{i=1}^N$ directly from unposed images. Rather than re-learning cross-view correspondence within the upsampler, we introduce a more efficient and effective approach of directly leveraging these predicted 3D pointmaps from off-the-shelf GFMs as an explicit geometric bridge across views.

\paragrapht{Pointmap-guided 3D neighborhood aggregation.}
To connect fine-grained pixel queries $(i, u)$ with coarse patch keys $(j, v)$ across views using $\{X_i\}_{i=1}^N$, we first map both into the shared 3D coordinate space. 
After jointly normalizing the pointmaps to a canonical scene center and scale, each high-resolution query pixel $(i, u)$ maps directly to a single 3D coordinate $x_{i,u} = X_i(u) \in \mathbb{R}^3$. 
Because each coarse patch $(j, v)$ in view $j$ covers an $s \times s$ block of pixels, we summarize its 3D location by the confidence-weighted 3D centroid $\mu_{j,v} \in \mathbb{R}^3$ of the pixels within patch $v$. 
We then generalize the intra-view 2D window $\mathcal{N}_{\text{2D}}(u)$ to a multi-view 3D neighborhood $\mathcal{N}_{\text{3D}}(i, u)$.
This neighborhood is defined as the set of up to $K$ patches $(j, v)$ across all $N$ views (including view $i$) whose 3D centroids $\mu_{j,v}$ are closest in Euclidean distance to the centroid of the coarse patch containing query pixel $(i, u)$.
Using the unprocessed VFM tokens $p_j(v)$ as values, the upsampled feature $q_i(u) \in \mathbb{R}^c$ is computed as a unified cross-view weighted average:
\begin{align}
    q_i(u) &= \sum_{(j, v) \in \mathcal{N}_{\text{3D}}(i, u)} \alpha_{(i,u),(j,v)} \, p_j(v), \label{eq:joint} \\
    \alpha_{(i,u),(j,v)} &= \operatorname*{softmax}_{(j, v) \in \mathcal{N}_{\text{3D}}(i, u)} \ell_{(i,u),(j,v)}, \label{eq:alpha}
\end{align}
where $\ell_{(i,u),(j,v)}$ is the geometry-aware attention logit between query $(i, u)$ and key patch $(j, v)$, which we detail next. 

Jointly normalizing attention weights via a single softmax across views allows candidate patches from all viewpoints to directly contribute according to their visual and geometric affinity, naturally prioritizing views that capture the target 3D surface at closer range, finer spatial resolution, or without occlusion. At the same time, pruning attention to the $K$-nearest 3D patches keeps the per-query attention cost bounded regardless of the total number of views, while aggregating raw VFM tokens $p_j(v)$ directly preserves the native feature space of $\mathcal{E}(\cdot)$ without value projection.

\paragrapht{Geometry-aware attention logits.} Once the $K$ candidate patches in $\mathcal{N}_{\text{3D}}(i, u)$ are identified, the attention logits $\ell_{(i,u),(j,v)}$ determine how strongly each patch contributes to the target pixel $(i, u)$. 
In single-view upsampling (Eq.~\eqref{eq:anyup}), spatial affinity is measured on a regular 2D pixel grid via 2D positional encodings, while boundary disambiguation relies purely on RGB appearance. 
When extending upsampling to multiple views in 3D, however, 2D grid coordinates are no longer shared across cameras, and relying on visual similarity alone fails to resolve complex 3D surface layouts. 
To make the attention mechanism explicitly aware of fine-grained 3D geometry, we leverage the normalized pointmaps to inject two complementary geometric cues into $\ell_{(i,u),(j,v)}$: \textit{relative 3D position} and \textit{3D patch extent}.

First, we apply 3D rotary positional embeddings (3D RoPE) to each query $Q_i(u)$ and key $K_j(v)$ using their 3D positions $x_{i,u}$ and $\mu_{j,v}$, allowing queries and keys from arbitrary viewpoints to measure spatial affinity directly from their relative 3D positions.
Second, $\mu_{j,v}$ gives only the mean 3D location of a key patch, and a single center point cannot capture how the patch's 3D points are distributed.
When a key patch lies entirely on a single surface, its 3D points are tightly clustered around $\mu_{j,v}$; when it straddles an object boundary, however, its points spread across multiple objects or depths.
To account for this \textit{3D patch extent}, we model the 3D points of each key patch as a Gaussian $\mathcal{N}(\mu_{j,v}, \Sigma_{j,v})$ and use its covariance $\Sigma_{j,v}$ to form a geometric bias $b_{\text{ext}}$ that reflects how well the query point $x_{i,u}$ falls within the patch's 3D distribution:
\begin{equation}
    \ell_{(i,u),(j,v)} = s_{\text{RoPE}}\big(Q_i(u), K_j(v)\big) + b_{\text{ext}}\big(x_{i,u}, \mu_{j,v}, \Sigma_{j,v}\big),
\label{eq:logit}
\end{equation}
where $s_{\text{RoPE}}$ denotes the 3D RoPE-modulated similarity, and $b_{\text{ext}}$ acts as a spatial prior that favors tightly clustered patches lying on the same surface as $x_{i,u}$ while penalizing boundary patches spread across multiple objects.

\begin{table*}[t]
    \centering
    \caption{\textbf{Multi-view 2D open-vocabulary semantic segmentation on ScanNet~\cite{dai2017scannet} and Replica~\cite{straub2019replica}.}
    We evaluate upsampled LSeg~\cite{li2022language} and PixelCLIP~\cite{shin2024towards} features across 4 and 16 input views. Darker and lighter shading indicate the best and second-best ranked results, respectively. $^*$Single-view VFM inference on each input view, left unranked. $^\dagger$Methods trained with instance-level supervision, shown in \rg{grey} for reference.}
    \label{tab:open_vocab_merged}
    \vspace{-5pt}
    \setlength{\tabcolsep}{4.5pt}
    \resizebox{\textwidth}{!}{%
    \begin{tabular}{lc|cccc|cccc||cccc|cccc}
        \toprule
        \multirow{4}{*}{Methods}
        & \multirow{4}{*}{\shortstack{Feed\\Forward}}
        & \multicolumn{8}{c||}{\textbf{ScanNet}}
        & \multicolumn{8}{c}{\textbf{Replica}} \\
        \cmidrule(lr){3-10} \cmidrule(lr){11-18}
        & & \multicolumn{4}{c|}{LSeg} & \multicolumn{4}{c||}{PixelCLIP}
          & \multicolumn{4}{c|}{LSeg} & \multicolumn{4}{c}{PixelCLIP} \\
        & & \multicolumn{2}{c}{4 views} & \multicolumn{2}{c|}{16 views}
          & \multicolumn{2}{c}{4 views} & \multicolumn{2}{c||}{16 views}
          & \multicolumn{2}{c}{4 views} & \multicolumn{2}{c|}{16 views}
          & \multicolumn{2}{c}{4 views} & \multicolumn{2}{c}{16 views} \\
        & & mIoU$\uparrow$ & Acc$\uparrow$ & mIoU$\uparrow$ & Acc$\uparrow$
          & mIoU$\uparrow$ & Acc$\uparrow$ & mIoU$\uparrow$ & Acc$\uparrow$
          & mIoU$\uparrow$ & Acc$\uparrow$ & mIoU$\uparrow$ & Acc$\uparrow$
          & mIoU$\uparrow$ & Acc$\uparrow$ & mIoU$\uparrow$ & Acc$\uparrow$ \\[1pt]
        \midrule
        \rg{IGGT$^\dagger$}~\cite{li2025iggt} & \rg{\ding{51}}
            & \rg{51.65} & \rg{76.84} & \rg{42.31} & \rg{67.62}
            & \rg{46.98} & \rg{82.29} & \rg{41.47} & \rg{76.35}
            & \rg{60.42} & \rg{82.02} & \rg{58.49} & \rg{77.56}
            & \rg{62.21} & \rg{83.13} & \rg{59.80} & \rg{79.51} \\
        \midrule
        LSeg~\cite{li2022language} / PixelCLIP~\cite{shin2024towards}$^*$ & --
            & 53.88 & 80.76 & 53.88 & 80.76
            & 39.62 & 82.71 & 39.62 & 82.71
            & 62.81 & 88.56 & 62.81 & 88.56
            & 59.53 & 86.60 & 59.53 & 86.60 \\
        \midrule
        NeRF-DFF~\cite{kobayashi2022decomposing} & \ding{55}
            & \snd 53.95 & 80.45 & \snd 52.59 & 79.01
            & 42.94 & 82.80 & 44.05 & \snd 80.91
            & 59.97 & 88.39 & 58.71 & 87.52
            & 62.56 & \snd 88.70 & \snd 62.93 & \snd 88.22 \\
        Feature-3DGS~\cite{zhou2024feature} & \ding{55}
            & 40.41 & \snd 80.72 & 42.19 & \snd 81.27
            & 25.76 & 79.81 & 25.75 & 80.68
            & 60.49 & \snd 88.84 & \snd 62.55 & \snd 90.13
            & 54.01 & 85.36 & 54.51 & 85.83 \\
        \midrule
        C3G~\cite{an2026learning} & \ding{51}
            & 52.10 & 78.71 & 46.14 & 73.24
            & \fst 50.60 & \snd 85.84 & \snd 46.73 & 80.44
            & \snd 61.38 & 86.77 & 58.19 & 83.97
            & \snd 62.67 & 87.78 & 60.40 & 84.57 \\
        \textbf{ManyUp (Ours)} & \ding{51}
            & \fst 55.30 & \fst 81.39 & \fst 56.07 & \fst 81.80
            & \snd 50.31 & \fst 86.45 & \fst 51.75 & \fst 87.06
            & \fst 67.25 & \fst 90.44 & \fst 68.48 & \fst 91.05
            & \fst 67.93 & \fst 90.07 & \fst 70.92 & \fst 91.07 \\
        \bottomrule
    \end{tabular}}
    \vspace{-10pt}
\end{table*}

\subsection{Training}
\label{sec:training} 
We train \ours{} using two complementary objectives, cross-view consistency and local-crop supervision, while keeping both the VFM encoder $\mathcal{E}(\cdot)$ and the pointmaps fixed. 
Both objectives measure feature discrepancy via a distance function $\mathcal{D}(\cdot, \cdot)$ that combines cosine distance with a normalized squared error~\cite{wimmer2026anyup, couairon2026jafar, yang2024denoising}.

\paragrapht{Cross-view consistency.}
To ensure that different viewpoints observing the same 3D surface yield consistent representations, we use the input pointmaps to identify a set $\mathcal{C}$ of mutually visible corresponding pixel pairs $\big((i, u), (j, u')\big)$ across views $i \neq j$, and minimize:
\begin{equation}
    \mathcal{L}_{\text{cons}} = \frac{1}{|\mathcal{C}|} \sum_{((i, u), (j, u')) \in \mathcal{C}} \mathcal{D}\Big(q_i(u), \, \operatorname{sg}\big[q_j(u')\big]\Big),
    \label{eq:cons}
\end{equation}
where $\operatorname{sg}[\cdot]$ denotes the stop-gradient operator and $\mathcal{C}$ includes symmetric pairs in both directions. 
Features $q_i(u)$ and $q_j(u')$ are bilinearly interpolated at continuous reprojected coordinates, enforcing cross-view alignment directly at the fine output resolution rather than the coarse patch grid.

\paragrapht{Local-crop supervision.}
To prevent cross-view aggregation from over-smoothing features or drifting away from the VFM's original semantic space, we regularize the outputs via local-crop supervision~\cite{wimmer2026anyup}. 
For each view $i$, we pass high-resolution random image crops through $\mathcal{E}(\cdot)$ to obtain pseudo-ground-truth VFM features at the target output resolution, and define $\mathcal{L}_{\text{crop}}$ as the average distance $\mathcal{D}$ between our upsampled features and the crop targets over the corresponding region.

\paragrapht{Total loss.}
We optimize the combined objective $\mathcal{L} = \lambda_{\text{cons}} \mathcal{L}_{\text{cons}} + \lambda_{\text{crop}} \mathcal{L}_{\text{crop}}$. 
To train a single encoder-agnostic model, each training iteration randomly samples one frozen VFM $\mathcal{E}(\cdot)$ from a diverse pool of backbones, enabling zero-shot generalization to unseen encoders at inference time.
\section{Experiments}
\label{sec:experiments}
After training, \ours{} outputs pixel-level dense, view-consistent feature maps across input views, which can be used directly in 2D or lifted to 3D via the input pointmaps. We first evaluate \ours{}'s upsampled feature maps in 2D~(\textbf{\S~\ref{sec:eval2d}}), then lift them to 3D point clouds and evaluate on various 3D downstream applications~(\textbf{\S~\ref{sec:eval3d}}), and finally analyze representation properties, including the complementary effect of joint upsampling and multi-view aggregation~(\textbf{\S~\ref{sec:feat_props}}).

\subsection{Experimental setup}
\label{sec:exp_setup}
\paragrapht{Implementation details.}
\ours{} contains only 0.88M parameters and is trained from scratch on roughly 13k multi-view scenes from ScanNet++~\cite{yeshwanth2023scannet++}, Hypersim~\cite{roberts2021hypersim}, CO3Dv2~\cite{reizenstein2021common}, DL3DV~\cite{ling2024dl3dv}, BlendedMVS~\cite{yao2020blendedmvs}, and Objaverse~\cite{deitke2023objaverse}. Each iteration samples $N \in \{2, \dots, 12\}$ views (total batch size 48 at $512 \times 512$) and randomly selects one frozen VFM $\mathcal{E}(\cdot)$ from five backbones: DINOv3 ViT-H+/16~\cite{simeoni2025dinov3}, DINOv2 ViT-S/14 (reg)~\cite{oquab2023dinov2,darcet2024vision}, CLIP ViT-B/16~\cite{radford2021learning}, SigLIP~2 ViT-B/16~\cite{tschannen2025siglip}, and PixelCLIP ViT-B/16~\cite{shin2024towards}. By default, pointmaps $X_i$ are predicted in a single feed-forward pass by VGGT-$\Omega$~\cite{wang2026vggt}, and we use a 3D neighborhood size of $K=2048$ patches for cross-view attention. Output feature maps $q_i$ are supervised at $2\times$ the patch grid resolution using AdamW~\cite{loshchilov2017decoupled} ($\text{lr}=3\times 10^{-4}$, $\lambda_{\text{cons}}=0.3$, $\lambda_{\text{crop}}=0.1$) for 20k iterations. Further training and evaluation details are provided in \textbf{\S~\ref{sec:supp_impl}} and \textbf{\S~\ref{sec:supp_protocol}}.

\paragrapht{Baselines and protocol.}
Using a single frozen \ours{} checkpoint across downstream evaluations, we compare against: (1)~\textit{per-view upsamplers} applied independently to each view before 3D view-averaging, including bilinear/bicubic interpolation, AnyUp~\cite{wimmer2026anyup}, and NAF~\cite{chambon2026naf}; (2)~\textit{3D-aware encoders} FiT3D~\cite{yue2024improving} and MVFM~\cite{segre2026multi} evaluated with their official DINOv2 ViT-S/14 weights; and (3)~\textit{task-specific 3D baselines}, including 3D feature fields~\cite{kobayashi2022decomposing,zhou2024feature} and feed-forward 3D methods~\cite{an2026learning,li2025iggt} (\textbf{\S~\ref{sec:eval2d}}), as well as self-supervised 3D point encoders~\cite{wu2025sonata,zhang2026concerto,zhang2026utonia} (\textbf{\S~\ref{sec:linprobe_3d}}). 

\subsection{Evaluation on 2D multi-view features}
\label{sec:eval2d}

\paragrapht{Open-vocabulary semantic segmentation.}
We first evaluate upsampled features directly in 2D on multi-view open-vocabulary semantic segmentation across ScanNet~\cite{dai2017scannet} and Replica~\cite{straub2019replica}, following the evaluation protocol of C3G~\cite{an2026learning}. Using VGGT-$\Omega$~\cite{wang2026vggt} pointmaps at $256 \times 256$ resolution, we upsample frozen features from LSeg~\cite{li2022language} and PixelCLIP~\cite{shin2024towards}, comparing against the base 2D encoders, per-scene optimized 3D feature fields (NeRF-DFF~\cite{kobayashi2022decomposing}, Feature-3DGS~\cite{zhou2024feature}), and feed-forward 3D methods (C3G~\cite{an2026learning}, IGGT~\cite{li2025iggt}).

As shown in Tab.~\ref{tab:open_vocab_merged}, \ours{} consistently outperforms the base 2D encoders and even the per-scene optimized NeRF-DFF and Feature-3DGS across all settings. Whereas prior feed-forward methods (C3G and IGGT) generally degrade as the number of views increases, \ours{} improves with additional views, achieving the best 16-view mIoU across all datasets and backbones. Notably, despite never seeing LSeg during training, \ours{} generalizes zero-shot and outperforms C3G, which is trained specifically on LSeg features, while seamlessly supporting PixelCLIP without backbone-specific retraining, demonstrating its ability to perform multi-view upsampling in a feature-agnostic manner.

\begin{table*}[t]
    \centering
    \caption{\textbf{Multi-view mask transfer on SPIn-NeRF~\cite{mirzaei2023spin}.}
    Mean target-view IoU (\%) across eight scenes.
    \emph{Tokens} uses the native token grid, \emph{Geometry only} directly reprojects the reference mask, and \rg{grey} rows denote unranked full-scene or task-trained references.
    $^\dagger$Unseen during \ours{} training. $^\ddagger$MVFM~\cite{segre2026multi} with COLMAP poses.}
    \label{tab:supp_spin_mask}
    \vspace{-5pt}
    \begin{minipage}[t]{0.50\textwidth}
        \centering
        \footnotesize
        \textbf{(a) Upsamplers across six encoders (mIoU$\uparrow$, \%)}\\[3pt]
        \setlength{\tabcolsep}{3.5pt}
        \resizebox{\linewidth}{!}{%
        \begin{tabular}{l|cccc|c}
            \toprule
            Encoder & Tokens & Bilinear & AnyUp & \textbf{\ours{}} & MVFM$^\ddagger$ \\
            \midrule
            SAM ViT-B$^\dagger$
                & 81.0 & \snd 90.1 & 89.0 & \fst 92.6 & 88.1 \\
            SAM ViT-H$^\dagger$
                & 83.5 & \snd 91.9 & 91.3 & \fst 93.6 & -- \\
            SAM 2.1 Hiera-L$^\dagger$
                & 86.7 & \snd 93.0 & 91.8 & \fst 95.4 & -- \\
            DINOv2 ViT-S/14 (reg)
                & 77.5 & 88.4 & \snd 91.8 & \fst 94.5 & 90.4 \\
            DINOv2 ViT-g/14 (reg)$^\dagger$
                & 76.9 & 86.2 & \snd 89.5 & \fst 93.9 & -- \\
            DINOv3 ViT-H+/16
                & 84.6 & 90.8 & \snd 91.1 & \fst 94.3 & -- \\
            \bottomrule
        \end{tabular}%
        }
    \end{minipage}\hfill
    \begin{minipage}[t]{0.48\textwidth}
        \centering
        \footnotesize
        \textbf{(b) Comparison with other methods (mIoU$\uparrow$, \%)}\\[3pt]
        \setlength{\tabcolsep}{3.5pt}
        \resizebox{\linewidth}{!}{%
        \begin{tabular}{l|ccc|c}
            \toprule
            Method & Views & Task tr. & Opt. & mIoU$\uparrow$ \\
            \midrule
            Geometry only (VGGT-$\Omega$)
                & 2 & -- & -- & 66.6 \\
            MVFM (DINOv2-S/14)$^\ddagger$
                & 2 & -- & -- & 90.4 \\
            \textbf{\ours{} + DINOv3 ViT-H+}
                & 2 & -- & -- & \snd 94.3 \\
            \textbf{\ours{} + SAM 2.1 Hiera-L}
                & 2 & -- & -- & \fst 95.4 \\
            \midrule
            \rg{LUDVIG (3DGS + DINOv2-g)~\cite{marrie2025ludvig}}
                & \rg{all} & \rg{--} & \rg{\checkmark} & \rg{94.9} \\
            \rg{SAM 2.1-L Video (mask)~\cite{ravi2025sam}}
                & \rg{2} & \rg{\checkmark} & \rg{--} & \rg{97.1} \\
            \rg{SAM 2.1-L Video (mask)~\cite{ravi2025sam}}
                & \rg{all} & \rg{\checkmark} & \rg{--} & \rg{96.8} \\
            \bottomrule
        \end{tabular}%
        }
    \end{minipage}
    \vspace{-5pt}
\end{table*}
\begin{table*}[t]
  \centering
    \caption{\textbf{Linear probing on 3D semantic and part segmentation.}
    A linear probe is trained on frozen per-voxel features from each method; 3D encoders are evaluated with and without test-time augmentation (TTA).
    \ours{} uses ground-truth (GT) or VGGT-$\Omega$~\cite{wang2026vggt} pointmaps for upsampling before lifting.}
    \label{tab:linprobe_3d}
    \vspace{-5pt}
    \setlength{\tabcolsep}{8pt}
    \resizebox{\textwidth}{!}{%
    \begin{tabular}{lc|ccc|ccc|cc|c}
        \toprule
        \multirow{2}{*}{Methods}
        & \multirow{2}{*}{TTA}
        & \multicolumn{3}{c|}{\textbf{ScanNet200}}
        & \multicolumn{3}{c|}{\textbf{ScanNet++}}
        & \multicolumn{2}{c|}{\textbf{ShapeNetPart}}
        & \textbf{PartNetE} \\
        & & mIoU$\uparrow$ & mAcc$\uparrow$ & allAcc$\uparrow$
          & mIoU$\uparrow$ & mAcc$\uparrow$ & allAcc$\uparrow$
          & ins. mIoU$\uparrow$ & cat. mIoU$\uparrow$
          & mIoU$\uparrow$ \\[1pt]
        \midrule
        Sonata~\cite{wu2025sonata} & \ding{55}
            & 27.12 & 37.16 & 80.28 & 33.76 & 44.97 & 82.22 & 78.95 & 71.81 & 41.32 \\
        Concerto~\cite{zhang2026concerto} & \ding{55}
            & 37.25 & 50.75 & 82.41 & 41.89 & 52.89 & 85.04 & 78.21 & 71.12 & 39.80 \\
        Utonia~\cite{zhang2026utonia} & \ding{55}
            & 34.10 & 45.80 & 82.17 & 40.03 & 50.29 & 84.10 & 77.95 & 73.68 & 46.15 \\
        \midrule
        Sonata~\cite{wu2025sonata} & \ding{51}
            & 28.64 & 38.16 & 81.60 & 35.72 & 45.85 & 83.37 & 81.42 & 74.16 & 44.17 \\
        Concerto~\cite{zhang2026concerto} & \ding{51}
            & \fst 39.52 & \fst 52.33 & \fst 83.43 & \snd 44.01 & 54.21 & \fst 86.07 & 80.64 & 74.20 & 42.62 \\
        Utonia~\cite{zhang2026utonia} & \ding{51}
            & 36.02 & 47.37 & \snd 83.35 & 42.37 & 51.92 & \snd 85.57 & 80.48 & 76.27 & 49.56 \\
        \midrule
        DINOv3~\cite{simeoni2025dinov3} + Bilinear & \ding{55}
            & 36.46 & 51.35 & 79.05 & 39.52 & 53.10 & 78.94 & 81.79 & \snd 80.16 & 55.28 \\
        \textbf{ManyUp (DINOv3, GT)} & \ding{55}
            & \snd 38.66 & \snd 52.25 & 80.56 & \fst 44.25 & \fst 57.10 & 81.28 & \fst 82.99 & \fst 80.69 & \fst 56.23 \\
        \textbf{ManyUp (DINOv3, VGGT-$\Omega$)} & \ding{55}
            & 37.56 & 51.50 & 79.67 & 41.39 & \snd 54.87 & 79.89 & \snd 82.12 & 79.55 & \snd 55.94 \\
        \bottomrule
    \end{tabular}%
    }
    \vspace{-10pt}
\end{table*}

\paragrapht{Multi-view mask transfer.}
We evaluate mask transfer on eight SPIn-NeRF~\cite{mirzaei2023spin} scenes. Following LUDVIG~\cite{marrie2025ludvig}, we fit a linear readout on the annotated reference view and apply it to the target view.
\ours{} jointly upsamples features from the two unposed views using pointmaps predicted by VGGT-$\Omega$~\cite{wang2026vggt}.
As shown in Tab.~\ref{tab:supp_spin_mask}-(a), a single frozen \ours{} checkpoint achieves the highest mean IoU across all six SAM~\cite{kirillov2023segment, ravi2025sam} and DINO~\cite{oquab2023dinov2, simeoni2025dinov3} encoders, four of which are unseen during training.
Notably, per-view AnyUp~\cite{wimmer2026anyup} falls below bilinear interpolation on all three SAM backbones, and multi-view fine-tuned MVFM~\cite{segre2026multi} trails \ours{} on both evaluated backbones despite using COLMAP poses.
In Tab.~\ref{tab:supp_spin_mask}-(b), both \ours{} variants substantially outperform direct mask reprojection with the same VGGT-$\Omega$ pointmaps, indicating that the predicted geometry is insufficient on its own and that our performance cannot be attributed solely to pointmap correspondence.
Moreover, from just two unposed views and a linear readout, \ours{} + SAM~2.1 Hiera-L surpasses our full-scene 3DGS reproduction of LUDVIG and closely approaches SAM~2.1-L Video without any task-specific mask decoder or memory module.

\subsection{Lifted features as 3D representations}
\label{sec:eval3d}
\begin{figure*}[t]
  \centering
  \includegraphics[width=\linewidth]{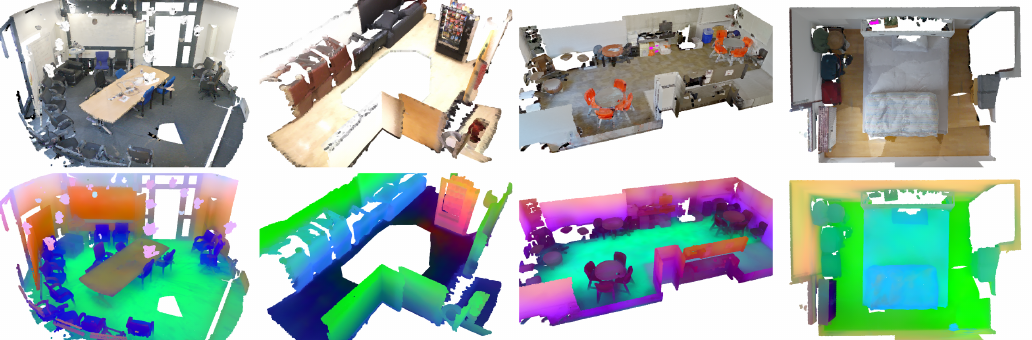}
  \vspace{-10pt}
  \caption{\textbf{3D feature lifting on indoor scenes.}
  The top row shows RGB point clouds from ScanNet++~\cite{yeshwanth2023scannet++} and ScanNet~\cite{dai2017scannet}, and the bottom row shows PCA visualizations of frozen DINOv3~\cite{simeoni2025dinov3} features upsampled and lifted to the same points with \ours{}.}
  \label{fig:supp_pca3d_qual}
  \vspace{-10pt}
\end{figure*}

\subsubsection{3D semantic segmentation}
\label{sec:linprobe_3d}
We evaluate our lifted features as 3D representations via linear probing on semantic segmentation with ScanNet200~\cite{dai2017scannet, rozenberszki2022language} and ScanNet++~\cite{yeshwanth2023scannet++} and on object part segmentation with ShapeNetPart~\cite{yi2016scalable} and PartNetE~\cite{liu2023partslip} datasets, following the evaluation protocol of Utonia~\cite{zhang2026utonia}. Given the ground-truth point cloud as input, we upsample frozen DINOv3~\cite{simeoni2025dinov3} features across multi-view images and average-pool them into 3D voxels. We compare our model against bilinear lifting and self-supervised 3D point cloud encoders, including Sonata~\cite{wu2025sonata}, Concerto~\cite{zhang2026concerto}, and Utonia. The 3D point cloud encoders are evaluated both with and without test-time augmentation (TTA).

As shown in Tab.~\ref{tab:linprobe_3d}, \ours{} outperforms bilinear lifting on all nine metrics when using ground-truth pointmaps for upsampling and on eight of the nine when using VGGT-$\Omega$ predictions.
With ground-truth pointmaps, \ours{} also surpasses all single-pass 3D encoders in mIoU and mAcc on both scene benchmarks and in all reported mIoU metrics on both object benchmarks. Qualitatively, Fig.~\ref{fig:supp_pca3d_qual} shows that the lifted DINOv3 features clearly delineate individual objects in 3D indoor scenes. Overall, these results highlight the potential of 2D-to-3D feature lifting: when cross-view aggregation and spatial upsampling are performed properly, 2D foundation representations can be effectively transferred to 3D without the need for specialized 3D encoders.

\subsubsection{3D part segmentation and part-aware grasping}
\label{sec:part}
\begin{table}[t]
  \centering
  \caption{\textbf{Training-free 3D part segmentation and part-aware grasping.}
  Part segmentation mIoU (\%) with and without +GFA~\cite{garosi20253d}, and grasping target-part IoU (\%) on all 16 categories (IoU$_{16}$), five small-part categories (IoU$_5$), and first-attempt success rate (Succ.@1, \%).}
  \label{tab:part_seg_grasping}
  \vspace{-5pt}
  \setlength{\tabcolsep}{4.5pt}
  \resizebox{\linewidth}{!}{%
  \begin{tabular}{l|cc|cc||cc|c}
    \toprule
    \multirow{2}{*}{Methods}
      & \multicolumn{2}{c|}{\textbf{ShapeNetPart}}
      & \multicolumn{2}{c||}{\textbf{PartNetE}}
      & \multicolumn{3}{c}{\textbf{Grasping}} \\
    \cmidrule(lr){2-3} \cmidrule(lr){4-5} \cmidrule(lr){6-8}
      & mIoU$\uparrow$ & +GFA$\uparrow$ & mIoU$\uparrow$ & +GFA$\uparrow$
      & IoU$_\textrm{16}$$\uparrow$ & IoU$_\textrm{5}$$\uparrow$ & Succ.@1$\uparrow$ \\[1pt]
    \midrule
    \multicolumn{8}{l}{\textit{DINOv3 ViT-H+/16 backbone}} \\
    Bilinear
        & 65.8 & 71.1 & 50.0 & 52.8
        & 72.3 & 80.2 & \snd 52.1 \\
    Bicubic
        & 66.2 & \snd 71.5 & 50.3 & \snd 53.0
        & \snd 73.6 & \snd 81.7 & 50.4 \\
    AnyUp~\cite{wimmer2026anyup}
        & 63.9 & 68.8 & \snd 50.6 & 52.5
        & 61.7 & 66.6 & 48.7 \\
    NAF~\cite{chambon2026naf}
        & \snd 66.3 & 70.9 & 50.5 & 52.9
        & 73.1 & 81.5 & 47.9 \\
    \textbf{\ours{} (Ours)}
        & \fst 71.2 & \fst 73.1 & \fst 51.9 & \fst 53.9
        & \fst 78.8 & \fst 86.1 & \fst 53.8 \\
    \midrule
    \multicolumn{8}{l}{\textit{DINOv2 ViT-S/14 (reg) backbone}} \\
    Bilinear
        & 62.0 & 69.6 & 51.5 & 54.1
        & 69.9 & 74.9 & \snd 48.7 \\
    Bicubic
        & 60.9 & \snd 69.7 & 51.3 & \snd 54.2
        & \snd 70.9 & \snd 75.4 & 47.0 \\
    AnyUp~\cite{wimmer2026anyup}
        & \snd 62.3 & 68.8 & \snd 52.6 & 54.0
        & 62.7 & 67.2 & 47.9 \\
    FiT3D~\cite{yue2024improving} + Bilinear
        & 57.5 & 64.5 & 48.8 & 51.2
        & 64.0 & 70.3 & 47.9 \\
    MVFM~\cite{segre2026multi} + Bilinear
        & 58.1 & 65.2 & 46.1 & 49.2
        & 66.2 & 71.4 & 42.7 \\
    FiT3D~\cite{yue2024improving} + AnyUp~\cite{wimmer2026anyup}
        & 58.5 & 65.3 & 50.6 & 51.9
        & 57.4 & 60.6 & \snd 48.7 \\
    MVFM~\cite{segre2026multi} + AnyUp~\cite{wimmer2026anyup}
        & 59.2 & 65.4 & 47.6 & 49.9
        & 58.6 & 61.8 & 47.9 \\
    \textbf{\ours{} (Ours)}
        & \fst 71.1 & \fst 73.4 & \fst 53.2 & \fst 55.3
        & \fst 78.2 & \fst 84.7 & \fst 53.0 \\
    \bottomrule
  \end{tabular}%
  }
  \vspace{-10pt}
\end{table}
We further evaluate on training-free 3D part segmentation and part-aware grasping, which directly expose both coarse spatial resolution and cross-view inconsistency (\cref{fig:limitations}). Detailed parts are often thinner than a single patch and prone to occlusion, which makes multi-view consistent upsampling more important.
We follow the 3D part segmentation evaluation protocol of COPS~\cite{garosi20253d} on ShapeNetPart~\cite{yi2016scalable} and PartNetE~\cite{liu2023partslip}, comparing upsamplers by lifting features from 10 rendered views onto the points. We then report the part segmentation mIoU with and without COPS geometric feature aggregation (+GFA).
For part-aware grasping, we use 16 PartNet-Mobility~\cite{xiang2020sapien} categories, each observed by six RGB-D cameras in MuJoCo~\cite{todorov2012mujoco}. We annotate parts in a single view and propagate the labels to all observed points via nearest-neighbor feature matching, then GraspGen-X~\cite{han2026graspgen} proposes grasps on the predicted target part, which we evaluate by execution in MuJoCo. We report the IoU on all 16 categories and on a subset of five categories with small parts, along with the first-attempt grasp success rate over 117 objects.

As shown in Tab.~\ref{tab:part_seg_grasping}, performing spatial upsampling and cross-view aggregation sequentially proves ineffective in either order. Upsampling views independently before 3D pooling (\textit{upsampling then aggregation}) offers little benefit over naive interpolation on part segmentation and degrades cross-view grasping, while coarse patch alignment before per-view upsampling (\textit{alignment then upsampling}, \ie, FiT3D or MVFM with AnyUp) blurs fine part boundaries and similarly trails simple interpolation. In contrast, by jointly aggregating multi-view cues during pixel-level upsampling, \ours{} consistently achieves the best part segmentation and grasping performance across all benchmarks and backbones.

\subsubsection{Robust policy learning with an unseen encoder}
\label{sec:policy}
\begin{table}[t]
  \centering
  \caption{\textbf{Policy learning with Adapt3R~\cite{wilcox2025adapt3r} on LIBERO-10~\cite{liu2023libero}.}
  Success rate (\%) over 10 tasks with 10 rollouts each.}
  \label{tab:adapt3r}
  \vspace{-5pt}
  \footnotesize
  \setlength{\tabcolsep}{7pt}
  \begin{tabular}{lcc}
    \toprule
    Method & Feature map & Success$\uparrow$ \\
    \midrule
    Adapt3R~\cite{wilcox2025adapt3r} & $32{\times}32$ & \snd 78.0 \\
    \quad + Bilinear                                 & $128{\times}128$ & 73.0 \\
    \quad + AnyUp~\cite{wimmer2026anyup}             & $128{\times}128$ & 65.0 \\
    \quad + \textbf{\ours{} (Ours)}                  & $128{\times}128$ & \fst 80.0 \\
    \bottomrule
  \end{tabular}
  \vspace{-5pt}
\end{table}

Finally, we evaluate \ours{} on multi-camera robot manipulation policy learning using Adapt3R~\cite{wilcox2025adapt3r} on LIBERO-10~\cite{liu2023libero}, which lifts $32{\times}32$ features from an unseen convolutional backbone (CLIP RN50~\cite{radford2021learning}) across scene and wrist RGB-D cameras to train a 3D policy. Keeping the pipeline fixed, we upsample the feature maps to $128{\times}128$ before lifting~(Tab.~\ref{tab:adapt3r}). While per-camera upsampling lowers success from $78.0\%$ to $73.0\%$ (bilinear) and $65.0\%$ (AnyUp), joint upsampling with \ours{} boosts success to $80.0\%$, suggesting zero-shot generalization to unseen feature encoders and robustness to large viewpoint changes.

\begin{figure*}[t]
  \centering
  \includegraphics[width=\linewidth]{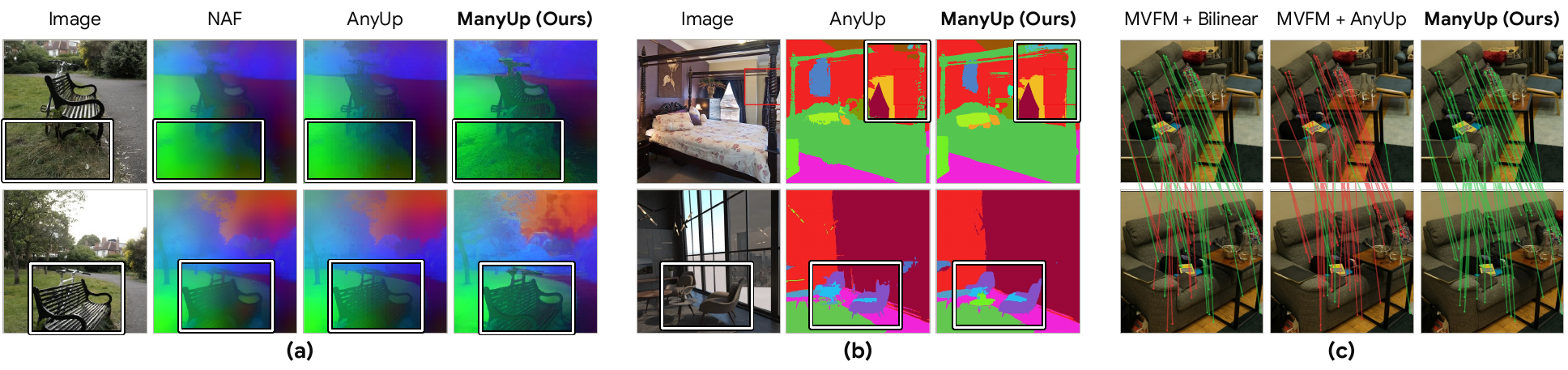}
  \vspace{-20pt}
  \caption{\textbf{Qualitative comparison of upsampled features.}
(a)~Upsampled DINOv3~\cite{simeoni2025dinov3} features of two views, with a PCA projection shared across methods and views. NAF~\cite{chambon2026naf} and AnyUp~\cite{wimmer2026anyup} blur fine structures, whereas \ours{} keeps them sharp and consistent across views.
(b)~Segmentation predictions on ADE20K~\cite{zhou2017scene} (top) and Hypersim~\cite{roberts2021hypersim} (bottom) from a frozen linear head trained on the original DINOv3 features. \ours{} yields cleaner boundaries than AnyUp.
(c)~Cross-view correspondences on a Mip-NeRF~360~\cite{barron2022mip} image pair using DINOv2 ViT-S/14 (reg)~\cite{oquab2023dinov2} features. Most matches from MVFM~\cite{segre2026multi}~+~AnyUp lie more than 4\,px from their ground-truth locations (red), whereas nearly all matches from \ours{} are within 4\,px (green).}
  \label{fig:qual_features}
  \vspace{-10pt}
\end{figure*}

\subsection{Properties of multi-view upsampled features}
\label{sec:feat_props}
\begin{table}[t]
  \centering
  \caption{\textbf{Analysis of multi-view consistency and semantic preservation.}
  We measure cross-view correspondence accuracy and similarity to the original DINOv2~\cite{oquab2023dinov2} features, respectively.}
  \label{tab:feat_props}
  \vspace{-5pt}
  \setlength{\tabcolsep}{4.5pt}
  \resizebox{\linewidth}{!}{%
  \begin{tabular}{l|ccc||cc}
    \toprule
    \multirow{2}{*}{Methods}
      & \multicolumn{3}{c||}{\textbf{Multi-view consistency}}
      & \multicolumn{2}{c}{\textbf{Semantic preservation}} \\
    \cmidrule(lr){2-4} \cmidrule(lr){5-6}
      & Cos.\ sim.$\uparrow$ & PCK@1$\uparrow$ & PCK@2$\uparrow$
      & Base sim.$\uparrow$ & mIoU$\uparrow$ \\[1pt]
    \midrule
    Bilinear
        & 0.784 & 3.1 & 10.9
        & \fst 0.987 & \fst 30.2 \\
    AnyUp~\cite{wimmer2026anyup}
        & 0.794 & 2.7 & 6.7
        & \snd 0.936 & \snd 28.2 \\
    MVFM~\cite{segre2026multi} + Bilinear
        & \snd 0.951 & \snd 16.2 & \snd 44.0
        & 0.904 & 24.5 \\
    MVFM~\cite{segre2026multi} + AnyUp~\cite{wimmer2026anyup}
        & 0.946 & 6.8 & 16.3
        & 0.877 & 24.7 \\
    \textbf{\ours{} (Ours)}
        & \fst 0.992 & \fst 29.5 & \fst 56.4
        & 0.900 & 28.1 \\
    \bottomrule
  \end{tabular}%
  }
  \vspace{-5pt}
\end{table}
\begin{table}[t]
  \centering
  \caption{\textbf{Ablations of cross-view consistency and geometry-aware attention.}
  Learned variants are trained for 5k steps; \textit{Pixel-level (Ours)} is the full model, and \textit{$b_{\text{ext}}$ only} weights the same 3D neighbors without learned parameters.}
  \label{tab:ablation_consistency}
  \vspace{-5pt}
  \setlength{\tabcolsep}{4.5pt}
  \resizebox{\linewidth}{!}{%
  \begin{tabular}{l|cc|ccc|cc}
    \toprule
    \multirow{2}{*}{Variant}
      & \multicolumn{2}{c|}{\textbf{Open-vocab seg.}}
      & \multicolumn{3}{c|}{\textbf{Correspondence}}
      & \multicolumn{2}{c}{\textbf{Part seg.}} \\
    \cmidrule(lr){2-3} \cmidrule(lr){4-6} \cmidrule(lr){7-8}
      & 4 views$\uparrow$ & 16 views$\uparrow$
      & Sim.$\uparrow$ & @1px$\uparrow$ & @2px$\uparrow$
      & mIoU$\uparrow$ & +GFA$\uparrow$ \\[1pt]
    \midrule
    \multicolumn{8}{l}{\textit{Cross-view consistency loss}} \\
    \textbf{Pixel-level (Ours)}
      & \fst 67.4 & \fst 71.4 & \snd 98.9 & \fst 32.5 & \fst 60.5
      & \snd 71.0 & \snd 73.0 \\
    Patch-level
      & \snd 66.7 & \snd 69.8 & \fst 99.0 & 30.9 & 57.3
      & 70.3 & 72.5 \\
    None
      & 65.8 & 67.2 & 91.3 & 14.2 & 28.3
      & 69.6 & \snd 73.0 \\
    \midrule
    \multicolumn{8}{l}{\textit{Geometry-aware attention}} \\
    w/o $s_{\text{RoPE}}$
      & 65.9 & 68.7 & \fst 99.0 & \snd 32.4 & \snd 59.6
      & 70.6 & 72.7 \\
    w/o $b_{\text{ext}}$
      & 63.8 & 67.8 & 98.8 & 30.3 & 58.0
      & \fst 71.2 & \fst 73.1 \\
    $b_{\text{ext}}$ only (training-free)
      & 62.0 & 65.4 & 95.8 & 25.0 & 54.8
      & 67.3 & 72.0 \\
    \bottomrule
  \end{tabular}%
  }
  \vspace{-10pt}
\end{table}
Beyond downstream task performance, we directly evaluate the properties of the upsampled features produced by \ours{}. Specifically, we examine (i) upsampled feature quality, (ii) multi-view consistency/semantic space preservation, and (iii) the roles of pixel-level cross-view consistency and geometry-aware attention.

\paragrapht{Upsampled feature quality.}
Relying on RGB or shallow pixel guidance, per-view upsamplers~\cite{wimmer2026anyup,couairon2026jafar} are prone to feature leakage across similarly colored regions~\cite{chambon2026naf} and remain sensitive to view-dependent appearance~\cite{an2026learning}. By aggregating multi-view cues during upsampling, \ours{} preserves fine details and cleanly separates objects with similar colors, as shown in the PCA visualizations (Fig.~\ref{fig:qual_features}-(a)) and the semantic probing results (Fig.~\ref{fig:qual_features}-(b)), whereas AnyUp blends the features of such objects.

\paragrapht{Multi-view consistency.} 
Tab.~\ref{tab:feat_props} compares \ours{} against the per-view upsampler AnyUp~\cite{wimmer2026anyup} and the multi-view adapted MVFM~\cite{segre2026multi}, alone and combined, on DINOv2~\cite{oquab2023dinov2} features from held-out ScanNet++~\cite{yeshwanth2023scannet++} scenes. We measure feature similarity and PCK at ground-truth correspondences~\cite{segre2026multi}. AnyUp severely degrades multi-view consistency, falling below bilinear upsampling in PCK and even harming MVFM when applied on top of it (Fig.~\ref{fig:qual_features}-(c)), whereas \ours{} surpasses even MVFM across all three metrics by a wide margin.

\paragrapht{Semantic preservation.} 
In the same setting, we measure how well the native VFM semantics are preserved via cosine similarity to the original tokens and frozen linear-probe mIoU~\cite{wimmer2026anyup}. While incorporating cross-view cues lowers per-view token similarity for both MVFM and \ours{}, MVFM also suffers a clear drop in frozen linear-probe mIoU, whereas \ours{} matches AnyUp in linear-probe mIoU while retaining strong correspondence accuracy. This highlights the benefit of aggregating frozen VFM tokens through predicted pointmaps, improving cross-view consistency while largely preserving the pretrained semantic space.

\paragrapht{Complementary synergy.}
To validate the synergy between spatial upsampling and cross-view aggregation, Tab.~\ref{tab:ablation_consistency} compares enforcing $\mathcal{L}_{\text{cons}}$ at the fine output resolution (\textit{Pixel-level}) against coarse patch supervision (\textit{Patch-level}) or removing it (\textit{None}). Removing $\mathcal{L}_{\text{cons}}$ severely degrades cross-view correspondence and lowers segmentation mIoU. Meanwhile, patch-level supervision yields high cross-view similarity (\textit{Sim.}) but degrades pixel-level correspondence (PCK) and segmentation across all metrics, confirming the need to enforce cross-view alignment directly at the upsampled resolution.

\paragrapht{Geometry-aware attention.}
In Tab.~\ref{tab:ablation_consistency}, removing 3D RoPE $s_{\text{RoPE}}$ lowers accuracy across all three tasks, most notably on open-vocabulary segmentation.
Dropping the patch extent bias $b_{\text{ext}}$ causes even larger drops in both open-vocabulary segmentation and correspondence PCK, while slightly raising ShapeNetPart mIoU.
At the other extreme, the training-free $b_{\text{ext}}$-only baseline still improves from 4 to 16 views yet trails the full model by a wide margin across every benchmark, showing that explicit 3D priors and learned attention are both essential.
\section{Conclusion}
\label{sec:conclusion}

We presented \ours{}, a lightweight, feature-agnostic framework that jointly upsamples and aggregates multi-view features from any frozen VFM in a single feed-forward pass. Using off-the-shelf 3D pointmaps as a geometric bridge, \ours{} attends to $K$-nearest 3D patches across views, recovering pixel-dense, view-consistent features while preserving the native embedding space. Across diverse 2D and 3D tasks, \ours{} generalizes zero-shot to unseen backbones and demonstrates that coupled upsampling and cross-view aggregation can effectively transfer 2D representations to 3D without specialized 3D encoders.

{
    \small
    \bibliographystyle{ieeenat_fullname}
    \bibliography{main}
}

\onecolumn

\begin{center}
  \Large\textbf{\thetitle}\\[0.5em]
  Supplementary Material
\end{center}
\appendix

\noindent
This supplementary material provides additional implementation details, analyses, and experimental results for \ours{}.
We first describe the model architecture, training setup, and computational cost (\textbf{\S~\ref{sec:supp_impl}}) and outline our evaluation protocols for 2D and 3D tasks and multi-view feature properties (\textbf{\S~\ref{sec:supp_protocol}}).
We then present quantitative results (\textbf{\S~\ref{sec:supp_quant}}), ablation studies (\textbf{\S~\ref{sec:supp_ablation}}), and qualitative results (\textbf{\S~\ref{sec:supp_qual}}) before discussing limitations (\textbf{\S~\ref{sec:supp_limitation}}).

\par\bigskip
\noindent{\large\bfseries Table of Contents}\par
\smallskip\hrule height 0.4pt
\medskip

\makeatletter
\begingroup
  \parindent=0pt
  \c@tocdepth=2\relax
  \renewcommand*{\l@subsection}{\@dottedtocline{2}{0.9em}{2.2em}}
  \@starttoc{stc}
\endgroup
\makeatother

\twocolumn
\newcommand{\ManyUpPlainTitle}[2]{#2}
\let\ManyUpAddToContents\addtocontents
\renewcommand{\addtocontents}[2]{%
  \ManyUpAddToContents{#1}{#2}%
  \ifstrequal{#1}{toc}{%
    \begingroup
      \let\texorpdfstring\ManyUpPlainTitle
      \ManyUpAddToContents{stc}{#2}%
    \endgroup
  }{}%
}

\section{Implementation details}
\label{sec:supp_impl}

\subsection{Architecture details}
\label{sec:supp_arch}

\paragrapht{Query and key encoders.}
We adopt the lightweight feature-agnostic encoder architecture of AnyUp~\cite{wimmer2026anyup} with a hidden dimension of $d = 128$.
Each input image $I_i \in \mathbb{R}^{H \times W \times 3}$ is first processed by a shared image encoder before branching into the query and key encoders; all three RGB encoders consist of a convolution followed by two residual blocks.
The query encoder (\textit{Query Enc.}) processes the shared features and applies adaptive average pooling (\textit{Opt.\ Pool}) to the target output resolution $H_{\text{out}} \times W_{\text{out}}$, followed by a convolution to produce query features $Q_i \in \mathbb{R}^{H_{\text{out}} \times W_{\text{out}} \times d}$.
When the target output matches the input image resolution $H \times W$, this pooling step leaves the feature map unchanged.
Similarly, the key encoder (\textit{Key Enc.}) processes the shared features and average-pools them (\textit{Avg.\ Pool}) to the coarse patch grid $h \times w$.

In parallel, to handle arbitrary VFM channel dimensions $c$, the channel-agnostic projection layer convolves each channel of the $\ell_2$-normalized VFM features $p_i \in \mathbb{R}^{h \times w \times c}$ with $d$ shared learnable depthwise basis filters and aggregates the filter responses via softmax and averaging into a $d$-dimensional representation per patch.
These projected VFM features pass through two residual blocks before being concatenated with the pooled RGB key features and fused through a convolutional block to form the patch-level key features $K_i \in \mathbb{R}^{h \times w \times d}$, while the unprocessed VFM tokens $p_i \in \mathbb{R}^{h \times w \times c}$ directly serve as values.

\paragrapht{3D $K$-NN retrieval ($\mathcal{N}_{\text{3D}}$).}
For each coarse patch $(j, v)$ covering an $s \times s$ pixel block $\mathcal{P}_{j,v}$, we compute its confidence-weighted 3D centroid $\mu_{j,v} \in \mathbb{R}^3$ from the pointmap $X_j$ and confidence map $\omega_j$ as:
\begin{equation}
    \mu_{j,v} = \frac{\sum_{u \in \mathcal{P}_{j,v}} \omega_j(u)\, X_j(u)}{\sum_{u \in \mathcal{P}_{j,v}} \omega_j(u)}.
    \label{eq:supp_centroid}
\end{equation}
To efficiently construct the multi-view 3D neighborhood $\mathcal{N}_{\text{3D}}(i, u)$ without running a separate nearest-neighbor search for every query, we group queries by their parent coarse patch (\textit{Geometric Clustering}) and retrieve at most $K = 2048$ candidate patches $(j, v)$ across all $N$ views with the smallest 3D Euclidean distance to the parent patch centroid.
All queries within the same parent patch share this candidate set $\mathcal{N}_{\text{3D}}(i, u)$ retrieved around the parent patch centroid, whereas the subsequent attention logits are evaluated using each query's individual 3D coordinate $x_{i,u}$.

\paragrapht{3D rotary positional embeddings ($s_{\text{RoPE}}$).}
To normalize the multi-view pointmaps $\{X_i\}_{i=1}^N$ into the canonical scene frame, we center all 3D points at their confidence-weighted mean across all $N$ views and scale them to unit scene radius.
We then extend RoPE~\cite{su2024roformer} to continuous 3D coordinates by partitioning the $d_{\mathrm{head}} = 32$ channels of each attention head across the three spatial axes $(x, y, z)$ and applying the 3D rotation operator $\mathbf{R}(\cdot)$ to the linearly projected per-head query $\hat{Q}_i(u) \in \mathbb{R}^{d_{\mathrm{head}}}$ and key $\hat{K}_j(v) \in \mathbb{R}^{d_{\mathrm{head}}}$ according to their 3D positions $x_{i,u}$ and $\mu_{j,v}$:
\begin{equation}
    s_{\text{RoPE}}\big(Q_i(u), K_j(v)\big) = \frac{\big\langle \mathbf{R}(x_{i,u})\,\hat{Q}_i(u),\; \mathbf{R}(\mu_{j,v})\,\hat{K}_j(v) \big\rangle}{\sqrt{d_{\mathrm{head}}}},
    \label{eq:supp_rope}
\end{equation}
where $\mathbf{R}(x)$ rotates each 2D channel pair assigned to axis $a \in \{x, y, z\}$ by angle $\theta_p x^{(a)}$, with frequencies $\theta_p$ initialized on a logarithmic scale and learned during training.

\paragrapht{3D patch extent bias ($b_{\text{ext}}$).}
To capture the 3D spatial distribution of each key patch $(j, v)$, we compute its confidence-weighted 3D covariance $\Sigma_{j,v} \in \mathbb{R}^{3 \times 3}$ over the pixel block $\mathcal{P}_{j,v}$ as:
\begin{equation}
    \Sigma_{j,v} = \frac{\sum_{u \in \mathcal{P}_{j,v}} \omega_j(u)\big(X_j(u) - \mu_{j,v}\big)\big(X_j(u) - \mu_{j,v}\big)^\top}{\sum_{u \in \mathcal{P}_{j,v}} \omega_j(u)}.
    \label{eq:supp_cov}
\end{equation}
Modeling the patch as a 3D Gaussian $\mathcal{N}(\mu_{j,v}, \Sigma_{j,v})$, we formulate the extent bias $b_{\text{ext}}$ in Eq.~\eqref{eq:logit} from its log-density evaluated at the query point $x_{i,u}$:
\begin{equation}
    b_{\text{ext}}\big(x_{i,u}, \mu_{j,v}, \Sigma_{j,v}\big) = -\frac{1}{2}\log|\tilde{\Sigma}_{j,v}| - \frac{\beta_h}{2}\,\Delta\mu^\top \tilde{\Sigma}_{j,v}^{-1}\Delta\mu,
    \label{eq:supp_bext}
\end{equation}
where $\Delta\mu = x_{i,u} - \mu_{j,v}$ denotes the 3D offset, $\beta_h \ge 0$ is a learnable per-head scaling weight initialized to $1$, and $\tilde{\Sigma}_{j,v}$ is obtained by clamping the eigenvalues of $\Sigma_{j,v}$ from below so that it remains invertible on flat surfaces, where variance along the surface normal approaches zero.

\subsection{Training details}
\label{sec:supp_train}

Following prior work~\cite{yang2024denoising, couairon2026jafar, wimmer2026anyup}, we measure feature discrepancy with a distance combining cosine distance and normalized squared error.
For feature vectors $a, b \in \mathbb{R}^c$, we define
\begin{equation}
    \mathcal{D}(a, b) = 1 - \cos(a, b)
    + \frac{\|a - b\|_2^2}{c\,\big(\max(b) - \min(b) + \epsilon\big)^2},
    \label{eq:supp_dist}
\end{equation}
where $\max(b)$ and $\min(b)$ are taken over the $c$ channels of the target feature $b$, and $\epsilon$ is a small constant for numerical stability.
In \ours{}, we use this distance for both cross-view consistency and local-crop supervision, stopping gradients through $b$ in both objectives.

\paragrapht{Cross-view consistency ($\mathcal{L}_{\text{cons}}$).}
To construct the mutually visible correspondence set $\mathcal{C}$ in Eq.~\eqref{eq:cons}, we unproject anchor pixels from each view $i$ into 3D using the input pointmap and reproject them onto every other view $j \neq i$. We retain only pairs that fall within image bounds with high pointmap confidence and consistent depth in view $j$ to filter out occluded surfaces.

\paragrapht{Local-crop supervision ($\mathcal{L}_{\text{crop}}$).}
To supervise the outputs $q_i \in \mathbb{R}^{2h \times 2w \times c}$ at $2\times$ the patch grid resolution, we sample four random half-side crops per view, where each crop encoded by $\mathcal{E}(\cdot)$ yields an $h \times w$ target map that supervises the corresponding $h \times w$ window of $q_i$ using the same distance function $\mathcal{D}$ in \cref{eq:supp_dist}.
Because our model queries features at continuous 3D coordinates rather than a fixed 2D upsampling factor, supervising $q_i$ at $2h \times 2w$ during training transfers directly to arbitrary output resolutions at inference time.

\paragrapht{Training datasets and geometry.}
Table~\ref{tab:supp_data} summarizes our training mixture across the six multi-view datasets.
For ScanNet++, we use disjoint sets of scenes for training and evaluation.
For the four datasets providing dense ground-truth depth and camera poses (marked in Tab.~\ref{tab:supp_data}), we replace the predicted VGGT-$\Omega$~\cite{wang2026vggt} pointmaps with ground-truth pointmaps for 31\% of their samples, exposing \ours{} to both predicted and ground-truth geometry during training.
\begin{table}[t]
  \centering
  \caption{\textbf{Training dataset mixture.} Number of scenes (or objects), dataset sampling ratios, and datasets for which ground-truth pointmaps are mixed during training.}
  \label{tab:supp_data}
  \vspace{-5pt}
  \small
  \setlength{\tabcolsep}{6pt}
  \begin{tabular}{lrrc}
    \toprule
    Dataset & Scenes / Objs. & Ratio & GT pointmap \\
    \midrule
    ScanNet++~\cite{yeshwanth2023scannet++}   & 221      & 25\% & \ding{51} \\
    Hypersim~\cite{roberts2021hypersim}       & 357      & 13\% & \ding{51} \\
    CO3Dv2~\cite{reizenstein2021common}       & 10{,}684 & 15\% & \\
    DL3DV~\cite{ling2024dl3dv}                & 981      & 20\% & \\
    BlendedMVS~\cite{yao2020blendedmvs}       & 113      & 10\% & \ding{51} \\
    Objaverse~\cite{deitke2023objaverse}      & 959      & 17\% & \ding{51} \\
    \midrule
    \textbf{Total}                            & 13{,}315 & 100\% & \\
    \bottomrule
  \end{tabular}
  \vspace{-10pt}
\end{table}

\subsection{Complexity and runtime analysis}
\label{sec:supp_complexity}

\paragrapht{Computational complexity.}
In dense all-to-all cross-view attention, each query pixel $(i, u)$ attends to all $Nhw$ patches, requiring $\mathcal{O}\big(Nhw(d + c)\big)$ operations per query and $\mathcal{O}\big(N^2 HW hw(d + c)\big)$ across all $NHW$ queries.
By restricting attention to at most $K$ nearest 3D patches in $\mathcal{N}_{\text{3D}}(i, u)$, \ours{} bounds the per-query cost at $\mathcal{O}\big(K(d + c)\big)$ and reduces the total attention complexity to $\mathcal{O}\big(NHW \cdot K(d + c)\big)$.

Grouping queries by their parent patch cell for 3D $K$-NN retrieval (\textbf{\S~\ref{sec:supp_arch}}) also reduces the 3D distance evaluations by a factor of $s^2$, from $NHW \times Nhw$ to $(Nhw)^2$.
Finally, because each query pixel is decoded independently, 3D tasks requiring features at only $M \ll NHW$ target pixels can evaluate attention solely at those locations, lowering the attention cost to $\mathcal{O}\big(M \cdot K(d + c)\big)$.

\paragrapht{Runtime and memory analysis.}
Table~\ref{tab:supp_runtime} reports the stage-wise latency, per-view upsampler latency, and peak allocated GPU memory across view counts $N \in \{2, \dots, 64\}$ on an NVIDIA B200 GPU for $512 \times 512$ input images and $256 \times 256$ output feature maps, comparing \ours{} against dense all-to-all attention.
While the per-view upsampler latency of all-to-all attention grows linearly with $N$, \ours{} maintains a nearly constant per-view latency ($24.8$ vs.\ $507.4$\,ms/view at $N = 64$, over a $20\times$ speedup), with 3D $K$-NN retrieval taking only $8.0$\,ms at $N = 16$ and $105.5$\,ms at $N = 64$.
\begin{table}[t]
  \centering
  \caption{\textbf{Inference runtime and peak GPU memory across view counts $N$.}
  Upsampling DINOv3 ViT-H+/16 from $512 \times 512$ inputs to $256 \times 256$ outputs on an NVIDIA B200 GPU ($K = 2048$ vs.\ all-to-all $K = Nhw$). Parentheses report 3D $K$-NN retrieval time, and Mem.\ denotes full-pipeline peak memory.}
  \label{tab:supp_runtime}
  \vspace{-5pt}
  \setlength{\tabcolsep}{3.5pt}
  \resizebox{\linewidth}{!}{%
  \begin{tabular}{rrrrrrr}
    \toprule
    \multirow{2}{*}{$N$}
      & \multicolumn{3}{c}{\textbf{Stage breakdown (ms)}}
      & \multicolumn{2}{c}{\textbf{Per-view (ms/view)}}
      & \multirow{2}{*}{Mem.\ (GiB)} \\
    \cmidrule(lr){2-4} \cmidrule(lr){5-6}
      & VGGT-$\Omega$ & VFM & \ours{} ($K$-NN)
      & \ours{} & All-to-all & \\[1pt]
    \midrule
    2  & 35.5   & 16.9  & 107.9 (--)     & 53.9 & 53.9  & 10.2 \\
    4  & 57.8   & 27.1  & 143.2 (0.7)    & 35.8 & 51.1  & 10.2 \\
    8  & 107.7  & 48.4  & 187.0 (2.2)    & 23.4 & 62.4  & 12.2 \\
    16 & 238.6  & 92.3  & 370.2 (8.0)    & 23.1 & 99.9  & 13.1 \\
    32 & 578.3  & 176.6 & 751.9 (32.2)   & 23.5 & 207.0 & 25.7 \\
    64 & 1595.7 & 344.9 & 1590.2 (105.5) & 24.8 & 507.4 & 28.2 \\
    \bottomrule
  \end{tabular}%
  }
  \vspace{-10pt}
\end{table}
\section{Evaluation protocols}
\label{sec:supp_protocol}

\subsection{2D open-vocabulary semantic segmentation}
\label{sec:supp_proto_ov}

\paragrapht{Datasets and setup.}
Following the source-view protocol of LSM~\cite{fan2024large} and C3G~\cite{an2026learning}, all methods are given the same $256 \times 256$ source views and evaluated directly on those views at $256 \times 256$ resolution, while internal processing resolutions vary by method.
We evaluate on ScanNet~\cite{dai2017scannet} across the 40 test scenes of LSM and on the 8 Replica~\cite{straub2019replica} scenes from the Semantic-NeRF sequences~\cite{zhi2021place} (office0--4 and room0--2).
We evaluate each method separately with two frozen VFMs, LSeg~\cite{li2022language} and PixelCLIP~\cite{shin2024towards}.
\ours{} uses pointmaps predicted by VGGT-$\Omega$~\cite{wang2026vggt} from the input RGB views.

\paragrapht{Baselines and metrics.}
The 2D baselines (LSeg / PixelCLIP) extract features from each view independently, whereas the 3D feature-field baselines lift 2D features into 3D and render feature maps back at the input views.
Specifically, the per-scene methods NeRF-DFF~\cite{kobayashi2022decomposing} and Feature-3DGS~\cite{zhou2024feature} are optimized on each tuple using ground-truth camera poses, with Feature-3DGS additionally initialized from a point cloud constructed from ground-truth depth.
The feed-forward baseline C3G~\cite{an2026learning} predicts 3D Gaussians directly from the unposed tuple views and renders the source views after test-time pose alignment initialized from the dataset camera poses.
We use C3G's officially released LSeg head and train a new one for PixelCLIP, for which no pretrained C3G head was available.
For the instance-supervised reference IGGT~\cite{li2025iggt}, we use the clustering settings from its official inference script and assign each predicted multi-view instance cluster the mean VFM feature of its pixels across the tuple.
Each pixel is classified into the category whose text embedding has the highest cosine similarity with the pixel feature, and we report per-view mIoU and pixel accuracy (Acc).

\subsection{Multi-view mask transfer}
\label{supp:protocol_mask_transfer}

\paragrapht{Datasets and setup.}
We evaluate on eight SPIn-NeRF~\cite{mirzaei2023spin} scenes. Following LUDVIG~\cite{marrie2025ludvig}, we fit a linear mask readout on the annotated reference view and apply it to the target view.
\ours{} jointly upsamples the two views using pointmaps predicted from RGB by VGGT-$\Omega$~\cite{wang2026vggt}.

\paragrapht{Baselines and metrics.}
For the SAM~\cite{kirillov2023segment,ravi2025sam} and DINO~\cite{oquab2023dinov2,darcet2024vision,simeoni2025dinov3} encoders, the \emph{Tokens} baseline uses the native token grid, while the upsampling methods produce features at ${\approx}\,384\times512$ before readout.
MVFM~\cite{segre2026multi} uses COLMAP camera poses. For LUDVIG, we report our reproduction using all views of each scene and per-scene 3DGS optimization.
We report mean target-view IoU across the eight scenes.

\subsection{3D semantic segmentation}
\label{sec:supp_proto_3dseg}

\paragrapht{Datasets and setup.}
Following the linear-probing protocol of Utonia~\cite{zhang2026utonia}, we evaluate 3D semantic segmentation on the validation splits of ScanNet200~\cite{dai2017scannet, rozenberszki2022language} (200 classes) and ScanNet++~\cite{yeshwanth2023scannet++} (100 classes), and 3D object part segmentation on the test splits of ShapeNetPart~\cite{yi2016scalable} (50 part classes) and PartNetE~\cite{liu2023partslip} (103 part classes).

For the 2D feature-lifting methods (DINOv3~\cite{simeoni2025dinov3} + Bilinear and \ours{}), we use $512 \times 512$ multi-view RGB images to provide sufficient spatial coverage of each scene or object (up to $64$ views per scene on ScanNet200, $128$ views per scene on ScanNet++, and $20$ and $6$ rendered views per object on ShapeNetPart and PartNetE) and upsample frozen DINOv3 ViT-H+/16 features to the image resolution.
By default, \ours{} uses pointmaps derived from ground-truth depth and camera poses to jointly upsample the selected views in a single forward pass.
For both methods, we use the same depth and poses to lift the upsampled features and average them on the voxel grids used by the 3D encoders.

\paragrapht{Baselines and metrics.}
We use the pretrained self-supervised 3D point cloud encoders Sonata~\cite{wu2025sonata}, Concerto~\cite{zhang2026concerto}, and Utonia~\cite{zhang2026utonia} to extract features directly from the dataset point clouds and upcast these features to the finest voxel resolution.
Across all methods, we train a single linear layer on the resulting frozen per-voxel representations without point-cloud augmentation.
At inference, the 3D encoders are evaluated both in a single forward pass and with standard test-time augmentation (TTA), which averages predictions over $13$ augmented point-cloud passes (rotations, rescalings, and flips) for indoor scenes and $10$ passes for objects.
We report mIoU, mean class accuracy (mAcc), and overall point accuracy (allAcc) on ScanNet200 and ScanNet++, instance and category mIoU (ins.\ mIoU and cat.\ mIoU) on ShapeNetPart, and part mIoU on PartNetE.

\subsection{3D part segmentation}
\label{supp:protocol_part}

\paragrapht{Datasets and setup.}
Following the training-free protocol of COPS~\cite{garosi20253d}, we evaluate on the test sets of ShapeNetPart~\cite{yi2016scalable}, which contains 2,874 shapes across 16 categories, and PartNetE~\cite{liu2023partslip}, which contains 1,906 shapes across 45 categories.
For all methods, we render each shape from $10$ viewpoints at $256\times256$, encode $32\times32$ patch grids at $512\times512$ for stride-16 backbones such as frozen DINOv3~\cite{simeoni2025dinov3} ViT-H+/16 and at $448\times448$ for stride-14 backbones such as DINOv2~\cite{oquab2023dinov2, darcet2024vision} ViT-S/14 with registers, and upsample the features to $256\times256$.
We then lift the features to 3D by averaging each point's features over the views in which it is visible.
During upsampling, \ours{} processes the views jointly using pointmaps derived from the rendered depth and camera poses.

\paragrapht{Baselines and metrics.}
We compare against two groups of baselines.
Feature upsamplers, \ie, bilinear and bicubic interpolation, AnyUp~\cite{wimmer2026anyup}, and NAF~\cite{chambon2026naf}, take the same backbone token map as \ours{} and upsample it independently per view, using their released weights.
3D-aware encoders, \ie, FiT3D~\cite{yue2024improving} and MVFM~\cite{segre2026multi}, instead adapt the backbone for 3D consistency: FiT3D extracts features independently per view, whereas MVFM takes all 10 rendered views jointly together with their rendering camera parameters.
For both models, we use their released DINOv2 ViT-S/14 weights and upsample their features with either bilinear interpolation or AnyUp.
Following the COPS$^\uparrow$ evaluation protocol of COPS~\cite{garosi20253d}, the lifted features are clustered by $k$-means with $k$ set to the number of ground-truth parts, and the clusters are matched to the ground-truth parts via the Hungarian algorithm.
+GFA additionally applies the geometric feature aggregation of COPS.
We report mIoU averaged over shapes on ShapeNetPart and over categories on PartNetE.

\subsection{Part-aware grasping}
\label{supp:protocol_grasp}

\paragrapht{Datasets and setup.}
We place each PartNet-Mobility~\cite{xiang2020sapien} object mesh, paired with part labels from PartNetE~\cite{liu2023partslip}, on a table in MuJoCo~\cite{todorov2012mujoco} and obtain its point cloud from six $512\times512$ RGB-D views.
Following \textbf{\S~\ref{supp:protocol_part}}, all methods encode $32\times32$ patch grids at $512\times512$ for DINOv3 and $448\times448$ for the DINOv2 backbones and upsample the features to $256\times256$.
They then use the rendered depth and camera poses to lift the upsampled features to the point cloud, averaging each point's features over the views in which it is visible.
\ours{} also uses pointmaps derived from the same depth and poses to jointly upsample features across the six views.
We propagate ground-truth part labels from one annotated view at a time to all observed 3D points by 1-NN matching in feature space, without training a classifier.
For target-part IoU, we evaluate the predictions on all observed points for 459 objects across the 16 categories with at least three eligible test objects each.
For grasp execution, we use the 117 objects from five categories with small or thin target parts (the handles of Kettle, KitchenPot, and Bucket, the lid of Stapler, and the head of Dispenser).
GraspGen-X~\cite{han2026graspgen} proposes grasps on the predicted target-part points, and cuRobo~\cite{sundaralingam2023curobo} plans the trajectories we execute in MuJoCo.

\paragrapht{Baselines and metrics.}
We compare against the same baselines as in \textbf{\S~\ref{supp:protocol_part}}.
We average target-part IoU over the valid annotated views of each object, then over objects within each category.
IoU$_{16}$ and IoU$_5$ are the means of these category scores over all 16 categories and over the five grasping categories, respectively.
Succ.@1 is the fraction of objects lifted on the first grasp attempt with the gripper in contact with the target part.

\subsection{Policy learning}
\label{supp:protocol_policy}

\paragrapht{Datasets and setup.}
On LIBERO-10~\cite{liu2023libero}, we train on all 50 demonstrations per task using $128\times128$ RGB-D observations from the scene and wrist cameras.
Adapt3R~\cite{wilcox2025adapt3r} extracts a $32\times32$ feature map per view using CLIP~\cite{radford2021learning} RN50, a backbone unseen during \ours{} training.
All methods use the simulator depth and camera poses to lift image features to 3D.
Before lifting, \ours{} uses pointmaps derived from the same depth and poses to jointly upsample the two feature maps to the input resolution.
For all methods, we train the BAKU~\cite{haldar2024baku} policy from scratch using Adapt3R's official implementation and reported training settings.
In the \ours{} setting, both CLIP RN50 and \ours{} are kept frozen.

\paragrapht{Baselines and metrics.}
The original Adapt3R baseline uses the native feature maps directly, whereas Bilinear and AnyUp~\cite{wimmer2026anyup} upsample each view's feature map independently to the input resolution.
We report the success rate over the 10 tasks with 10 rollouts per task (up to 300 environment steps per rollout), using the same initial states for all methods.

\subsection{Properties of multi-view upsampled features}
\label{sec:supp_proto_props}
\begin{table*}[t]
    \centering
    \caption{\textbf{Multi-view 2D open-vocabulary semantic segmentation on ScanNet~\cite{dai2017scannet}.}
    Runtime (including per-scene fitting) and peak memory (for LSeg) are measured per 2-view set on an NVIDIA B200 GPU; the 2-view column uses a shared 160-pair subset.
    Darker and lighter shading denote best and second-best ranked results.
    $^*$Single-view VFM inference.
    $^\dagger$Instance-supervised reference (\rg{grey}).}
    \label{tab:supp_open_vocab_scannet}
    \vspace{-5pt}
    \setlength{\tabcolsep}{3pt}
    \resizebox{\textwidth}{!}{%
    \begin{tabular}{lc|cccccccccc|cccccccccc|cc}
        \toprule
        \multirow{3}{*}{Methods}
        & \multirow{3}{*}{\shortstack{Feed\\Forward}}
        & \multicolumn{10}{c|}{\textbf{LSeg}} & \multicolumn{10}{c|}{\textbf{PixelCLIP}} & \multirow{3}{*}{\shortstack{Time$\downarrow$\\(2 views)}} & \multirow{3}{*}{\shortstack{Mem.$\downarrow$\\(GB)}} \\
        & & \multicolumn{2}{c}{2 views} & \multicolumn{2}{c}{4 views} & \multicolumn{2}{c}{8 views} & \multicolumn{2}{c}{12 views} & \multicolumn{2}{c|}{16 views}
          & \multicolumn{2}{c}{2 views} & \multicolumn{2}{c}{4 views} & \multicolumn{2}{c}{8 views} & \multicolumn{2}{c}{12 views} & \multicolumn{2}{c|}{16 views} & & \\
        \cmidrule(lr){3-4} \cmidrule(lr){5-6} \cmidrule(lr){7-8} \cmidrule(lr){9-10} \cmidrule(lr){11-12}
        \cmidrule(lr){13-14} \cmidrule(lr){15-16} \cmidrule(lr){17-18} \cmidrule(lr){19-20} \cmidrule(lr){21-22}
        & & mIoU$\uparrow$ & Acc$\uparrow$ & mIoU$\uparrow$ & Acc$\uparrow$ & mIoU$\uparrow$ & Acc$\uparrow$ & mIoU$\uparrow$ & Acc$\uparrow$ & mIoU$\uparrow$ & Acc$\uparrow$
          & mIoU$\uparrow$ & Acc$\uparrow$ & mIoU$\uparrow$ & Acc$\uparrow$ & mIoU$\uparrow$ & Acc$\uparrow$ & mIoU$\uparrow$ & Acc$\uparrow$ & mIoU$\uparrow$ & Acc$\uparrow$ & & \\[1pt]
        \midrule
        \rg{IGGT$^\dagger$}~\cite{li2025iggt} & \rg{\ding{51}}
            & \rg{54.64} & \rg{78.92} & \rg{51.65} & \rg{76.84} & \rg{46.53} & \rg{71.85} & \rg{39.14} & \rg{64.73} & \rg{42.31} & \rg{67.62}
            & \rg{49.27} & \rg{84.59} & \rg{46.98} & \rg{82.29} & \rg{42.53} & \rg{75.83} & \rg{38.93} & \rg{72.50} & \rg{41.47} & \rg{76.35} & \rg{17.0\,s} & \rg{12.0} \\
        \midrule
        LSeg~\cite{li2022language} / PixelCLIP~\cite{shin2024towards}$^*$ & --
            & 53.27 & 80.64 & 53.88 & 80.76 & 53.88 & 80.76 & 53.88 & 80.76 & 53.88 & 80.76
            & 39.47 & 82.31 & 39.62 & 82.71 & 39.62 & 82.71 & 39.62 & 82.71 & 39.62 & 82.71 & 12.4\,ms & 1.9 \\
        \midrule
        NeRF-DFF~\cite{kobayashi2022decomposing} & \ding{55}
            & \snd 53.86 & 80.08 & \snd 53.95 & 80.45 & \snd 52.40 & 79.65 & \snd 52.78 & 79.29 & \snd 52.59 & 79.01
            & 41.83 & 82.41 & 42.94 & 82.80 & 43.19 & 82.60 & 43.83 & \snd 81.97 & 44.05 & \snd 80.91 & 37.6\,s & 8.1 \\
        Feature-3DGS~\cite{zhou2024feature} & \ding{55}
            & 40.84 & 80.41 & 40.41 & \snd 80.72 & 43.77 & \snd 81.11 & 46.03 & \snd 81.29 & 42.19 & \snd 81.27
            & 25.57 & 79.16 & 25.76 & 79.81 & 26.06 & 80.23 & 26.58 & 80.53 & 25.75 & 80.68 & 285\,s & 2.1 \\
        \midrule
        LSM~\cite{fan2024large} & \ding{51}
            & 52.13 & \snd 80.59 & -- & -- & -- & -- & -- & -- & -- & --
            & 36.92 & 78.31 & -- & -- & -- & -- & -- & -- & -- & -- & 70.9\,ms & 4.4 \\
        C3G~\cite{an2026learning} & \ding{51}
            & 51.65 & 78.91 & 52.10 & 78.71 & 52.13 & 78.82 & 47.53 & 74.27 & 46.14 & 73.24
            & \fst 48.86 & \snd 84.74 & \fst 50.60 & \snd 85.84 & \snd 50.64 & \snd 85.61 & \snd 47.43 & 81.66 & \snd 46.73 & 80.44 & 36.2\,s & 6.1 \\
        \textbf{ManyUp (Ours)} & \ding{51}
            & \fst 54.23 & \fst 80.86 & \fst 55.30 & \fst 81.39 & \fst 55.51 & \fst 81.53 & \fst 55.60 & \fst 81.58 & \fst 56.07 & \fst 81.80
            & \snd 48.15 & \fst 85.48 & \snd 50.31 & \fst 86.45 & \fst 51.21 & \fst 86.89 & \fst 51.34 & \fst 86.89 & \fst 51.75 & \fst 87.06 & 380\,ms & 6.8 \\
        \bottomrule
    \end{tabular}%
    }
    \vspace{-5pt}
\end{table*}

\begin{table*}[t]
    \centering
    \caption{\textbf{Multi-view 2D open-vocabulary semantic segmentation on Replica~\cite{straub2019replica}.}
    Notation and ranking follow \cref{tab:supp_open_vocab_scannet}: $^*$single-view VFM inference and $^\dagger$instance-supervised reference (\rg{grey}) are unranked.}
    \label{tab:supp_open_vocab_replica}
    \vspace{-5pt}
    \setlength{\tabcolsep}{3pt}
    \resizebox{\textwidth}{!}{%
    \begin{tabular}{lc|cccccccccc|cccccccccc}
        \toprule
        \multirow{3}{*}{Methods}
        & \multirow{3}{*}{\shortstack{Feed\\Forward}}
        & \multicolumn{10}{c|}{\textbf{LSeg}} & \multicolumn{10}{c}{\textbf{PixelCLIP}} \\
        & & \multicolumn{2}{c}{2 views} & \multicolumn{2}{c}{4 views} & \multicolumn{2}{c}{8 views} & \multicolumn{2}{c}{12 views} & \multicolumn{2}{c|}{16 views}
          & \multicolumn{2}{c}{2 views} & \multicolumn{2}{c}{4 views} & \multicolumn{2}{c}{8 views} & \multicolumn{2}{c}{12 views} & \multicolumn{2}{c}{16 views} \\
        \cmidrule(lr){3-4} \cmidrule(lr){5-6} \cmidrule(lr){7-8} \cmidrule(lr){9-10} \cmidrule(lr){11-12}
        \cmidrule(lr){13-14} \cmidrule(lr){15-16} \cmidrule(lr){17-18} \cmidrule(lr){19-20} \cmidrule(lr){21-22}
        & & mIoU$\uparrow$ & Acc$\uparrow$ & mIoU$\uparrow$ & Acc$\uparrow$ & mIoU$\uparrow$ & Acc$\uparrow$ & mIoU$\uparrow$ & Acc$\uparrow$ & mIoU$\uparrow$ & Acc$\uparrow$
          & mIoU$\uparrow$ & Acc$\uparrow$ & mIoU$\uparrow$ & Acc$\uparrow$ & mIoU$\uparrow$ & Acc$\uparrow$ & mIoU$\uparrow$ & Acc$\uparrow$ & mIoU$\uparrow$ & Acc$\uparrow$ \\[1pt]
        \midrule
        \rg{IGGT$^\dagger$}~\cite{li2025iggt} & \rg{\ding{51}}
            & \rg{66.86} & \rg{88.82} & \rg{60.42} & \rg{82.02} & \rg{48.59} & \rg{67.33} & \rg{51.67} & \rg{73.90} & \rg{58.49} & \rg{77.56}
            & \rg{70.96} & \rg{90.72} & \rg{62.21} & \rg{83.13} & \rg{50.41} & \rg{69.70} & \rg{52.45} & \rg{73.76} & \rg{59.80} & \rg{79.51} \\
        \midrule
        LSeg~\cite{li2022language} / PixelCLIP~\cite{shin2024towards}$^*$ & --
            & 62.81 & 88.56 & 62.81 & 88.56 & 62.81 & 88.56 & 62.81 & 88.56 & 62.81 & 88.56
            & 59.53 & 86.60 & 59.53 & 86.60 & 59.53 & 86.60 & 59.53 & 86.60 & 59.53 & 86.60 \\
        \midrule
        NeRF-DFF~\cite{kobayashi2022decomposing} & \ding{55}
            & 59.70 & 87.47 & 59.97 & 88.39 & \snd 63.17 & 88.40 & 60.50 & 88.48 & 58.71 & 87.52
            & \snd 62.48 & \snd 87.70 & 62.56 & \snd 88.70 & \snd 64.50 & \snd 89.11 & \snd 61.81 & \snd 87.33 & \snd 62.93 & \snd 88.22 \\
        Feature-3DGS~\cite{zhou2024feature} & \ding{55}
            & 59.88 & \snd 88.39 & 60.49 & \snd 88.84 & 62.16 & \snd 89.58 & \snd 62.23 & \snd 89.85 & \snd 62.55 & \snd 90.13
            & 53.85 & 85.27 & 54.01 & 85.36 & 54.40 & 85.71 & 54.68 & 85.98 & 54.51 & 85.83 \\
        \midrule
        LSM~\cite{fan2024large} & \ding{51}
            & 59.31 & 87.11 & -- & -- & -- & -- & -- & -- & -- & --
            & 29.36 & 48.52 & -- & -- & -- & -- & -- & -- & -- & -- \\
        C3G~\cite{an2026learning} & \ding{51}
            & \snd 60.14 & 86.03 & \snd 61.38 & 86.77 & 60.77 & 85.79 & 57.38 & 83.48 & 58.19 & 83.97
            & 62.42 & 87.23 & \snd 62.67 & 87.78 & 61.41 & 85.16 & 60.51 & 84.19 & 60.40 & 84.57 \\
        \textbf{ManyUp (Ours)} & \ding{51}
            & \fst 65.08 & \fst 89.53 & \fst 67.25 & \fst 90.44 & \fst 68.22 & \fst 90.80 & \fst 67.81 & \fst 91.05 & \fst 68.48 & \fst 91.05
            & \fst 67.24 & \fst 89.74 & \fst 67.93 & \fst 90.07 & \fst 68.47 & \fst 90.29 & \fst 69.57 & \fst 91.05 & \fst 70.92 & \fst 91.07 \\
        \bottomrule
    \end{tabular}%
    }
    \vspace{-10pt}
\end{table*}

\paragrapht{Multi-view consistency.}
In Tab.~\ref{tab:feat_props}, we evaluate all methods on DINOv2 ViT-S/14 (with registers)~\cite{oquab2023dinov2, darcet2024vision} features across the multi-view correspondence benchmark of MVFM~\cite{segre2026multi}, comprising $50$ held-out ScanNet++~\cite{yeshwanth2023scannet++} validation scenes ($20$ four-view tuples per scene).
All methods upsample the backbone features to $256 \times 256$: the per-view upsamplers (Bilinear and AnyUp~\cite{wimmer2026anyup}) process each view independently, whereas MVFM and \ours{} process each $4$-view tuple jointly using camera parameters and pointmaps predicted by VGGT-$\Omega$~\cite{wang2026vggt}, respectively.
Across all view pairs in each tuple, we measure the cosine similarity (Cos.\ sim.) between features at ground-truth 3D correspondences, along with PCK@1 and PCK@2, the percentages of source points whose nearest-neighbor feature match falls within $1$ or $2$ pixels of the ground-truth location in the target view.

\paragrapht{Semantic preservation.}
On the same evaluation views, Base sim.\ measures the cosine similarity between each method's output (average-pooled back to the coarse patch grid) and the original DINOv2 patch tokens.
Following AnyUp~\cite{wimmer2026anyup}, linear-probe mIoU instead evaluates on overlapping validation view pairs using a frozen linear segmentation head trained solely on the original patch tokens on the ScanNet++ 100-class split of FiT3D~\cite{yue2024improving}, where MVFM uses the dataset camera poses and \ours{} uses VGGT-$\Omega$ pointmaps.

\paragrapht{Cross-view consistency and geometry-aware attention.}
For the ablations in Tab.~\ref{tab:ablation_consistency}, we train each learned variant for $5{,}000$ iterations following \textbf{\S~\ref{sec:exp_setup}} and \textbf{\S~\ref{sec:supp_train}}.
\textit{Pixel-level (Ours)} applies $\mathcal{L}_{\text{cons}}$ at the upsampled output resolution, \textit{Patch-level} average-pools the output back to the backbone's patch grid before computing $\mathcal{L}_{\text{cons}}$, and \textit{None} omits it.
Keeping 3D $K$-NN retrieval fixed, w/o $s_{\text{RoPE}}$ disables 3D RoPE rotation on queries and keys, and w/o $b_{\text{ext}}$ removes the patch extent bias.
The training-free $b_{\text{ext}}$-only baseline uses solely $b_{\text{ext}}$ in \cref{eq:supp_bext} with $\beta_h=1$ to aggregate frozen VFM tokens over the same 3D neighbors.
We evaluate all variants on (i) 2D open-vocabulary segmentation on Replica with PixelCLIP~\cite{shin2024towards} at $4$ and $16$ views, (ii) $4$-view correspondence on ScanNet++ under the $4$-view setup above, and (iii) training-free 3D part segmentation on ShapeNetPart under COPS~\cite{garosi20253d}, using DINOv3 ViT-H+/16~\cite{simeoni2025dinov3} for (ii) and (iii).
We use VGGT-$\Omega$ pointmaps on Replica and ScanNet++ and pointmaps derived from rendered depth and camera poses on ShapeNetPart.
\newpage

\section{Additional quantitative results}
\label{sec:supp_quant}

\subsection{Open-vocabulary semantic segmentation}
\label{sec:supp_quant_ov}

\paragrapht{2D open-vocabulary semantic segmentation.}
Tables~\ref{tab:supp_open_vocab_scannet} and~\ref{tab:supp_open_vocab_replica} report the full results across $N \in \{2, 4, 8, 12, 16\}$ input views on ScanNet~\cite{dai2017scannet} and Replica~\cite{straub2019replica}.
At $N = 2$ views, we additionally compare against the $2$-view feed-forward baseline LSM~\cite{fan2024large}, using its official pretrained weights for LSeg~\cite{li2022language} and a checkpoint fine-tuned on ScanNet for PixelCLIP~\cite{shin2024towards}. \ours{} outperforms LSM across all $2$-view settings (while LSM's ScanNet-tuned PixelCLIP model transfers poorly to Replica) and improves as $N$ grows to reach its highest mIoU and accuracy at $N = 16$ on both datasets and backbones, whereas C3G~\cite{an2026learning} and IGGT~\cite{li2025iggt} degrade at larger view counts.
Table~\ref{tab:supp_open_vocab_scannet} also reports $2$-view runtime and peak GPU memory, showing that \ours{} runs in well under a second whereas IGGT, C3G with test-time pose alignment, and the per-scene optimized baselines require tens to hundreds of seconds.

\begin{table}[t]
    \centering
    \caption{\textbf{3D open-vocabulary semantic segmentation on ScanNet~\cite{dai2017scannet}.}
    mIoU and mAcc (\%) under OpenScene~\cite{peng2023openscene} using lifted LSeg~\cite{li2022language} features (\textit{2D fusion}) and ensembling with its pretrained 3D model (\textit{+ 3D distill}).
    $^*$Unpooled LSeg reference (\rg{grey}).}
    \label{tab:supp_openscene}
    \vspace{-5pt}
    \small
    \setlength{\tabcolsep}{6pt}
    \begin{tabular}{l|cc|cc}
        \toprule
        \multirow{2}{*}{Methods}
          & \multicolumn{2}{c|}{\textbf{2D fusion}}
          & \multicolumn{2}{c}{\textbf{+ 3D distill}} \\
        \cmidrule(lr){2-3} \cmidrule(lr){4-5}
          & mIoU$\uparrow$ & mAcc$\uparrow$ & mIoU$\uparrow$ & mAcc$\uparrow$ \\[1pt]
        \midrule
        \rg{LSeg~\cite{li2022language}$^*$} & \rg{49.31} & \rg{62.04} & \rg{53.91} & \rg{66.10} \\
        \midrule
        Bilinear & \snd 49.32 & \snd 62.02 & \snd 53.91 & \snd 66.09 \\
        AnyUp~\cite{wimmer2026anyup} & 48.51 & 60.23 & 53.74 & 65.57 \\
        \textbf{ManyUp (Ours)} & \fst 50.04 & \fst 62.79 & \fst 54.29 & \fst 66.59 \\
        \bottomrule
    \end{tabular}
    \vspace{-10pt}
\end{table}

\begin{table*}[t]
    \centering
    \caption{\textbf{Open-vocabulary semantic segmentation with ProxyCLIP~\cite{lan2024proxyclip} across unseen proxy backbones.}
    mIoU and pixel accuracy (\%) under the protocol of \textbf{\S~\ref{sec:supp_proto_ov}}.
    \emph{ProxyCLIP} denotes the original pipeline, and $+$ rows upsample its output features before text matching.}
    \label{tab:supp_proxyclip}
    \vspace{-5pt}
    \setlength{\tabcolsep}{3pt}
    \resizebox{\textwidth}{!}{%
    \begin{tabular}{l|cccccccc|cccccccc}
        \toprule
        \multirow{3}{*}{Methods}
          & \multicolumn{8}{c|}{\textbf{ScanNet}}
          & \multicolumn{8}{c}{\textbf{Replica}} \\
          & \multicolumn{2}{c}{2 views} & \multicolumn{2}{c}{4 views} & \multicolumn{2}{c}{8 views} & \multicolumn{2}{c|}{16 views}
          & \multicolumn{2}{c}{2 views} & \multicolumn{2}{c}{4 views} & \multicolumn{2}{c}{8 views} & \multicolumn{2}{c}{16 views} \\
        \cmidrule(lr){2-3} \cmidrule(lr){4-5} \cmidrule(lr){6-7} \cmidrule(lr){8-9}
        \cmidrule(lr){10-11} \cmidrule(lr){12-13} \cmidrule(lr){14-15} \cmidrule(lr){16-17}
          & mIoU$\uparrow$ & Acc$\uparrow$ & mIoU$\uparrow$ & Acc$\uparrow$ & mIoU$\uparrow$ & Acc$\uparrow$ & mIoU$\uparrow$ & Acc$\uparrow$
          & mIoU$\uparrow$ & Acc$\uparrow$ & mIoU$\uparrow$ & Acc$\uparrow$ & mIoU$\uparrow$ & Acc$\uparrow$ & mIoU$\uparrow$ & Acc$\uparrow$ \\[1pt]
        \midrule
        \multicolumn{17}{l}{\textit{Proxy: DINOv2 ViT-B/14 (reg)}} \\
        ProxyCLIP~\cite{lan2024proxyclip} & 31.03 & 58.96 & 31.03 & 58.96 & 31.03 & 58.96 & 31.03 & 58.96 & 56.67 & 82.89 & 56.67 & 82.89 & 56.67 & 82.89 & 56.67 & 82.89 \\
        \quad + Bilinear & 31.10 & 58.98 & 31.10 & 58.98 & 31.10 & 58.98 & 31.10 & 58.98 & 56.77 & 82.90 & 56.77 & 82.90 & 56.77 & 82.90 & 56.77 & 82.90 \\
        \quad + AnyUp~\cite{wimmer2026anyup} & \snd 33.01 & \snd 59.90 & \snd 33.01 & \snd 59.90 & \snd 33.01 & \snd 59.90 & \snd 33.01 & \snd 59.90 & \fst 59.75 & \snd 84.07 & \fst 59.75 & 84.07 & \snd 59.75 & 84.07 & \snd 59.75 & 84.07 \\
        \quad + NAF~\cite{chambon2026naf} & 32.44 & 59.67 & 32.44 & 59.67 & 32.44 & 59.67 & 32.44 & 59.67 & \snd 59.60 & \fst 84.40 & 59.60 & \fst 84.40 & 59.60 & \snd 84.40 & 59.60 & \snd 84.40 \\
        \quad \textbf{+ \ours{} (Ours)} & \fst 34.91 & \fst 61.69 & \fst 35.50 & \fst 62.05 & \fst 35.96 & \fst 62.09 & \fst 35.99 & \fst 62.18 & 57.86 & 83.05 & \snd 59.71 & \snd 84.34 & \fst 60.85 & \fst 85.24 & \fst 63.92 & \fst 86.91 \\
        \midrule
        \multicolumn{17}{l}{\textit{Proxy: DINO ViT-B/8}} \\
        ProxyCLIP~\cite{lan2024proxyclip} & 33.45 & 62.07 & 33.45 & 62.07 & 33.45 & 62.07 & 33.45 & 62.07 & 60.41 & 85.57 & 60.41 & 85.57 & 60.41 & 85.57 & 60.41 & 85.57 \\
        \quad + Bilinear & 33.49 & 62.08 & 33.49 & 62.08 & 33.49 & 62.08 & 33.49 & 62.08 & 60.55 & 85.57 & 60.55 & 85.57 & 60.55 & 85.57 & 60.55 & 85.57 \\
        \quad + AnyUp~\cite{wimmer2026anyup} & \snd 34.92 & \snd 62.47 & \snd 34.92 & \snd 62.47 & \snd 34.92 & \snd 62.47 & \snd 34.92 & \snd 62.47 & 62.71 & 86.28 & 62.71 & 86.28 & 62.71 & 86.28 & 62.71 & 86.28 \\
        \quad + NAF~\cite{chambon2026naf} & 34.35 & 62.46 & 34.35 & 62.46 & 34.35 & 62.46 & 34.35 & 62.46 & \snd 62.89 & \fst 86.70 & \snd 62.89 & \snd 86.70 & \snd 62.89 & \snd 86.70 & \snd 62.89 & \snd 86.70 \\
        \quad \textbf{+ \ours{} (Ours)} & \fst 35.63 & \fst 63.17 & \fst 36.42 & \fst 63.66 & \fst 37.40 & \fst 63.80 & \fst 37.35 & \fst 63.79 & \fst 63.85 & \snd 86.66 & \fst 64.41 & \fst 87.29 & \fst 65.11 & \fst 87.76 & \fst 66.98 & \fst 89.04 \\
        \midrule
        \multicolumn{17}{l}{\textit{Proxy: MAE ViT-B/16}} \\
        ProxyCLIP~\cite{lan2024proxyclip} & 23.72 & 52.82 & 23.72 & 52.82 & 23.72 & 52.82 & 23.72 & 52.82 & 36.76 & 70.36 & 36.76 & 70.36 & 36.76 & 70.36 & 36.76 & 70.36 \\
        \quad + Bilinear & 23.84 & 52.84 & 23.84 & 52.84 & 23.84 & 52.84 & 23.84 & 52.84 & 36.91 & 70.40 & 36.91 & 70.40 & 36.91 & 70.40 & 36.91 & 70.40 \\
        \quad + AnyUp~\cite{wimmer2026anyup} & \snd 24.98 & \snd 53.33 & \snd 24.98 & \snd 53.33 & \snd 24.98 & \snd 53.33 & \snd 24.98 & \snd 53.33 & \fst 37.94 & \fst 71.14 & \fst 37.94 & \fst 71.14 & \snd 37.94 & \snd 71.14 & \snd 37.94 & \snd 71.14 \\
        \quad + NAF~\cite{chambon2026naf} & 24.34 & 53.05 & 24.34 & 53.05 & 24.34 & 53.05 & 24.34 & 53.05 & \snd 37.66 & 70.92 & \snd 37.66 & \snd 70.92 & 37.66 & 70.92 & 37.66 & 70.92 \\
        \quad \textbf{+ \ours{} (Ours)} & \fst 25.93 & \fst 54.26 & \fst 26.90 & \fst 54.83 & \fst 27.37 & \fst 54.41 & \fst 28.16 & \fst 54.88 & 36.83 & \snd 71.00 & 37.24 & 70.64 & \fst 38.71 & \fst 73.14 & \fst 40.11 & \fst 73.47 \\
        \bottomrule
    \end{tabular}%
    }
    \vspace{-5pt}
\end{table*}
\begin{table*}[t]
    \centering
    \caption{\textbf{Open-vocabulary semantic segmentation with RADSeg~\cite{alama2026radseg} on an unseen C-RADIOv3-B~\cite{ranzinger2024radio, heinrich2025radiov2} backbone.}
    mIoU and pixel accuracy (\%) under the protocol of \textbf{\S~\ref{sec:supp_proto_ov}}.
    \emph{RADSeg} denotes the original pipeline, and $+$ rows upsample its projected features before classification.}
    \label{tab:supp_radseg}
    \vspace{-5pt}
    \setlength{\tabcolsep}{3pt}
    \resizebox{\textwidth}{!}{%
    \begin{tabular}{l|cccccccc|cccccccc}
        \toprule
        \multirow{3}{*}{Methods}
        & \multicolumn{8}{c|}{\textbf{ScanNet}}
        & \multicolumn{8}{c}{\textbf{Replica}} \\
        & \multicolumn{2}{c}{2 views} & \multicolumn{2}{c}{4 views} & \multicolumn{2}{c}{8 views} & \multicolumn{2}{c|}{16 views}
        & \multicolumn{2}{c}{2 views} & \multicolumn{2}{c}{4 views} & \multicolumn{2}{c}{8 views} & \multicolumn{2}{c}{16 views} \\
        \cmidrule(lr){2-3} \cmidrule(lr){4-5} \cmidrule(lr){6-7} \cmidrule(lr){8-9}
        \cmidrule(lr){10-11} \cmidrule(lr){12-13} \cmidrule(lr){14-15} \cmidrule(lr){16-17}
        & mIoU$\uparrow$ & Acc$\uparrow$ & mIoU$\uparrow$ & Acc$\uparrow$ & mIoU$\uparrow$ & Acc$\uparrow$ & mIoU$\uparrow$ & Acc$\uparrow$
        & mIoU$\uparrow$ & Acc$\uparrow$ & mIoU$\uparrow$ & Acc$\uparrow$ & mIoU$\uparrow$ & Acc$\uparrow$ & mIoU$\uparrow$ & Acc$\uparrow$ \\[1pt]
        \midrule
        RADSeg~\cite{alama2026radseg}
            & 46.54 & 72.55 & 46.54 & 72.55 & 46.54 & 72.55 & 46.54 & 72.55
            & 65.60 & 88.22 & 65.60 & 88.22 & 65.60 & 88.22 & 65.60 & 88.22 \\
        \midrule
        + Bilinear
            & 46.53 & 72.63 & 46.53 & 72.63 & 46.53 & 72.63 & 46.53 & 72.63
            & 65.81 & 88.39 & 65.81 & 88.39 & 65.81 & 88.39 & 65.81 & 88.39 \\
        + AnyUp~\cite{wimmer2026anyup}
            & \snd 48.34 & \snd 73.71 & \snd 48.34 & \snd 73.71 & \snd 48.34 & \snd 73.71 & \snd 48.34 & \snd 73.71
            & 68.32 & 89.36 & 68.32 & 89.36 & 68.32 & 89.36 & 68.32 & 89.36 \\
        + NAF~\cite{chambon2026naf}
            & 48.14 & 73.45 & 48.14 & 73.45 & 48.14 & 73.45 & 48.14 & 73.45
            & \fst 69.37 & \fst 89.88 & \snd 69.37 & \snd 89.88 & \snd 69.37 & \snd 89.88 & \snd 69.37 & \snd 89.88 \\
        \midrule
        \textbf{+ \ours{} (Ours)}
            & \fst 50.09 & \fst 74.14 & \fst 50.17 & \fst 74.27 & \fst 50.66 & \fst 74.56 & \fst 51.33 & \fst 74.79
            & \snd 69.35 & \snd 89.44 & \fst 69.66 & \fst 90.01 & \fst 69.99 & \fst 90.09 & \fst 70.05 & \fst 90.17 \\
        \bottomrule
    \end{tabular}%
    }
    \vspace{-10pt}
\end{table*}

\paragrapht{3D open-vocabulary semantic segmentation.}
Beyond the 3D linear-probing evaluation in Tab.~\ref{tab:linprobe_3d}, we further demonstrate training-free 3D open-vocabulary semantic segmentation by lifting language-aligned LSeg~\cite{li2022language} features.
Table~\ref{tab:supp_openscene} evaluates 3D open-vocabulary semantic segmentation across the $312$ validation scenes of ScanNet~\cite{dai2017scannet} ($20$ classes) following OpenScene~\cite{peng2023openscene} under both 2D-to-3D fusion (\textit{2D fusion}) and 2D--3D ensembling with its official pretrained 3D distilled model (\textit{+ 3D distill}).
To compare upsamplers on a shared low-resolution input, each $240 \times 320$ LSeg feature map is average-pooled to $120 \times 160$ and upsampled back to the original resolution before lifting to 3D, with \ours{} processing all views of each scene jointly in a single forward pass.
While per-view upsampling with AnyUp~\cite{wimmer2026anyup} falls below bilinear interpolation, \ours{} achieves the highest mIoU and mAcc in both settings, even surpassing direct lifting of the unpooled LSeg feature maps.

\paragrapht{ProxyCLIP for open-vocabulary segmentation.}
We also test plugging \ours{} into the training-free open-vocabulary segmentation pipeline ProxyCLIP~\cite{lan2024proxyclip}, which aligns CLIP~\cite{radford2021learning} ViT-B/16 features using patch affinities from a frozen proxy VFM.
Under the multi-view protocol of \textbf{\S~\ref{sec:supp_proto_ov}} on ScanNet and Replica, we feed full $336 \times 336$ views without sliding-window tiling, keep all ProxyCLIP settings fixed, and replace its coarse score interpolation by upsampling the language-aligned output features by $8\times$ before text matching.
We evaluate three proxy backbones unseen during \ours{} training, namely DINOv2 ViT-B/14 with registers~\cite{oquab2023dinov2, darcet2024vision}, DINO ViT-B/8~\cite{caron2021emerging}, and MAE ViT-B/16~\cite{he2022masked}, against bilinear feature upsampling and per-view AnyUp~\cite{wimmer2026anyup} and NAF~\cite{chambon2026naf}.
As shown in \cref{tab:supp_proxyclip}, learned per-view upsamplers improve over both original ProxyCLIP and bilinear feature upsampling, yet remain fixed across view counts.
In contrast, \ours{} benefits from multi-view aggregation, achieving the highest mIoU in 20 of the 24 settings and ranking first across all datasets and unseen proxy backbones from 8 views onward.

\begin{table*}[t]
  \centering
  \caption{\textbf{Training-free 3D part segmentation with feature-agnostic upsamplers across four backbones.}
  COPS~\cite{garosi20253d} mIoU (\%) before GFA (\textbf{\S~\ref{supp:protocol_part}}), evaluated without backbone-specific retraining.
  $^\dagger$Unseen during \ours{} training. Rankings are determined before rounding.}
  \label{tab:supp_part_seg_agnostic}
  \vspace{-5pt}
  \setlength{\tabcolsep}{6pt}
  \resizebox{\textwidth}{!}{%
  \begin{tabular}{l|cc|cc|cc|cc}
    \toprule
    \multirow{2}{*}{Methods}
    & \multicolumn{2}{c|}{\textbf{DINOv2 ViT-S/14 (no reg)$^\dagger$}}
    & \multicolumn{2}{c|}{\textbf{DINOv2 ViT-S/14 (reg)}}
    & \multicolumn{2}{c|}{\textbf{DINOv3 ViT-S+/16$^\dagger$}}
    & \multicolumn{2}{c}{\textbf{DINOv3 ViT-H+/16}} \\
    \cmidrule(lr){2-3} \cmidrule(lr){4-5} \cmidrule(lr){6-7} \cmidrule(lr){8-9}
    & ShapeNetPart & PartNetE & ShapeNetPart & PartNetE & ShapeNetPart & PartNetE & ShapeNetPart & PartNetE \\[1pt]
    \midrule
    Bilinear
        & 64.3 & 51.4 & 62.0 & 51.5 & 63.7 & 49.6 & 65.8 & 50.0 \\
    Bicubic
        & 62.8 & 50.9 & 60.9 & 51.3 & \snd 64.4 & 50.1 & 66.2 & 50.3 \\
    AnyUp~\cite{wimmer2026anyup}
        & \snd 68.4 & \snd 53.4 & 62.3 & \snd 52.6 & 63.5 & \fst 50.4 & 63.9 & 50.6 \\
    NAF~\cite{chambon2026naf}
        & 66.2 & 52.2 & \snd 62.9 & 52.3 & 64.2 & 49.9 & \snd 66.3 & 50.5 \\
    AnchorUp~\cite{horikawa2026anchorup}
        & 65.5 & 51.9 & 62.3 & 52.4 & 63.1 & 49.5 & 65.6 & 50.0 \\
    Upsample Anything~\cite{seo2026upsample}
        & 63.4 & 51.5 & 61.0 & 51.3 & 61.9 & \snd 50.4 & 63.9 & \snd 51.0 \\
    \midrule
    \textbf{\ours{} (Ours)}
        & \fst 72.1 & \fst 53.6 & \fst 71.1 & \fst 53.2 & \fst 69.7 & 49.8 & \fst 71.2 & \fst 51.9 \\
    \bottomrule
  \end{tabular}%
  }
  \vspace{-5pt}
\end{table*}

\begin{table}[t]
  \centering
  \caption{\textbf{Training-free 3D part segmentation with backbone-specific upsamplers and 3D-aware encoders.}
  COPS~\cite{garosi20253d} mIoU (\%) before GFA (\textbf{\S~\ref{supp:protocol_part}}), using official per-backbone checkpoints for baselines and one frozen checkpoint for \ours{}.
  $^\dagger$Unseen during \ours{} training.}
  \label{tab:supp_part_seg_specific}
  \vspace{-5pt}
  \small
  \setlength{\tabcolsep}{4pt}
  \begin{tabular}{l|cc}
    \toprule
    Methods & ShapeNetPart & PartNetE \\
    \midrule
    \multicolumn{3}{l}{\textit{DINOv2 ViT-S/14 (reg) backbone}} \\
    Bilinear
        & 62.0 & 51.5 \\
    JAFAR~\cite{couairon2026jafar}
        & \snd 63.6 & \snd 53.0 \\
    LoftUp~\cite{huang2025loftup}
        & 59.4 & 52.2 \\
    FiT3D~\cite{yue2024improving} + Bilinear
        & 57.5 & 48.8 \\
    MVFM~\cite{segre2026multi} + Bilinear
        & 58.1 & 46.1 \\
    FiT3D~\cite{yue2024improving} + AnyUp~\cite{wimmer2026anyup}
        & 58.5 & 50.6 \\
    MVFM~\cite{segre2026multi} + AnyUp~\cite{wimmer2026anyup}
        & 59.2 & 47.6 \\
    You~\etal~\cite{you2025multiview} + Bilinear
        & 61.2 & 48.0 \\
    \textbf{\ours{} (Ours)}
        & \fst 71.1 & \fst 53.2 \\
    \midrule
    \multicolumn{3}{l}{\textit{DINOv2 ViT-S/14 (no reg) backbone$^\dagger$}} \\
    Bilinear
        & \snd 64.3 & 51.4 \\
    SnD~\cite{shavin2026splat} + Bilinear
        & 61.8 & \snd 52.6 \\
    \textbf{\ours{} (Ours)}
        & \fst 72.1 & \fst 53.6 \\
    \midrule
    \multicolumn{3}{l}{\textit{DINOv3 ViT-S+/16 backbone$^\dagger$}} \\
    Bilinear
        & 63.7 & 49.6 \\
    UPLiFT~\cite{walmer2026uplift}
        & \snd 66.3 & \fst 50.6 \\
    ViT-Up~\cite{wandel2026vit}
        & 62.6 & \snd 50.5 \\
    JAFAR~\cite{couairon2026jafar}
        & 65.4 & \snd 50.5 \\
    \textbf{\ours{} (Ours)}
        & \fst 69.7 & 49.8 \\
    \bottomrule
  \end{tabular}
  \vspace{-10pt}
\end{table}
\begin{table}[t]
    \centering
    \caption{\textbf{Target-part IoU on all observed points vs.\ points unseen in the annotated view.}
    Category-balanced target-part IoU (\%) over all 16 PartNet-Mobility~\cite{xiang2020sapien} categories (IoU$_{\textrm{16}}$) and five small-part categories (IoU$_{\textrm{5}}$), evaluated on all points (Tab.~\ref{tab:part_seg_grasping}) vs.\ points occluded in the annotated view.}
    \label{tab:supp_grasp_unseen}
    \vspace{-5pt}
    \setlength{\tabcolsep}{4.5pt}
    \resizebox{\linewidth}{!}{%
    \begin{tabular}{l|cc|cc}
        \toprule
        \multirow{2}{*}{Methods}
          & \multicolumn{2}{c|}{\textbf{All points}}
          & \multicolumn{2}{c}{\textbf{Unseen points}} \\
        \cmidrule(lr){2-3} \cmidrule(lr){4-5}
          & IoU$_{\textrm{16}}$$\uparrow$ & IoU$_{\textrm{5}}$$\uparrow$
          & IoU$_{\textrm{16}}$$\uparrow$ & IoU$_{\textrm{5}}$$\uparrow$ \\[1pt]
        \midrule
        \multicolumn{5}{l}{\textit{DINOv3 ViT-H+/16 backbone}} \\
        Bilinear & 72.3 & 80.2 & 61.5 & 69.4 \\
        Bicubic & \snd 73.6 & \snd 81.7 & \snd 62.7 & 70.6 \\
        JBU~\cite{kopf2007joint} & 69.5 & 78.2 & 59.1 & 68.0 \\
        AnyUp~\cite{wimmer2026anyup} & 61.7 & 66.6 & 52.2 & 56.5 \\
        NAF~\cite{chambon2026naf} & 73.1 & 81.5 & 62.4 & \snd 71.2 \\
        \textbf{\ours{} (Ours)} & \fst 78.8 & \fst 86.1 & \fst 66.1 & \fst 73.7 \\
        \midrule
        \multicolumn{5}{l}{\textit{DINOv2 ViT-S/14 (reg) backbone}} \\
        Bilinear & 69.9 & 74.9 & 57.0 & 60.5 \\
        Bicubic & \snd 70.9 & \snd 75.4 & \snd 57.6 & \snd 60.8 \\
        AnyUp~\cite{wimmer2026anyup} & 62.7 & 67.2 & 51.8 & 54.1 \\
        FiT3D~\cite{yue2024improving} + Bilinear & 64.0 & 70.3 & 52.9 & 56.6 \\
        MVFM~\cite{segre2026multi} + Bilinear & 66.2 & 71.4 & 52.8 & 56.6 \\
        FiT3D~\cite{yue2024improving} + AnyUp~\cite{wimmer2026anyup} & 57.4 & 60.6 & 48.0 & 49.9 \\
        MVFM~\cite{segre2026multi} + AnyUp~\cite{wimmer2026anyup} & 58.6 & 61.8 & 47.8 & 48.7 \\
        \textbf{\ours{} (Ours)} & \fst 78.2 & \fst 84.7 & \fst 64.2 & \fst 70.1 \\
        \bottomrule
    \end{tabular}%
    }
    \vspace{-10pt}
\end{table}
\paragrapht{RADSeg for open-vocabulary segmentation.}
We further test plugging \ours{} into the training-free pipeline RADSeg~\cite{alama2026radseg}, which projects features from the unseen agglomerative C-RADIOv3-B~\cite{ranzinger2024radio, heinrich2025radiov2} backbone into the SigLIP~2~\cite{tschannen2025siglip} space for text matching.
Under the multi-view protocol of \textbf{\S~\ref{sec:supp_proto_ov}}, we keep all RADSeg settings fixed and replace its coarse probability interpolation by upsampling the projected features by $8\times$ before classification.
As shown in \cref{tab:supp_radseg}, learned per-view upsamplers AnyUp~\cite{wimmer2026anyup} and NAF~\cite{chambon2026naf} improve over both original RADSeg and bilinear feature upsampling while remaining constant across view counts.
In contrast, \ours{} improves steadily as more views are added, achieving the best mIoU and accuracy in 7 of the 8 settings and ranking first from 4 to 16 views on both datasets.

\subsection{3D part segmentation and grasping}
\label{supp:part_full}

\paragrapht{Additional baselines.}
\Cref{tab:supp_part_seg_agnostic,tab:supp_part_seg_specific} extend the training-free 3D part segmentation evaluation of Tab.~\ref{tab:part_seg_grasping} with additional baselines under the protocol of \textbf{\S~\ref{supp:protocol_part}}.
Table~\ref{tab:part_seg_grasping} focuses on feature-agnostic upsamplers that apply to any backbone and on the 3D-aware encoders closely related to \ours{}, and we complement it in two directions.
First, \cref{tab:supp_part_seg_agnostic} adds two recent feature-agnostic per-view upsamplers, AnchorUp~\cite{horikawa2026anchorup} and Upsample Anything~\cite{seo2026upsample}, which we evaluate on all four backbones alongside AnyUp and NAF.
Second, \cref{tab:supp_part_seg_specific} compares against methods tied to particular encoders, namely the backbone-specific upsamplers JAFAR~\cite{couairon2026jafar}, LoftUp~\cite{huang2025loftup}, UPLiFT~\cite{walmer2026uplift}, and ViT-Up~\cite{wandel2026vit}, and the 3D-aware encoders You~\etal~\cite{you2025multiview} and SnD~\cite{shavin2026splat}.
Since none of these methods provides an official checkpoint for DINOv3 ViT-H+/16, the main backbone of Tab.~\ref{tab:part_seg_grasping}, we add two backbones, DINOv2 ViT-S/14 without registers and DINOv3 ViT-S+/16, both unseen during \ours{} training, and use the official pretrained checkpoint for each reported method--backbone pair.
As in Tab.~\ref{tab:part_seg_grasping}, the newly added 3D-aware encoders You~\etal and SnD are followed by bilinear interpolation.
With a single checkpoint for all backbones, \ours{} consistently achieves the highest mIoU on ShapeNetPart and ranks first on PartNetE for three of the four backbones, remaining competitive even on the unseen DINOv3 ViT-S+/16.

\begin{table*}[t]
    \centering
    \caption{\textbf{Per-category 3D part segmentation on ShapeNetPart~\cite{yi2016scalable}.}
    COPS~\cite{garosi20253d} mIoU (\%) before GFA across all 2{,}874 test shapes and 16 categories.
    mIoU$_\mathrm{I}$ denotes the instance mean over all shapes, as in Tab.~\ref{tab:part_seg_grasping}, and mIoU$_\mathrm{C}$ denotes the category mean over the 16 categories.}
    \label{tab:supp_cat_snp}
    \vspace{-5pt}
    \setlength{\tabcolsep}{3.5pt}
    \resizebox{\textwidth}{!}{%
    \begin{tabular}{l|cc|cccccccccccccccc}
        \toprule
        Methods & \rotatebox{90}{mIoU$_\mathrm{I}$} & \rotatebox{90}{mIoU$_\mathrm{C}$} & \rotatebox{90}{Airplane} & \rotatebox{90}{Bag} & \rotatebox{90}{Cap} & \rotatebox{90}{Car} & \rotatebox{90}{Chair} & \rotatebox{90}{Earphone} & \rotatebox{90}{Guitar} & \rotatebox{90}{Knife} & \rotatebox{90}{Lamp} & \rotatebox{90}{Laptop} & \rotatebox{90}{Motorbike} & \rotatebox{90}{Mug} & \rotatebox{90}{Pistol} & \rotatebox{90}{Rocket} & \rotatebox{90}{Skateboard} & \rotatebox{90}{Table} \\[1pt]
        \midrule
        \multicolumn{19}{l}{\textit{DINOv3 ViT-H+/16 backbone}} \\
        Bilinear & 65.8 & 55.7 & 61.3 & 41.2 & 66.7 & 32.7 & 76.0 & \snd 60.2 & \snd 64.2 & \snd 81.8 & 73.4 & 54.4 & 25.9 & 39.2 & 47.4 & 43.9 & 54.8 & 68.4 \\
        Bicubic & 66.2 & \snd 56.6 & \snd 62.3 & \fst 47.2 & \snd 69.4 & \snd 33.2 & 76.4 & 59.7 & \fst 64.7 & \fst 82.1 & 73.2 & 54.1 & 26.3 & 39.5 & 47.3 & \snd 44.3 & \snd 56.6 & 68.8 \\
        JBU~\cite{kopf2007joint} & \snd 66.3 & 55.8 & 61.0 & 41.3 & 65.4 & 32.8 & 76.7 & 57.7 & 63.6 & 81.2 & 73.4 & 57.5 & \snd 26.4 & \snd 39.6 & \snd 48.7 & 44.0 & 54.8 & 69.3 \\
        AnyUp~\cite{wimmer2026anyup} & 63.9 & 53.3 & 55.1 & 37.4 & 62.0 & 30.0 & 75.1 & 58.5 & 52.9 & 78.0 & 71.9 & \snd 63.5 & 23.4 & 36.2 & 48.6 & 41.5 & 50.0 & 68.3 \\
        NAF~\cite{chambon2026naf} & \snd 66.3 & 56.0 & 60.0 & \snd 41.4 & 68.0 & 32.6 & \snd 76.8 & 57.8 & 63.2 & 80.6 & \snd 73.6 & 61.5 & 25.8 & 39.0 & 48.6 & 43.0 & 54.1 & \snd 69.4 \\
        \textbf{\ours{} (Ours)} & \fst 71.2 & \fst 60.9 & \fst 62.8 & 40.5 & \fst 74.7 & \fst 37.5 & \fst 82.0 & \fst 65.7 & 64.0 & 80.4 & \fst 76.4 & \fst 81.4 & \fst 30.8 & \fst 40.0 & \fst 52.2 & \fst 48.2 & \fst 61.4 & \fst 75.5 \\
        \midrule
        \multicolumn{19}{l}{\textit{DINOv2 ViT-S/14 (reg) backbone}} \\
        Bilinear & 62.0 & 55.2 & \snd 52.9 & 54.1 & 73.8 & 27.9 & \snd 71.5 & 60.3 & 60.5 & 71.7 & \snd 72.9 & 66.0 & 22.2 & 41.4 & 45.9 & 37.0 & \snd 60.5 & 63.8 \\
        Bicubic & 60.9 & 53.6 & 50.8 & 54.4 & 73.7 & 27.2 & 71.1 & 55.7 & 56.0 & 65.5 & \snd 72.9 & 61.5 & 22.0 & 40.7 & 44.6 & \snd 38.0 & 59.6 & 63.7 \\
        AnyUp~\cite{wimmer2026anyup} & \snd 62.3 & \snd 56.1 & \snd 52.9 & \fst 56.9 & \fst 76.1 & \snd 28.7 & 70.8 & 59.7 & \snd 60.7 & \snd 76.6 & 72.8 & \snd 72.4 & 20.4 & \fst 46.5 & 47.7 & 34.9 & 56.9 & \snd 64.1 \\
        FiT3D~\cite{yue2024improving} + Bilinear & 57.5 & 50.9 & 42.8 & 46.5 & 66.5 & 27.6 & 65.4 & 61.8 & 54.0 & 71.5 & 72.5 & 50.8 & 22.6 & 43.6 & 40.4 & 33.3 & 53.2 & 61.3 \\
        MVFM~\cite{segre2026multi} + Bilinear & 58.1 & 51.8 & 41.9 & 42.1 & 64.5 & 26.9 & 67.3 & 61.0 & 52.9 & \snd 76.6 & 70.9 & 64.1 & 21.9 & 41.8 & 46.7 & 32.2 & 56.3 & 61.1 \\
        FiT3D~\cite{yue2024improving} + AnyUp~\cite{wimmer2026anyup} & 58.5 & 52.1 & 43.9 & 48.6 & 66.4 & 28.5 & 66.2 & 61.3 & 56.0 & 75.8 & 72.8 & 58.6 & 21.8 & \snd 44.9 & 42.4 & 33.0 & 51.8 & 61.9 \\
        MVFM~\cite{segre2026multi} + AnyUp~\cite{wimmer2026anyup} & 59.2 & 53.1 & 43.6 & 44.0 & 70.5 & 27.2 & 68.4 & \snd 62.1 & 52.3 & 76.0 & 71.1 & 72.1 & \snd 23.1 & 41.5 & \snd 48.4 & 30.8 & 55.6 & 62.4 \\
        \textbf{\ours{} (Ours)} & \fst 71.1 & \fst 62.0 & \fst 60.6 & \snd 56.0 & \snd 74.7 & \fst 31.6 & \fst 81.7 & \fst 72.7 & \fst 63.8 & \fst 78.9 & \fst 78.8 & \fst 88.8 & \fst 25.8 & 41.9 & \fst 51.6 & \fst 39.9 & \fst 69.2 & \fst 76.0 \\
        \bottomrule
    \end{tabular}%
    }
    \vspace{-5pt}
\end{table*}
\begin{table*}[t]
    \centering
    \caption{\textbf{Per-category part-aware grasping on PartNet-Mobility~\cite{xiang2020sapien}.}
    Target-part IoU (\%) under the protocol of Tab.~\ref{tab:part_seg_grasping} and \textbf{\S~\ref{supp:protocol_grasp}}, averaged per object over valid annotated views.
    IoU$_{16}$ and IoU$_5$ denote the category-balanced means over all 16 categories across 459 objects and over the five small-part categories in the first five category columns across 117 objects, respectively.}
    \label{tab:supp_cat_grasp}
    \vspace{-5pt}
    \setlength{\tabcolsep}{3.5pt}
    \resizebox{\textwidth}{!}{%
    \begin{tabular}{l|cc|ccccc|ccccccccccc}
        \toprule
        Methods & \rotatebox{90}{IoU$_{16}$} & \rotatebox{90}{IoU$_5$} & \rotatebox{90}{Kettle} & \rotatebox{90}{Stapler} & \rotatebox{90}{KitchenPot} & \rotatebox{90}{Bucket} & \rotatebox{90}{Dispenser} & \rotatebox{90}{Bottle} & \rotatebox{90}{Dishwasher} & \rotatebox{90}{Eyeglasses} & \rotatebox{90}{Faucet} & \rotatebox{90}{Knife} & \rotatebox{90}{Oven} & \rotatebox{90}{Pliers} & \rotatebox{90}{Refrigerator} & \rotatebox{90}{Scissors} & \rotatebox{90}{Storage furn.} & \rotatebox{90}{Suitcase} \\[1pt]
        \midrule
        \multicolumn{19}{l}{\textit{DINOv3 ViT-H+/16 backbone}} \\
        Bilinear & 72.3 & 80.2 & 88.0 & 85.5 & 76.9 & 65.4 & 85.1 & 91.5 & 34.3 & 90.6 & 82.4 & 75.1 & 55.1 & \snd 99.8 & 34.2 & 97.5 & 18.5 & 77.0 \\
        Bicubic & \snd 73.6 & \snd 81.7 & \fst 89.7 & \snd 85.9 & 78.5 & 68.4 & \snd 85.9 & \snd 91.7 & \snd 36.3 & \snd 91.6 & \snd 83.2 & \snd 76.6 & \snd 55.8 & \snd 99.8 & \snd 36.7 & 97.7 & 20.8 & 78.5 \\
        JBU~\cite{kopf2007joint} & 69.5 & 78.2 & 83.3 & 84.7 & 76.0 & 65.4 & 81.7 & 90.4 & 30.7 & 88.8 & 76.7 & 73.3 & 42.1 & 99.7 & 26.1 & 97.6 & 18.3 & 77.1 \\
        AnyUp~\cite{wimmer2026anyup} & 61.7 & 66.6 & 65.5 & 79.1 & 65.5 & 48.7 & 74.1 & 87.8 & 27.2 & 84.8 & 60.8 & 68.2 & 24.5 & 99.5 & 19.4 & 96.1 & 14.0 & 71.7 \\
        NAF~\cite{chambon2026naf} & 73.1 & 81.5 & 85.1 & 85.7 & \snd 80.8 & \snd 71.1 & 84.7 & \snd 91.7 & 34.8 & 90.5 & 79.3 & 75.2 & 51.1 & 99.6 & 34.5 & \snd 97.9 & \snd 22.5 & \snd 85.2 \\
        \textbf{\ours{} (Ours)} & \fst 78.8 & \fst 86.1 & \snd 89.3 & \fst 88.3 & \fst 84.4 & \fst 80.7 & \fst 88.1 & \fst 93.4 & \fst 37.3 & \fst 95.9 & \fst 90.6 & \fst 84.1 & \fst 63.9 & \fst 99.9 & \fst 47.4 & \fst 98.9 & \fst 32.8 & \fst 86.1 \\
        \midrule
        \multicolumn{19}{l}{\textit{DINOv2 ViT-S/14 (reg) backbone}} \\
        Bilinear & 69.9 & 74.9 & 72.4 & \snd 81.6 & 72.7 & 64.4 & \snd 83.2 & 90.6 & 35.4 & 91.1 & 74.8 & 69.8 & 55.8 & 99.5 & 34.6 & 96.7 & 18.9 & 76.2 \\
        Bicubic & \snd 70.9 & \snd 75.4 & \snd 73.5 & 81.3 & \snd 73.5 & \snd 66.0 & 82.9 & \snd 90.8 & \snd 39.3 & \snd 91.5 & \snd 75.9 & \snd 71.1 & 57.1 & \snd 99.6 & \snd 36.7 & \snd 97.0 & \snd 21.3 & \snd 76.8 \\
        AnyUp~\cite{wimmer2026anyup} & 62.7 & 67.2 & 58.6 & 76.3 & 67.8 & 61.0 & 72.4 & 88.9 & 30.4 & 87.5 & 59.1 & 65.9 & 30.2 & 99.3 & 23.7 & 95.5 & 15.2 & 71.2 \\
        FiT3D~\cite{yue2024improving} + Bilinear & 64.0 & 70.3 & 66.3 & 75.8 & 71.4 & 59.2 & 78.6 & 89.9 & 22.7 & 83.4 & 67.2 & 59.8 & 50.0 & \snd 99.6 & 26.8 & 95.2 & 9.1 & 69.1 \\
        MVFM~\cite{segre2026multi} + Bilinear & 66.2 & 71.4 & 66.4 & 79.9 & 70.3 & 58.8 & 81.5 & 89.3 & 24.8 & 86.1 & 68.0 & 60.5 & \snd 58.4 & \snd 99.6 & 32.0 & 94.9 & 14.1 & 74.9 \\
        FiT3D~\cite{yue2024improving} + AnyUp~\cite{wimmer2026anyup} & 57.4 & 60.6 & 53.2 & 67.9 & 64.0 & 51.1 & 66.9 & 87.3 & 23.4 & 77.4 & 51.5 & 55.0 & 30.2 & 99.3 & 22.0 & 93.7 & 11.0 & 63.7 \\
        MVFM~\cite{segre2026multi} + AnyUp~\cite{wimmer2026anyup} & 58.6 & 61.8 & 51.2 & 72.7 & 64.0 & 49.7 & 71.3 & 87.3 & 26.1 & 80.8 & 51.1 & 54.5 & 35.5 & 99.4 & 22.1 & 93.7 & 11.6 & 66.9 \\
        \textbf{\ours{} (Ours)} & \fst 78.2 & \fst 84.7 & \fst 87.4 & \fst 86.7 & \fst 81.4 & \fst 80.7 & \fst 87.3 & \fst 92.7 & \fst 41.2 & \fst 96.1 & \fst 88.3 & \fst 83.5 & \fst 64.7 & \fst 99.9 & \fst 44.0 & \fst 98.8 & \fst 32.8 & \fst 85.5 \\
        \bottomrule
    \end{tabular}%
    }
    \vspace{-10pt}
\end{table*}

\begin{table*}[t]
    \centering
    \small
    \setlength{\fboxsep}{1.5pt}
    \caption{\textbf{Performance across object part sizes.}
    IoU (\%) reported as \ours{} / best same-backbone baseline, binned by part point share.
    Part segmentation uses COPS~\cite{garosi20253d} without GFA on shapes with all category parts (vs.\ Bilinear, Bicubic, JBU, AnyUp, NAF on DINOv3; Bilinear, FiT3D/MVFM + Bilinear on DINOv2); grasping follows Tab.~\ref{tab:part_seg_grasping} (459 objects).
    Bottom row: \#parts or \#objects per bin (PartNetE / ShapeNetPart / Grasping).}
    \label{tab:supp_part_size}
    \vspace{-5pt}
    \setlength{\tabcolsep}{8pt}
    \begin{tabular}{ll|cccc}
        \toprule
        \multicolumn{2}{l|}{\textbf{Part segmentation}} & $<$5\% & 5--15\% & 15--40\% & $>$40\% \\
        \midrule
        \multirow{2}{*}{PartNetE} & DINOv3 & \colorbox{tabfirst}{5.1} / \colorbox{tabfirst}{5.1} & \colorbox{tabfirst}{39.5} / \colorbox{tabsecond}{36.4} & \colorbox{tabfirst}{62.4} / \colorbox{tabsecond}{58.4} & \colorbox{tabfirst}{62.9} / \colorbox{tabsecond}{61.9} \\
         & DINOv2 & \colorbox{tabfirst}{6.4} / \colorbox{tabsecond}{6.0} & \colorbox{tabfirst}{40.3} / \colorbox{tabsecond}{36.6} & \colorbox{tabfirst}{60.6} / \colorbox{tabsecond}{53.5} & \colorbox{tabfirst}{67.1} / \colorbox{tabsecond}{65.9} \\
        \multirow{2}{*}{ShapeNetPart} & DINOv3 & \colorbox{tabfirst}{7.8} / \colorbox{tabsecond}{5.0} & \colorbox{tabfirst}{47.7} / \colorbox{tabsecond}{43.1} & \colorbox{tabfirst}{69.0} / \colorbox{tabsecond}{67.6} & \colorbox{tabfirst}{66.8} / \colorbox{tabsecond}{61.6} \\
         & DINOv2 & \colorbox{tabfirst}{7.1} / \colorbox{tabsecond}{4.5} & \colorbox{tabfirst}{45.8} / \colorbox{tabsecond}{36.5} & \colorbox{tabfirst}{66.3} / \colorbox{tabsecond}{58.8} & \colorbox{tabfirst}{69.2} / \colorbox{tabsecond}{62.0} \\
        \midrule
        \multicolumn{2}{l|}{\textbf{Grasping (target part)}} & $<$5\% & 5--10\% & 10--20\% & $>$20\% \\
        \midrule
        \multicolumn{2}{l|}{DINOv3} & \colorbox{tabfirst}{56.4} / \colorbox{tabsecond}{48.7} & \colorbox{tabfirst}{88.0} / \colorbox{tabsecond}{82.5} & \colorbox{tabfirst}{90.5} / \colorbox{tabsecond}{84.9} & \colorbox{tabfirst}{94.9} / \colorbox{tabsecond}{92.0} \\
        \multicolumn{2}{l|}{DINOv2} & \colorbox{tabfirst}{56.9} / \colorbox{tabsecond}{47.7} & \colorbox{tabfirst}{85.4} / \colorbox{tabsecond}{75.8} & \colorbox{tabfirst}{89.5} / \colorbox{tabsecond}{79.8} & \colorbox{tabfirst}{94.2} / \colorbox{tabsecond}{89.8} \\
        \midrule
        \multicolumn{2}{l|}{\#parts / \#objects} & 637 / 526 / 134 & 614 / 1118 / 62 & 616 / 1064 / 99 & 987 / 1312 / 164 \\
        \bottomrule
    \end{tabular}
    \vspace{-10pt}
\end{table*}
\begin{table*}[t]
    \centering
    \caption{\textbf{Two-frame mask matching on ScanNet++~\cite{yeshwanth2023scannet++}.}
    Object-averaged IoU (\%) over all 8,589 frame pairs (\emph{IoU}), object-present pairs (\emph{Pos.}), and pairs with nonzero overlap (\emph{Succ.}).
    \emph{Tokens} uses the native token grid, \emph{Geometry only} reprojects the reference mask, and \rg{grey} rows denote unranked task-trained or per-frame oracle references.
    $^\dagger$Unseen during \ours{} training.}
    \label{tab:supp_snpp_mask}
    \vspace{-5pt}
    \begin{minipage}[t]{0.43\textwidth}
        \centering
        \footnotesize
        \textbf{(a) Upsamplers across two encoders (\%)}\\[3pt]
        \setlength{\tabcolsep}{3.5pt}
        \resizebox{\linewidth}{!}{%
        \begin{tabular}{l|ccc|ccc}
            \toprule
            \multirow{2}{*}{Upsampler}
            & \multicolumn{3}{c|}{\textbf{SAM ViT-H$^\dagger$}}
            & \multicolumn{3}{c}{\textbf{DINOv3 ViT-H+}} \\
            \cmidrule(lr){2-4} \cmidrule(lr){5-7}
            & IoU$\uparrow$ & Pos.$\uparrow$ & Succ.$\uparrow$
            & IoU$\uparrow$ & Pos.$\uparrow$ & Succ.$\uparrow$ \\[1pt]
            \midrule
            Tokens
                & \snd 70.5 & \snd 15.3 & 28.3 & 73.0 & 19.9 & 38.0 \\
            Bilinear
                & 70.1 & 14.0 & \snd 28.5 & \snd 73.5 & \snd 21.7 & \snd 41.5 \\
            AnyUp~\cite{wimmer2026anyup}
                & 69.6 & 11.7 & 28.0 & 71.9 & 15.8 & 40.6 \\
            \midrule
            \textbf{\ours{} (Ours)}
                & \fst 79.9 & \fst 44.0 & \fst 47.6 & \fst 84.4 & \fst 55.9 & \fst 60.6 \\
            \bottomrule
        \end{tabular}%
        }
    \end{minipage}\hfill
    \begin{minipage}[t]{0.55\textwidth}
        \centering
        \footnotesize
        \textbf{(b) Comparison with geometry and task-specific methods (\%)}\\[3pt]
        \setlength{\tabcolsep}{3.5pt}
        \resizebox{\linewidth}{!}{%
        \begin{tabular}{l|cc|ccc}
            \toprule
            Method & Geo. & Task tr. & IoU$\uparrow$ & Pos.$\uparrow$ & Succ.$\uparrow$ \\
            \midrule
            Geometry only (VGGT-$\Omega$)
                & VGGT-$\Omega$ & -- & 76.4 & 34.0 & 36.6 \\
            MVFM (SAM ViT-B)~\cite{segre2026multi}
                & GT pose & -- & 73.9 & 24.6 & 36.8 \\
            \textbf{\ours{} + SAM ViT-H$^\dagger$}
                & VGGT-$\Omega$ & -- & \snd 79.9 & \snd 44.0 & \snd 47.6 \\
            \textbf{\ours{} + DINOv3 ViT-H+}
                & VGGT-$\Omega$ & -- & \fst 84.4 & \fst 55.9 & \fst 60.6 \\
            \midrule
            \rg{SegMASt3R (SAM AMG)~\cite{jayanti2026segmast3r}}
                & \rg{MASt3R} & \rg{\checkmark} & \rg{79.1} & \rg{37.5} & \rg{60.7} \\
            \rg{SAM-V (10 pt.)~\cite{gong2026sam}}
                & \rg{VGGT} & \rg{\checkmark} & \rg{82.3} & \rg{50.2} & \rg{57.9} \\
            \rg{SAM 2.1-L Video (mask)~\cite{ravi2025sam}}
                & \rg{--} & \rg{\checkmark} & \rg{78.2} & \rg{34.8} & \rg{71.8} \\
            \midrule
            \rg{\textit{Best-IoU candidate per frame (oracle)}}
                & \rg{--} & \rg{--} & \rg{\textit{87.6}} & \rg{\textit{62.5}} & \rg{\textit{67.4}} \\
            \bottomrule
        \end{tabular}%
        }
    \end{minipage}
    \vspace{-5pt}
\end{table*}

\paragrapht{Part IoU on points unseen in the annotated view.}
In the part-aware grasping evaluation of Tab.~\ref{tab:part_seg_grasping}, part labels are given in only one annotated view and propagated to all observed 3D points via 1-NN feature matching, as detailed in \textbf{\S~\ref{supp:protocol_grasp}}.
Because evaluating over all observed points includes points visible in the annotated view itself, whose pooled features already incorporate their annotated-view features, \cref{tab:supp_grasp_unseen} isolates cross-view label propagation by computing target-part IoU strictly on points not visible in the annotated view.
Here and in \cref{tab:supp_cat_snp,tab:supp_cat_grasp,tab:supp_part_size}, the DINOv3 block additionally includes classical joint bilateral upsampling~\cite{kopf2007joint}, denoted as JBU.
While IoU drops for all methods on these unannotated regions, AnyUp, JBU, and the 3D-aware encoders fall below simple interpolation and NAF remains close to it.
In contrast, \ours{} achieves the highest IoU across every unseen-point setting on both backbones by a clear margin, showing more reliable part label transfer to regions occluded in the annotated view.

\paragrapht{Per-category results.}
\Cref{tab:supp_cat_snp,tab:supp_cat_grasp} report the per-category results of Tab.~\ref{tab:part_seg_grasping} for 3D part segmentation on ShapeNetPart and part-aware grasping on PartNet-Mobility, respectively.
\ours{} ranks first on 13 of the 16 ShapeNetPart categories with both backbones, and achieves the highest target-part IoU on 15 of the 16 grasping categories with DINOv3 and on all 16 with DINOv2.

\paragrapht{Performance across object part sizes.}
In the main paper, we note that detailed parts are often thinner than a single patch and prone to occlusion, which makes multi-view consistent upsampling more important (\textbf{\S~\ref{sec:part}}).
To examine how performance varies with part size, we bin the parts by their percentage of the object points and compare \ours{} with the best baseline of the same backbone in each bin (\cref{tab:supp_part_size}).
\ours{} outperforms or ties the best baseline in every bin across all three tasks and both backbones, tying only in the smallest bin on PartNetE with DINOv3, where all methods still achieve low IoU on parts covering less than 5\% of the object.
In both part-aware grasping and ShapeNetPart part segmentation, the relative IoU gain is largest on parts covering less than 5\% of the object, while in grasping the absolute gain is smallest on the largest parts covering more than 20\%.

\subsection{Two-frame mask matching}
\label{supp:feature-agnostic}

\paragrapht{ScanNet++ two-frame mask matching.}
To test wider camera baselines and frequent object absence, we further evaluate two-frame mask matching on 50 held-out ScanNet++~\cite{yeshwanth2023scannet++} validation scenes comprising 464 objects and 8,589 object-level frame pairs from 20 uniformly sampled frames per scene, following the two-frame protocol of 3AM~\cite{sun20263am}.
For each object, all feature-based methods fit the linear readout on the reference view with the largest mask, using native-grid features for \emph{Tokens} and features upsampled to $512\times512$ for the others.
MVFM~\cite{segre2026multi} uses ground-truth camera poses.
All methods share a VGGT-$\Omega$~\cite{wang2026vggt} visibility gate that predicts an empty mask whenever the reference mask does not reproject into the target view.
In \cref{tab:supp_snpp_mask}-(a), Bilinear barely changes object-present Pos.\ relative to raw tokens and AnyUp~\cite{wimmer2026anyup} trails both on both encoders, whereas \ours{} more than doubles Pos.\ on both DINOv3 ViT-H+/16 and the unseen SAM ViT-H alongside clear gains in IoU and Succ.
In \cref{tab:supp_snpp_mask}-(b), both \ours{} variants outperform direct VGGT-$\Omega$ mask reprojection and MVFM across all three metrics.
Using only a frozen encoder and a linear readout, \ours{} + DINOv3 even surpasses SegMASt3R~\cite{jayanti2026segmast3r}, ScanNet++-trained SAM-V~\cite{gong2026sam}, and SAM~2.1-L Video in both IoU and Pos.\ despite their task-specific mask decoders or matching heads, beating SAM-V on every metric and nearly matching SegMASt3R in Succ.
While SAM~2.1-L Video attains the highest Succ.\ on matched frames, frequent empty predictions under wide viewpoint shifts sharply lower its Pos.\ and IoU.
\section{Additional ablations and analyses}
\label{sec:supp_ablation}

\begin{table}[t]
  \centering
  \caption{\textbf{Ablations of local-crop supervision, geometry encoding, and multi-backbone training.}
  All variants are trained for 5k steps under the protocol of Tab.~\ref{tab:ablation_consistency} and \textbf{\S~\ref{sec:supp_proto_props}}, with the full model included for comparison.}
  \label{tab:supp_ablation_components}
  \vspace{-5pt}
  \setlength{\tabcolsep}{4.5pt}
  \resizebox{\linewidth}{!}{%
  \begin{tabular}{l|cc|ccc|cc}
    \toprule
    \multirow{2}{*}{Variant}
      & \multicolumn{2}{c|}{\textbf{Open-vocab seg.}}
      & \multicolumn{3}{c|}{\textbf{Correspondence}}
      & \multicolumn{2}{c}{\textbf{Part seg.}} \\
    \cmidrule(lr){2-3} \cmidrule(lr){4-6} \cmidrule(lr){7-8}
      & 4 views$\uparrow$ & 16 views$\uparrow$
      & Sim.$\uparrow$ & @1px$\uparrow$ & @2px$\uparrow$
      & mIoU$\uparrow$ & +GFA$\uparrow$ \\[1pt]
    \midrule
    \textbf{\ours{} (full model)}
      & \fst 67.4 & \fst 71.4
      & \snd 98.9 & \snd 32.5 & \snd 60.5
      & \fst 71.0 & \fst 73.0 \\
    \midrule
    w/o $\mathcal{L}_{\text{crop}}$
      & 27.2 & 38.4
      & \fst 99.9 & 20.9 & 49.9
      & 64.3 & 65.2 \\
    Learnable covariance embedding
      & \snd 65.3 & \snd 68.7
      & 98.8 & 31.1 & 59.8
      & \fst 71.0 & \fst 73.0 \\
    DINOv3 only
      & 65.1 & 67.7
      & 98.7 & \fst 32.6 & \fst 61.1
      & \snd 70.6 & \snd 72.9 \\
    \bottomrule
  \end{tabular}%
  }
  \vspace{-10pt}
\end{table}

\subsection{Model component ablations}
\label{sec:supp_abl_comp}

Complementing Tab.~\ref{tab:ablation_consistency}, \cref{tab:supp_ablation_components} compares the full model with three variants under the 5k-step protocol of \textbf{\S~\ref{sec:supp_proto_props}}. Each variant changes one component of the training recipe and uses the same random seed and batch order.

\begin{table*}[t]
    \centering
    \caption{\textbf{Robustness to test-time 3D geometry models.}
    4- and 16-view open-vocabulary segmentation (\%) as in Tab.~\ref{tab:open_vocab_merged}, evaluating our frozen VGGT-$\Omega$~\cite{wang2026vggt}-trained checkpoint with alternative test-time geometry sources without retraining.
    Bold denotes the main-paper default.}
    \label{tab:supp_geometry_test}
    \vspace{-5pt}
    \setlength{\tabcolsep}{4.5pt}
    \resizebox{\textwidth}{!}{%
    \begin{tabular}{l|cccc|cccc||cccc|cccc}
        \toprule
        \multirow{4}{*}{Test-time geometry}
        & \multicolumn{8}{c||}{\textbf{ScanNet}}
        & \multicolumn{8}{c}{\textbf{Replica}} \\
        \cmidrule(lr){2-9} \cmidrule(lr){10-17}
        & \multicolumn{4}{c|}{LSeg} & \multicolumn{4}{c||}{PixelCLIP}
          & \multicolumn{4}{c|}{LSeg} & \multicolumn{4}{c}{PixelCLIP} \\
        & \multicolumn{2}{c}{4 views} & \multicolumn{2}{c|}{16 views}
          & \multicolumn{2}{c}{4 views} & \multicolumn{2}{c||}{16 views}
          & \multicolumn{2}{c}{4 views} & \multicolumn{2}{c|}{16 views}
          & \multicolumn{2}{c}{4 views} & \multicolumn{2}{c}{16 views} \\
        & mIoU$\uparrow$ & Acc$\uparrow$ & mIoU$\uparrow$ & Acc$\uparrow$
          & mIoU$\uparrow$ & Acc$\uparrow$ & mIoU$\uparrow$ & Acc$\uparrow$
          & mIoU$\uparrow$ & Acc$\uparrow$ & mIoU$\uparrow$ & Acc$\uparrow$
          & mIoU$\uparrow$ & Acc$\uparrow$ & mIoU$\uparrow$ & Acc$\uparrow$ \\[1pt]
        \midrule
        \textbf{VGGT-$\Omega$~\cite{wang2026vggt} (training geometry)}
            & \textbf{55.30} & \textbf{81.39} & \textbf{56.07} & \textbf{81.80}
            & \fst \textbf{50.31} & \textbf{86.45} & \fst \textbf{51.75} & \textbf{87.06}
            & \textbf{67.25} & \textbf{90.44} & \textbf{68.48} & \snd \textbf{91.05}
            & \snd \textbf{67.93} & \snd \textbf{90.07} & \snd \textbf{70.92} & \textbf{91.07} \\
        \midrule
        VGGT~\cite{wang2025vggt}
            & 55.15 & 81.39 & 56.14 & 81.77
            & 49.15 & 86.04 & 50.69 & 86.69
            & 66.75 & 90.29 & 67.96 & 90.78
            & 67.25 & 89.63 & 69.20 & 90.54 \\
        $\pi^3$~\cite{wang2026pi}
            & \fst 55.44 & \snd 81.44 & \fst 56.37 & \fst 81.89
            & 49.77 & 86.28 & 50.92 & 86.91
            & 66.74 & \snd 90.48 & \snd 68.64 & \snd 91.05
            & 67.77 & 89.21 & 70.33 & 90.57 \\
        DA3~\cite{lin2025depth}
            & 55.09 & 81.34 & \snd 56.26 & 81.74
            & 49.85 & \snd 86.47 & \snd 51.29 & \snd 87.17
            & \snd 67.31 & 90.44 & \fst 68.67 & 90.99
            & 67.87 & 90.01 & 70.23 & \snd 91.13 \\
        GT depth and cameras
            & \snd 55.34 & \fst 81.47 & 56.15 & \snd 81.85
            & \snd 50.19 & \fst 86.62 & \fst 51.75 & \fst 87.31
            & \fst 67.53 & \fst 90.51 & 68.60 & \fst 91.13
            & \fst 69.16 & \fst 90.28 & \fst 71.50 & \fst 91.25 \\
        \bottomrule
    \end{tabular}%
    }
    \vspace{-5pt}
\end{table*}

\begin{table*}[t]
    \centering
    \caption{\textbf{Robustness to training-time 3D geometry models.}
    4- and 16-view open-vocabulary segmentation (\%) as in Tab.~\ref{tab:open_vocab_merged} for 5k-step variants trained with different geometry models, evaluated with their training geometry and with shared ground-truth geometry (\textit{+ GT geometry at test time}).}
    \label{tab:supp_geometry_train}
    \vspace{-5pt}
    \setlength{\tabcolsep}{4.5pt}
    \resizebox{\textwidth}{!}{%
    \begin{tabular}{l|cccc|cccc||cccc|cccc}
        \toprule
        \multirow{4}{*}{Training geometry}
        & \multicolumn{8}{c||}{\textbf{ScanNet}}
        & \multicolumn{8}{c}{\textbf{Replica}} \\
        \cmidrule(lr){2-9} \cmidrule(lr){10-17}
        & \multicolumn{4}{c|}{LSeg} & \multicolumn{4}{c||}{PixelCLIP}
          & \multicolumn{4}{c|}{LSeg} & \multicolumn{4}{c}{PixelCLIP} \\
        & \multicolumn{2}{c}{4 views} & \multicolumn{2}{c|}{16 views}
          & \multicolumn{2}{c}{4 views} & \multicolumn{2}{c||}{16 views}
          & \multicolumn{2}{c}{4 views} & \multicolumn{2}{c|}{16 views}
          & \multicolumn{2}{c}{4 views} & \multicolumn{2}{c}{16 views} \\
        & mIoU$\uparrow$ & Acc$\uparrow$ & mIoU$\uparrow$ & Acc$\uparrow$
          & mIoU$\uparrow$ & Acc$\uparrow$ & mIoU$\uparrow$ & Acc$\uparrow$
          & mIoU$\uparrow$ & Acc$\uparrow$ & mIoU$\uparrow$ & Acc$\uparrow$
          & mIoU$\uparrow$ & Acc$\uparrow$ & mIoU$\uparrow$ & Acc$\uparrow$ \\[1pt]
        \midrule
        VGGT-$\Omega$~\cite{wang2026vggt}
            & 55.27 & 81.38 & 56.07 & 81.76
            & 49.12 & 86.00 & 50.81 & 86.67
            & 66.93 & 90.52 & 69.01 & 91.33
            & 67.40 & 89.85 & \snd 71.36 & 91.50 \\
        \quad \textit{+ GT geometry at test time}
            & 55.30 & \fst 81.47 & 56.25 & \snd 81.80
            & 48.89 & 86.02 & 50.88 & 86.81
            & 67.23 & 90.60 & 69.30 & 91.41
            & \snd 68.95 & \snd 90.09 & \fst 71.79 & \fst 91.69 \\
        \midrule
        $\pi^3$~\cite{wang2026pi}
            & \snd 55.58 & 81.29 & \fst 56.83 & \fst 81.81
            & 49.46 & \snd 86.14 & 51.19 & 86.91
            & 67.31 & \snd 90.79 & 69.23 & \snd 91.83
            & 68.10 & 89.80 & 70.90 & 91.47 \\
        \quad \textit{+ GT geometry at test time}
            & 55.48 & 81.35 & 56.65 & 81.79
            & \snd 49.68 & \fst 86.19 & \snd 51.38 & \fst 87.12
            & 67.51 & \fst 90.81 & \fst 69.75 & \fst 91.91
            & 68.30 & 89.60 & \fst 71.79 & \snd 91.60 \\
        \midrule
        VGGT~\cite{wang2025vggt}
            & 55.47 & 81.34 & 56.66 & 81.69
            & 49.01 & 85.42 & 50.51 & 86.31
            & 67.31 & 90.30 & 68.77 & 91.08
            & 66.63 & 89.65 & 68.96 & 90.58 \\
        \quad \textit{+ GT geometry at test time}
            & \fst 55.65 & \snd 81.42 & 56.59 & 81.79
            & \fst 49.71 & 86.04 & \fst 51.46 & \snd 86.92
            & 67.90 & 90.52 & 69.46 & 91.44
            & \fst 69.17 & \fst 90.35 & 71.06 & 91.35 \\
        \midrule
        DA3~\cite{lin2025depth}
            & 55.52 & 81.27 & 56.66 & 81.61
            & 48.27 & 85.21 & 49.93 & 86.07
            & \snd 68.41 & 90.64 & 69.51 & 91.44
            & 67.20 & 88.90 & 70.25 & 90.64 \\
        \quad \textit{+ GT geometry at test time}
            & 55.46 & 81.40 & \snd 56.67 & 81.78
            & 48.43 & 85.23 & 49.99 & 86.11
            & \fst 68.46 & 90.71 & \snd 69.52 & 91.58
            & 67.77 & 89.06 & 70.59 & 91.02 \\
        \bottomrule
    \end{tabular}%
    }
    \vspace{-10pt}
\end{table*}

\paragrapht{Local-crop supervision.}
Without $\mathcal{L}_{\text{crop}}$, cosine similarity at ground-truth correspondences approaches 100\%, yet correspondence PCK and segmentation mIoU drop on all three benchmarks.
Local-crop supervision thus helps retain the feature distinctions needed for matching and segmentation.

\paragrapht{Geometry encoding.}
We replace the explicit patch extent bias $b_{\text{ext}}$ with an MLP that projects each patch's 3D covariance into an embedding added to its key features.
This substitution lowers open-vocabulary segmentation mIoU and correspondence PCK, with comparable part segmentation mIoU on ShapeNetPart.

\paragrapht{Multi-backbone training.}
Even when trained only on DINOv3 ViT-H+/16, \ours{} transfers to unseen PixelCLIP features, with Replica mIoU increasing from 4 to 16 input views.
Multi-backbone training further improves Replica mIoU at both view counts, while the DINOv3-only model achieves slightly higher correspondence PCK.

\subsection{Effect of the 3D neighborhood size \texorpdfstring{$K$}{K}}
\label{sec:supp_abl_knn}
\begin{figure}[t]
  \centering
  \includegraphics[width=\linewidth]{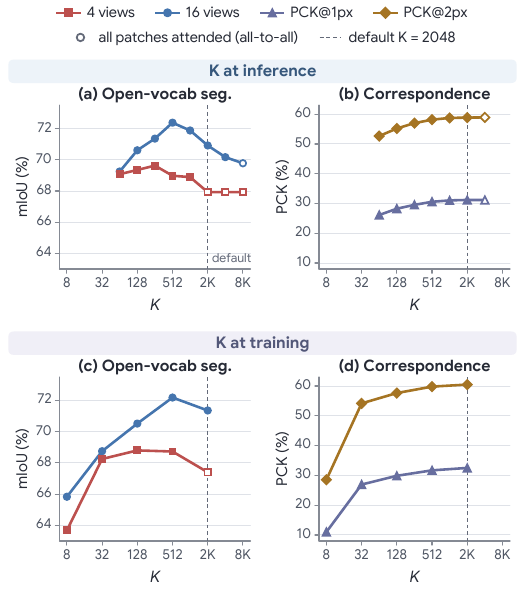}
  \vspace{-20pt}
  \caption{\textbf{Effect of the neighborhood size $K$.} (a, b)~The main checkpoint, trained with $K{=}2048$, evaluated with a different $K$ at inference. (c, d)~Models trained with $K$ for 5k steps and evaluated with the same $K$. Open-vocabulary segmentation uses PixelCLIP on Replica (mIoU); correspondence uses 4 views of ScanNet++ (PCK). Hollow markers indicate that $K$ is at least the number of patches, so every patch is attended, which equals the all-to-all setting of \cref{tab:supp_runtime}.}
  \label{fig:supp_knn}
  \vspace{-10pt}
\end{figure}
\Cref{fig:supp_knn} investigates the sensitivity of \ours{} to the 3D neighborhood size $K$ in cross-view attention, evaluating both Replica open-vocabulary segmentation with PixelCLIP and ScanNet++ 4-view correspondence with DINOv3 under the protocol of \textbf{\S~\ref{sec:supp_proto_props}}.
Hollow markers indicate settings where $K$ reaches or exceeds the total number of patches across all views, corresponding to the dense all-to-all attention baseline of \cref{tab:supp_runtime}.

\paragrapht{Inference-time neighborhood size.}
In the top row of \cref{fig:supp_knn}, we take our frozen main checkpoint trained with $K = 2048$ and vary $K$ only at inference time without retraining.
On ScanNet++ correspondence, both PCK@1px and PCK@2px improve smoothly as $K$ increases from 64 to 1024 and saturate at $K = 2048$, matching dense all-to-all attention at $K = 4096$.
On Replica open-vocabulary segmentation, performance peaks around $K = 256$ to $512$ and declines slightly when attending to all patches, indicating that restricting attention to local 3D neighbors can suppress irrelevant distant patches while avoiding dense all-to-all computation.
Across all benchmarks, we fix $K = 2048$ without per-task tuning as a single default balancing accuracy and efficiency across tasks.

\paragrapht{Training-time neighborhood size.}
In \cref{fig:supp_knn}-(c, d), we train separate models for 5,000 steps with $K \in \{8, 32, 128, 512, 2048\}$ under the ablation recipe of \textbf{\S~\ref{sec:supp_abl_comp}} and evaluate each model at its own training $K$.
Very small neighborhoods such as $K = 8$ starve each query of sufficient cross-view context, causing sharp drops in both open-vocabulary segmentation and correspondence accuracy.
As $K$ increases, correspondence improves steadily through $K = 2048$, whereas open-vocabulary segmentation peaks around $K = 128$ to $512$ and dips slightly at $K = 2048$, mirroring the inference-time trend above.

\subsection{Robustness to 3D geometry models}
\label{sec:supp_abl_geo}

\paragrapht{Test-time geometry.}
\Cref{tab:supp_geometry_test} evaluates whether our frozen checkpoint trained with VGGT-$\Omega$~\cite{wang2026vggt} generalizes zero-shot to alternative 3D geometry sources at inference time without retraining.
Under the 4- and 16-view open-vocabulary segmentation protocol of Tab.~\ref{tab:open_vocab_merged} on ScanNet and Replica, we swap only the test-time pointmaps with those predicted by VGGT~\cite{wang2025vggt}, $\pi^3$~\cite{wang2026pi}, and DA3~\cite{lin2025depth}, alongside a ground-truth depth and camera pose reference in which missing depth pixels are filled with low-weight VGGT-$\Omega$ predictions.
Across all datasets, backbones, and view counts, unseen geometry estimators maintain closely matched accuracy and consistent scaling from 4 to 16 views, exhibiting only minor variations relative to both the training geometry and ground-truth depth and cameras.
This confirms that \ours{} is not overfitted to a single geometry estimator and that off-the-shelf feed-forward pointmaps already yield near-ground-truth segmentation performance, with all four estimators staying within one mIoU point of the ground-truth geometry reference on average across the eight evaluation settings.

\paragrapht{Training geometry.}
To examine whether \ours{} depends on VGGT-$\Omega$ during training, \cref{tab:supp_geometry_train} trains separate models for 5,000 steps under the same recipe while replacing VGGT-$\Omega$ with $\pi^3$, VGGT, or DA3 as the training geometry model.
Each variant is evaluated both with its own training geometry and on shared ground-truth depth and camera poses at test time to separate the effect of training geometry from test-time reconstruction accuracy.
All four models train reliably and exhibit consistent multi-view gains from 4 to 16 views across both backbones and datasets.
While slight differences arise when each model uses its own test-time predictions, evaluating all four checkpoints on shared ground-truth geometry yields closely matched accuracy across all variants, confirming that \ours{} is decoupled from any specific geometry backbone during both training and inference.

\begin{table*}[t]
    \centering
    \caption{\textbf{Novel-view open-vocabulary segmentation from two context views.}
    mIoU and pixel accuracy (\%) on an unseen intermediate target view across 160 ScanNet and 79 Replica pairs.
    \emph{\ours{} + X render} queries target features from the RGB rendered by X while attending strictly to VFM features from the two context views.
    $^\ddagger$Uses the real target image, shown in \rg{grey} for reference.}
    \label{tab:supp_novel_view}
    \vspace{-5pt}
    \footnotesize
    \setlength{\tabcolsep}{4pt}
    \renewcommand{\arraystretch}{0.95}
    \begin{tabular}{l|cccc|cccc}
        \toprule
        \multirow{3}{*}{Methods} & \multicolumn{4}{c|}{\textbf{ScanNet}} & \multicolumn{4}{c}{\textbf{Replica}} \\
        & \multicolumn{2}{c}{LSeg} & \multicolumn{2}{c|}{PixelCLIP} & \multicolumn{2}{c}{LSeg} & \multicolumn{2}{c}{PixelCLIP} \\
        \cmidrule(lr){2-3} \cmidrule(lr){4-5} \cmidrule(lr){6-7} \cmidrule(lr){8-9}
        & mIoU$\uparrow$ & Acc$\uparrow$ & mIoU$\uparrow$ & Acc$\uparrow$ & mIoU$\uparrow$ & Acc$\uparrow$ & mIoU$\uparrow$ & Acc$\uparrow$ \\
        \midrule
        \rg{LSeg / PixelCLIP on the target image$^\ddagger$}
            & \rg{53.92} & \rg{80.48} & \rg{38.04} & \rg{82.04}
            & \rg{63.70} & \rg{88.30} & \rg{59.26} & \rg{86.52} \\
        \rg{\ours{} + target image$^\ddagger$}
            & \rg{54.33} & \rg{80.93} & \rg{47.31} & \rg{86.27}
            & \rg{64.74} & \rg{89.52} & \rg{66.98} & \rg{89.94} \\
        \midrule
        LSM~\cite{fan2024large}
            & 51.88 & \snd 80.42 & 35.80 & 78.32
            & 59.25 & 86.95 & 29.61 & 48.86 \\
        NeRF-DFF~\cite{kobayashi2022decomposing}
            & 49.55 & 77.68 & 37.03 & 80.35
            & 59.11 & 87.09 & 59.97 & 86.91 \\
        Feature-3DGS~\cite{zhou2024feature}
            & 36.45 & 79.86 & 25.27 & 79.84
            & 59.59 & \snd 88.32 & 53.74 & 85.49 \\
        C3G~\cite{an2026learning}
            & 52.10 & 79.16 & \fst 48.70 & \snd 85.51
            & 59.65 & 85.81 & 62.27 & 87.54 \\
        \midrule
        \textbf{\ours{} + LSM render (Ours)}
            & \fst 53.85 & \fst 80.69 & \snd 47.67 & \fst 85.66
            & \fst 63.67 & \fst 89.03 & \snd 63.63 & \fst 88.61 \\
        \textbf{\ours{} + C3G render (Ours)}
            & \snd 53.10 & \snd 80.42 & 46.87 & 85.33
            & \snd 61.20 & 87.35 & \fst 63.90 & \snd 88.28 \\
        \bottomrule
    \end{tabular}
    \vspace{-5pt}
\end{table*}
\begin{table*}[t]
    \centering
    \caption{\textbf{3D semantic space preservation.}
    3D linear probing (\%) as in Tab.~\ref{tab:linprobe_3d} (\textbf{\S~\ref{sec:supp_proto_3dseg}}): a linear head trained on DINOv3~\cite{simeoni2025dinov3} + Bilinear (\rg{grey} reference) is frozen and evaluated directly on lifted \ours{} features without retraining, alongside a head trained on \ours{}.}
    \label{tab:supp_feat_preserve}
    \vspace{-5pt}
    \setlength{\tabcolsep}{4pt}
    \resizebox{\textwidth}{!}{%
    \begin{tabular}{ll|ccc|ccc|cc}
        \toprule
        \multirow{2}{*}{Features} & \multirow{2}{*}{Linear head}
        & \multicolumn{3}{c|}{\textbf{ScanNet200}} & \multicolumn{3}{c|}{\textbf{ScanNet++}} & \multicolumn{2}{c}{\textbf{ShapeNetPart}} \\
        \cmidrule(lr){3-5} \cmidrule(lr){6-8} \cmidrule(lr){9-10}
        & & mIoU$\uparrow$ & mAcc$\uparrow$ & allAcc$\uparrow$ & mIoU$\uparrow$ & mAcc$\uparrow$ & allAcc$\uparrow$ & ins.\ mIoU$\uparrow$ & cat.\ mIoU$\uparrow$ \\[1pt]
        \midrule
        \rg{DINOv3 + Bilinear} & \rg{DINOv3 + Bilinear}
            & \rg{36.46} & \rg{51.35} & \rg{79.05} & \rg{39.52} & \rg{53.10} & \rg{78.94} & \rg{81.79} & \rg{80.16} \\
        \midrule
        \textbf{\ours{} (Ours)} & DINOv3 + Bilinear (frozen)
            & 36.69 & 45.57 & 79.80 & 39.56 & 47.63 & 78.60 & 81.89 & 79.11 \\
        \textbf{\ours{} (Ours)} & \ours{}
            & 38.66 & 52.25 & 80.56 & 44.25 & 57.10 & 81.28 & 82.99 & 80.69 \\
        \bottomrule
    \end{tabular}%
    }
    \vspace{-10pt}
\end{table*}

\subsection{Novel-view open-vocabulary segmentation}
\label{sec:supp_abl_nvs}

\paragrapht{Query-only novel-view transfer.}
Prior work such as Lift3D~\cite{wang2024lift3d} renders 2D model features from input views to novel viewpoints without per-scene optimization, extending zero-shot even to unseen models such as OVSeg~\cite{liang2023open}.
Although \ours{} is not trained for novel-view synthesis, it can predict clean dense features for an unseen target view when given only a rendered target RGB image on the target side.
In our evaluation, we take target RGB images rendered by LSM~\cite{fan2024large} or C3G~\cite{an2026learning}, estimate three-view geometry with VGGT-$\Omega$~\cite{wang2026vggt} from the two context views and the rendered target RGB, form target queries from the rendered RGB inside \ours{}, and draw attention keys and values strictly from the two context views.
Because no VFM is run on the target view, the same off-the-shelf RGB renderer transfers arbitrary backbones such as LSeg~\cite{li2022language} and PixelCLIP~\cite{shin2024towards} without retraining.
\Cref{tab:supp_novel_view} compares this setup on ScanNet and Replica against feed-forward LSM and C3G as well as per-scene NeRF-DFF~\cite{kobayashi2022decomposing} and Feature-3DGS~\cite{zhou2024feature}, with grey rows denoting references that use the real target RGB.

\paragrapht{Results.}
Pairing frozen \ours{} with off-the-shelf RGB renders achieves the highest score in seven of the eight ranked columns, trailing only C3G in mIoU on ScanNet with PixelCLIP.
Relative to each renderer's own semantic features, \ours{} + LSM render improves over LSM across all four settings, while \ours{} + C3G render outperforms C3G on three of the four.
Whereas the PixelCLIP baselines rely on a ScanNet-fine-tuned LSM model and a PixelCLIP feature head for C3G, \ours{} reuses the exact same RGB renders produced by each renderer's public checkpoint for both LSeg and PixelCLIP.
Notably, without observing the real target image, \ours{} + LSM render matches direct LSeg inference and clearly outperforms direct PixelCLIP inference on the real target image, while using the real target RGB as the query view surpasses direct 2D VFM inference across every metric.

\subsection{Feature property analysis}
\label{sec:supp_feat_props}

\paragrapht{Semantic space and language-alignment preservation.}
Complementing the 2D semantic preservation analysis in \textbf{\S~\ref{sec:feat_props}}, \cref{tab:supp_feat_preserve} evaluates whether \ours{} preserves the native 3D-lifted VFM feature space under the linear-probing protocol of Tab.~\ref{tab:linprobe_3d}.
On ScanNet200, ScanNet++, and ShapeNetPart, we freeze the 3D linear segmentation head trained solely on lifted DINOv3~\cite{simeoni2025dinov3} + Bilinear features and apply it directly, without retraining, to voxel features lifted from \ours{} using the exact same backbone and view counts.
Although mAcc decreases on the two scene benchmarks under zero-shot transfer, the frozen head maintains mIoU on ScanNet200 and ScanNet++ as well as instance mIoU on ShapeNetPart without retraining, confirming that \ours{} largely preserves the original 3D-lifted DINOv3 feature space.
The open-vocabulary results in \textbf{\S~\ref{sec:supp_quant_ov}} further show that \ours{} preserves alignment with language.
For both LSeg and PixelCLIP, \ours{} at 16 views improves mIoU over the corresponding single-view baseline on ScanNet and Replica while classifying pixels directly with the original text embeddings, without fitting a segmentation head.

\begin{table}[t]
    \centering
    \caption{\textbf{Number of input views for 3D part segmentation.}
    Linear probing as in Tab.~\ref{tab:linprobe_3d}, with \ours{} features lifted from $N$ nested rendered views with frozen DINOv3 ViT-H+/16.
    We report part mIoU (\%) on PartNetE and instance mIoU (\%) on ShapeNetPart.}
    \label{tab:supp_partseg_views}
    \vspace{-5pt}
    \small
    \setlength{\tabcolsep}{10pt}
    \begin{tabular}{c|cc}
        \toprule
        $N$ & PartNetE & ShapeNetPart \\
        \midrule
        2  & 47.49 & 78.67 \\
        4  & 52.88 & 81.22 \\
        6  & 56.23 & 81.88 \\
        10 & \snd 58.06 & \snd 82.46 \\
        20 & \fst 58.17 & \fst 82.99 \\
        \bottomrule
    \end{tabular}
    \vspace{-5pt}
\end{table}

\subsection{Scaling with the number of input views}
\label{sec:supp_abl_views}
\Cref{tab:supp_partseg_views} examines how the number of input views $N$ affects 3D part segmentation under the linear-probing protocol of Tab.~\ref{tab:linprobe_3d} and \textbf{\S~\ref{sec:supp_proto_3dseg}}.
We evaluate nested sets of $N \in \{2, 4, 6, 10, 20\}$ rendered views, progressing from two opposite azimuths at $N = 2$ and four azimuths at $N = 4$ to full top and bottom coverage at $N = 6$ and denser viewpoints up to $N = 20$.
For each view count, \ours{} jointly upsamples all $N$ views of frozen DINOv3 ViT-H+/16 features in a single forward pass before voxel pooling and linear head training, matching the 6-view PartNetE and 20-view ShapeNetPart settings of Tab.~\ref{tab:linprobe_3d}.
Across both benchmarks, performance improves monotonically as more views are provided, with the steepest gains emerging between $N = 2$ and $N = 6$ as additional viewpoints resolve self-occlusions around the object.
Beyond $N = 6$, accuracy continues to rise and begins to saturate after $N = 10$ on PartNetE while steadily improving through $N = 20$ on ShapeNetPart, showing that \ours{} performs strongly even under sparse multi-view inputs while effectively leveraging denser coverage when available.

\subsection{Disentangling cross-view aggregation and spatial upsampling}
\label{sec:supp_abl_onex}
Complementing the training-objective synergy study in Tab.~\ref{tab:ablation_consistency}, \cref{tab:supp_partseg_onex} isolates the inference-time contributions of cross-view aggregation and spatial upsampling on training-free 3D part segmentation under the COPS~\cite{garosi20253d} protocol of Tab.~\ref{tab:part_seg_grasping} using DINOv2 ViT-S/14 with registers.
To evaluate cross-view aggregation without learned upsampling, we run our frozen checkpoint with the output resolution set to the coarse $32 \times 32$ patch grid, denoted as \ours{} 1$\times$, and then apply the exact same bilinear interpolation used by the frozen Bilinear and MVFM~\cite{segre2026multi} + Bilinear baselines before lifting features to 3D via identical multi-view averaging.
Both ranked rows therefore aggregate features across views at patch resolution and share the same bilinear upsampling and 3D fusion pipeline.
Yet MVFM + Bilinear, which adapts the backbone with pose-conditioned cross-view layers, falls below the frozen Bilinear baseline on both ShapeNetPart and PartNetE, consistent with the semantic drift observed in Tab.~\ref{tab:feat_props}.
In contrast, \ours{} 1$\times$ + Bilinear keeps the VFM frozen and aggregates patch features across views through 3D pointmaps, outperforming both MVFM + Bilinear and the frozen Bilinear baseline on both ShapeNetPart and PartNetE.
Finally, at the same final output resolution, full \ours{} with learned spatial upsampling provides further gains over \ours{} 1$\times$ + Bilinear on both datasets.
\begin{table}[t]
    \centering
    \caption{\textbf{Cross-view aggregation without learned upsampling on training-free 3D part segmentation.}
    COPS~\cite{garosi20253d} mIoU (\%) before GFA with DINOv2 ViT-S/14 (reg) (\textbf{\S~\ref{supp:protocol_part}}).
    \ours{} 1$\times$ outputs at patch resolution before bilinear upsampling; \rg{grey} rows are from Tab.~\ref{tab:part_seg_grasping}.}
    \label{tab:supp_partseg_onex}
    \vspace{-5pt}
    \small
    \setlength{\tabcolsep}{6pt}
    \begin{tabular}{l|cc}
        \toprule
        Methods & ShapeNetPart & PartNetE \\
        \midrule
        \rg{Bilinear (frozen backbone)} & \rg{62.0} & \rg{51.5} \\
        \midrule
        MVFM~\cite{segre2026multi} + Bilinear & 58.1 & 46.1 \\
        \textbf{\ours{} 1$\times$ + Bilinear} & \fst 69.5 & \fst 52.5 \\
        \midrule
        \rg{\ours{} (Ours)} & \rg{71.1} & \rg{53.2} \\
        \bottomrule
    \end{tabular}
    \vspace{-10pt}
\end{table}

\section{Qualitative results}
\label{sec:supp_qual}

\subsection{Feature visualization}
\label{supp:qual_feature}

We encourage readers to explore the 2D and 3D feature visualizations in this subsection using the interactive HTML viewer on our project page, which also includes additional indoor, outdoor (KITTI-360~\cite{liao2022kitti}), and object scenes.

\begin{figure*}[p]
\centering
\includegraphics[width=\linewidth,height=0.9\textheight,keepaspectratio]{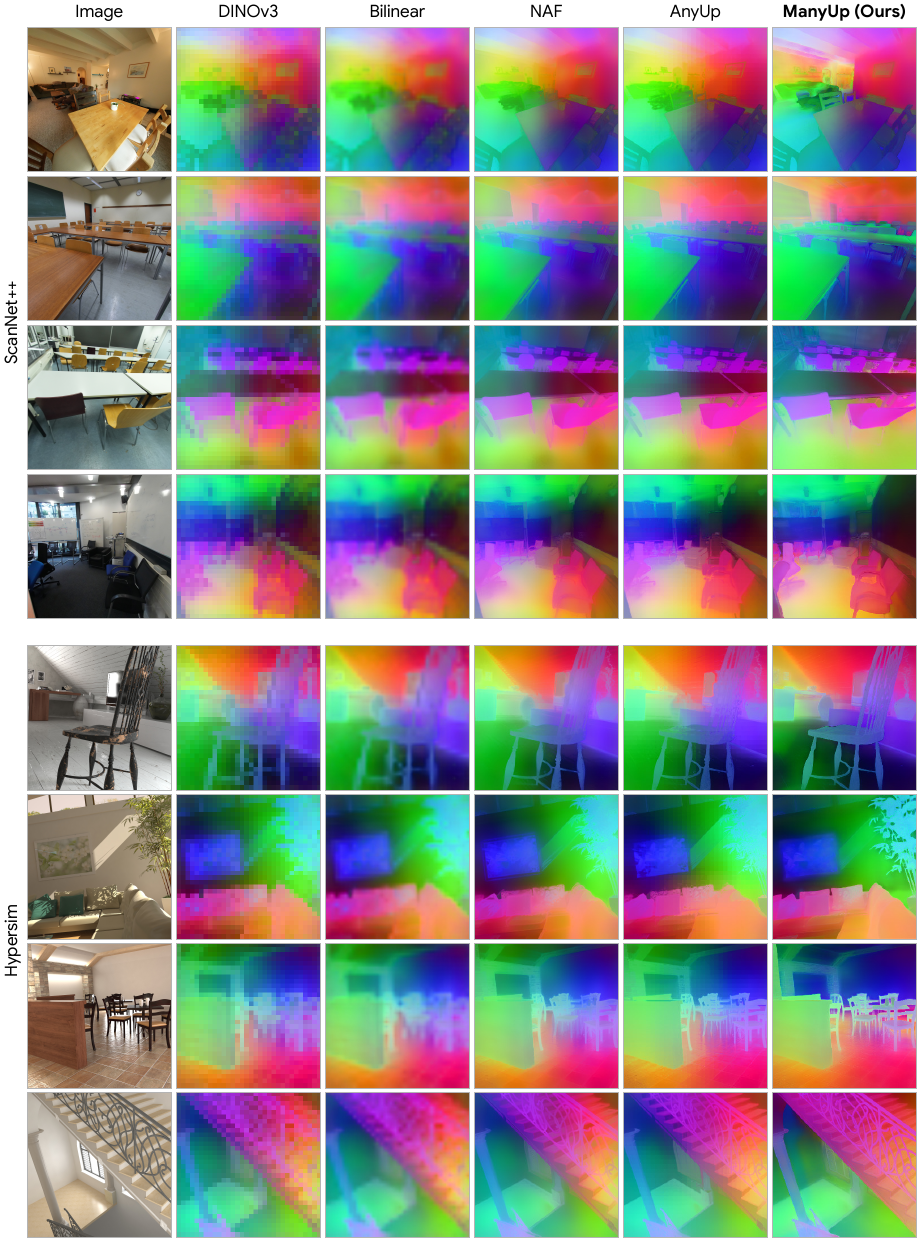}
\caption{\textbf{Qualitative comparisons of 2D upsampled features.} We visualize DINOv3 ViT-H+/16 features before and after upsampling on ScanNet++ (top) and Hypersim (bottom) using a single PCA projection per scene. Each row shows one of the input views for a different scene. Compared to the per-view upsamplers, \ours{} preserves fine details more sharply, \eg, thin plant stems and chair backs.}
\label{fig:supp_pca2d_qual}
\end{figure*}

\begin{figure*}[p]
\centering
\includegraphics[width=\linewidth,height=0.9\textheight,keepaspectratio]{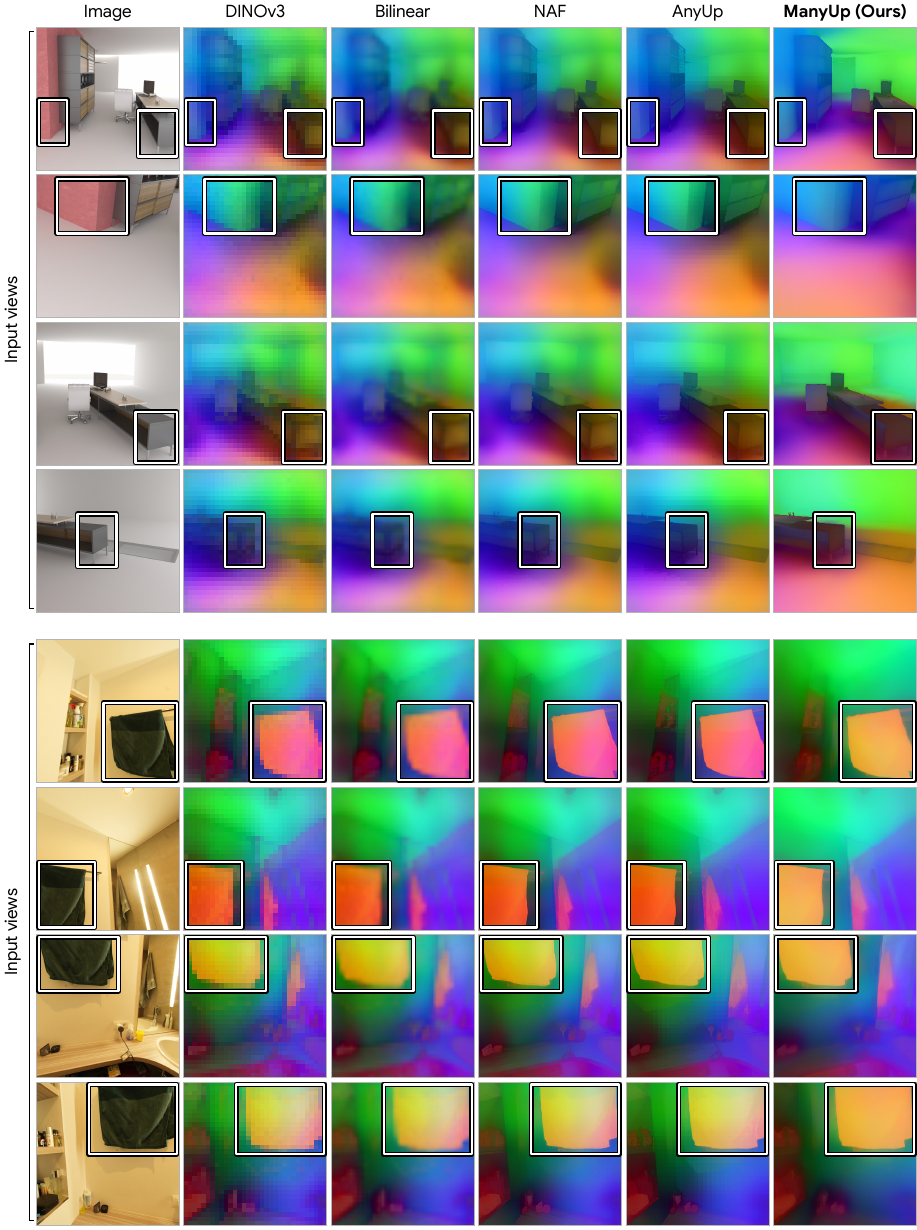}
\caption{\textbf{Multi-view consistency of upsampled 2D features.} We visualize DINOv3 ViT-H+/16 features using a single PCA projection per scene. By jointly upsampling the four input views, \ours{} produces more consistent features for the same surface across viewpoints: in the boxed regions, the partition wall and desk side in the top scene and the towel in the bottom scene keep consistent PCA colors across views, whereas their colors shift with viewpoint under per-view upsampling.}
\label{fig:supp_pca2d_mvqual}
\end{figure*}

\paragrapht{2D feature visualization.}
\Cref{fig:supp_pca2d_qual} extends the PCA visualization of Fig.~\ref{fig:qual_features}-(a) to additional indoor scenes from ScanNet++ and Hypersim.
Within each view, \ours{} resolves fine structures such as thin plant stems and chair backs more clearly than bilinear interpolation or the per-view upsamplers AnyUp and NAF.
Across views, joint upsampling with \ours{} yields more consistent features for the same physical surface than per-view upsampling, as shown in \cref{fig:supp_pca2d_mvqual}.

\begin{figure*}[t]
\centering
\includegraphics[width=\linewidth]{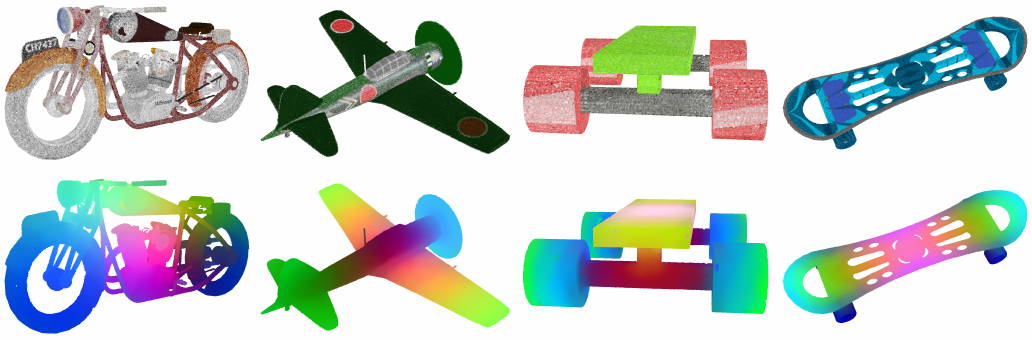}
\caption{\textbf{3D feature lifting on objects.}
The top row shows RGB point clouds of ShapeNetPart~\cite{yi2016scalable} objects.
The bottom row shows a PCA visualization of DINOv3 features lifted to the same points with \ours{}.}
\label{fig:supp_pca3d_qual_obj}
\end{figure*}

\paragrapht{3D feature lifting.}
Complementing the indoor-scene visualizations in Fig.~\ref{fig:supp_pca3d_qual}, \cref{fig:supp_pca3d_qual_obj} presents PCA visualizations of DINOv3 ViT-H+/16 features lifted to 3D objects from ShapeNetPart~\cite{yi2016scalable} following the pipeline of \textbf{\S~\ref{sec:supp_proto_3dseg}}, revealing clear boundaries between object parts.

\subsection{2D open-vocabulary semantic segmentation}
\label{supp:qual_ov}

\begin{figure*}[t]
\centering
\includegraphics[width=\linewidth]{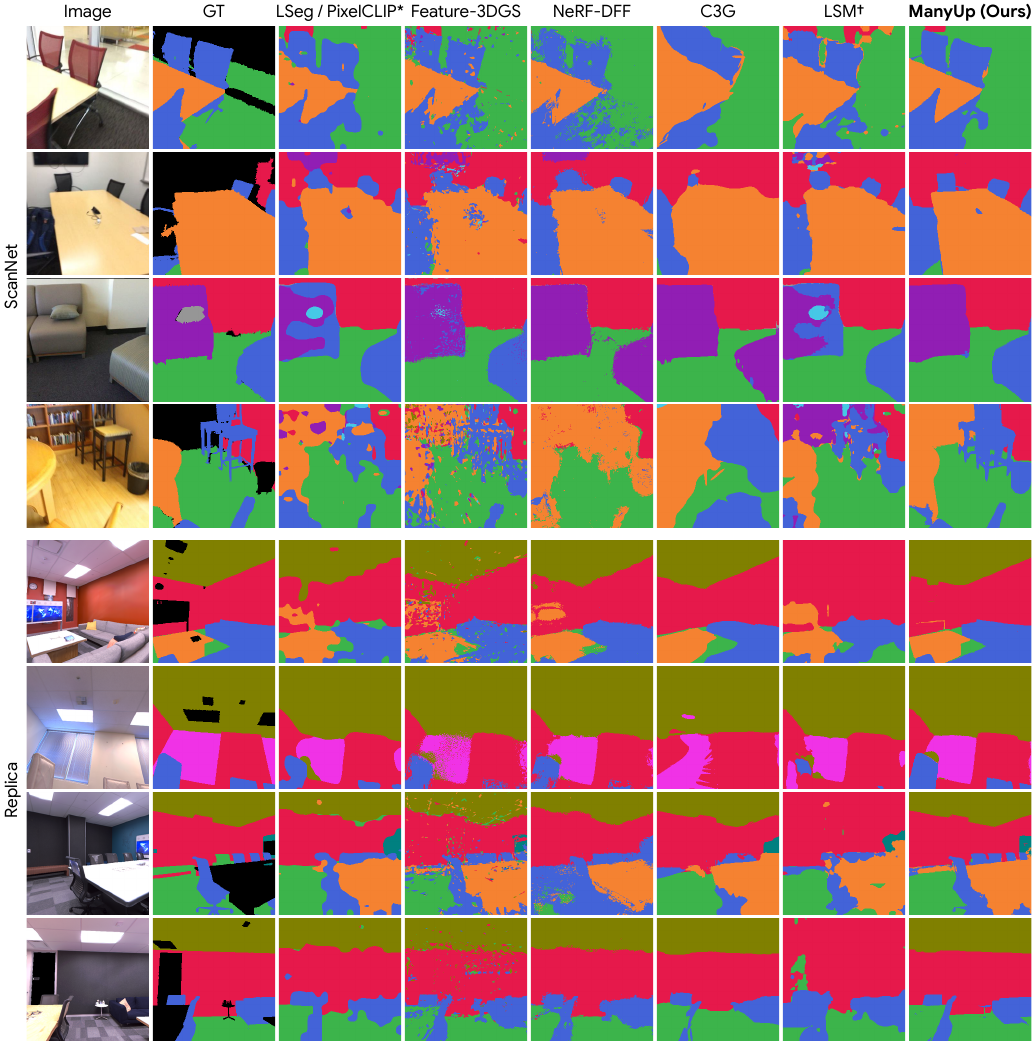}
\caption{\textbf{Qualitative results of 2D open-vocabulary semantic segmentation.}
We show results on ScanNet (top) and Replica (bottom) in the 16-view setting.
The third ScanNet row and the second Replica row use LSeg features, and all other rows use PixelCLIP features.
Compared to per-scene optimization methods (Feature-3DGS and NeRF-DFF) and feed-forward methods (C3G and LSM), \ours{} yields segmentation maps closer to the ground truth.
$^{*}$Single-view encoder prediction. $^\dagger$LSM uses two input views.}
\label{fig:supp_qual_ov_main}
\end{figure*}

\paragrapht{Multi-view segmentation.}
\Cref{fig:supp_qual_ov_main} shows qualitative results for the ScanNet and Replica experiments in Tab.~\ref{tab:open_vocab_merged}.
For both LSeg and PixelCLIP, \ours{} better separates adjacent objects and produces cleaner masks that more closely follow the ground-truth boundaries.

\begin{figure*}[p]
\centering
\includegraphics[width=0.66\linewidth]{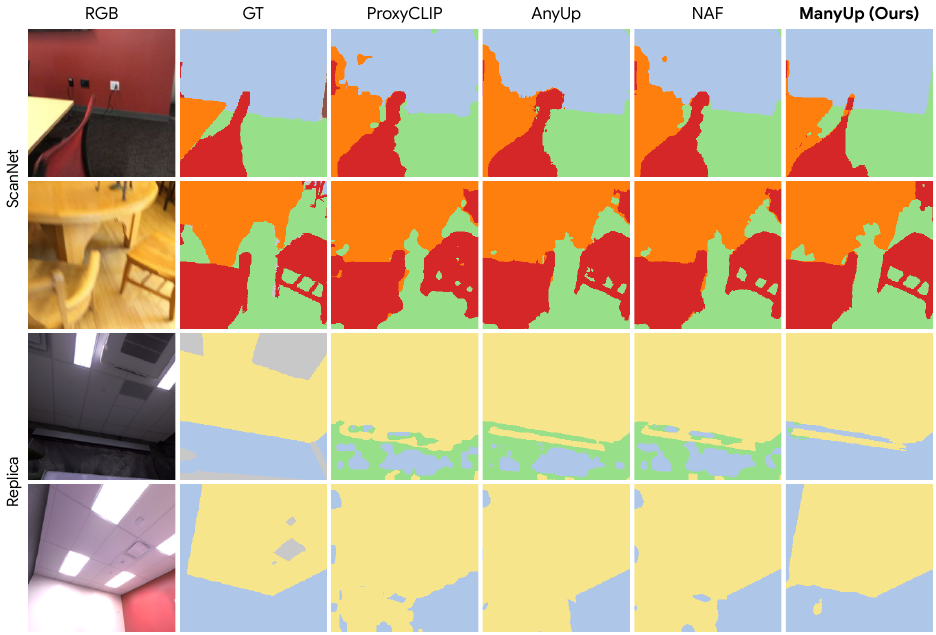}
\caption{\textbf{Qualitative results of ProxyCLIP~\cite{lan2024proxyclip}.}
Results on ScanNet (top) and Replica (bottom) in the 16-view setting, using DINOv2 ViT-B/14 (reg) as the proxy backbone.}
\label{fig:supp_proxyclip_qual}
\vspace{0.8em}
\nextfloat
\includegraphics[width=0.66\linewidth]{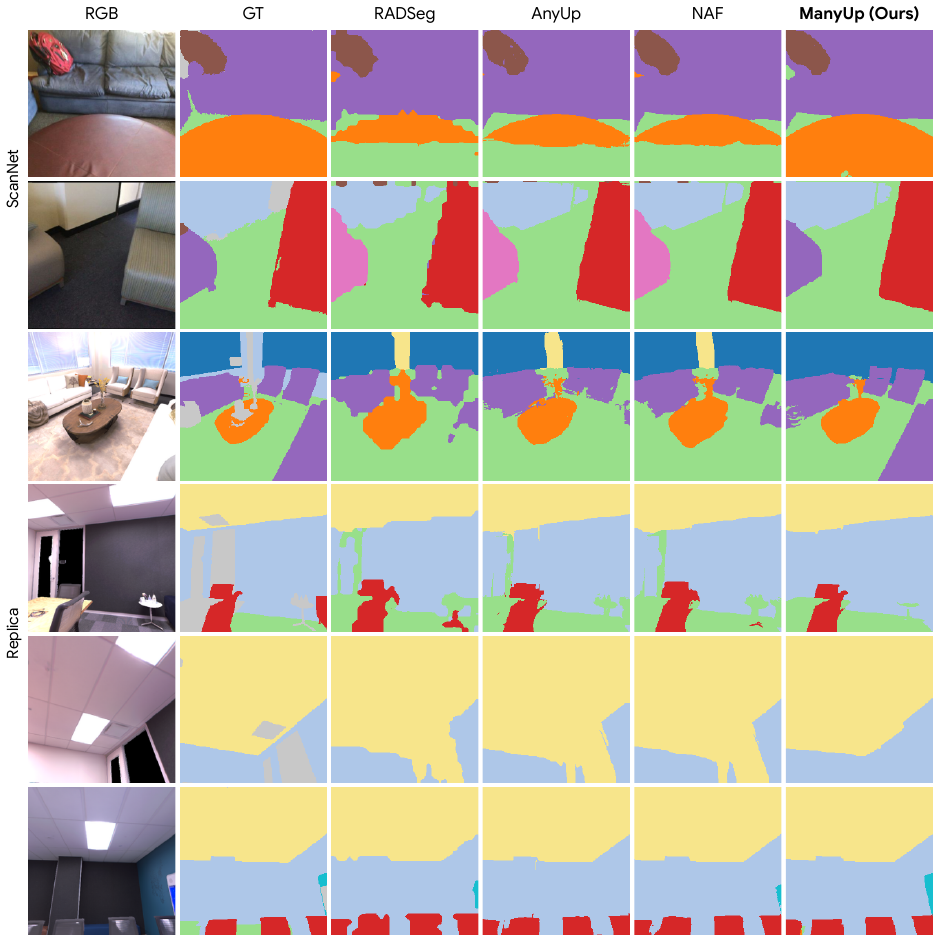}
\caption{\textbf{Qualitative results of RADSeg~\cite{alama2026radseg}.}
Results on ScanNet (top) and Replica (bottom) in the 16-view setting, using the C-RADIOv3-B backbone.}
\label{fig:supp_radseg_qual}
\end{figure*}

\paragrapht{ProxyCLIP.}
\Cref{fig:supp_proxyclip_qual} shows qualitative results for the ProxyCLIP experiment in \cref{tab:supp_proxyclip}.
Here, DINOv2 ViT-B/14 (reg) serves as ProxyCLIP's proxy backbone and was unseen during \ours{} training.
Upsampling ProxyCLIP's language-aligned features with \ours{} yields segmentation maps that more closely follow the ground-truth boundaries.

\paragrapht{RADSeg.}
\Cref{fig:supp_radseg_qual} shows qualitative results for the RADSeg experiment in \cref{tab:supp_radseg}.
RADSeg uses C-RADIOv3-B, a backbone unseen during \ours{} training.
\ours{} jointly upsamples RADSeg's features across views, yielding more accurate class predictions within objects and fewer spurious labels on surrounding surfaces.

\subsection{Part segmentation and grasping}
\label{supp:qual_part}

\begin{figure*}[p]
\centering
\includegraphics[width=\linewidth,height=0.9\textheight,keepaspectratio]{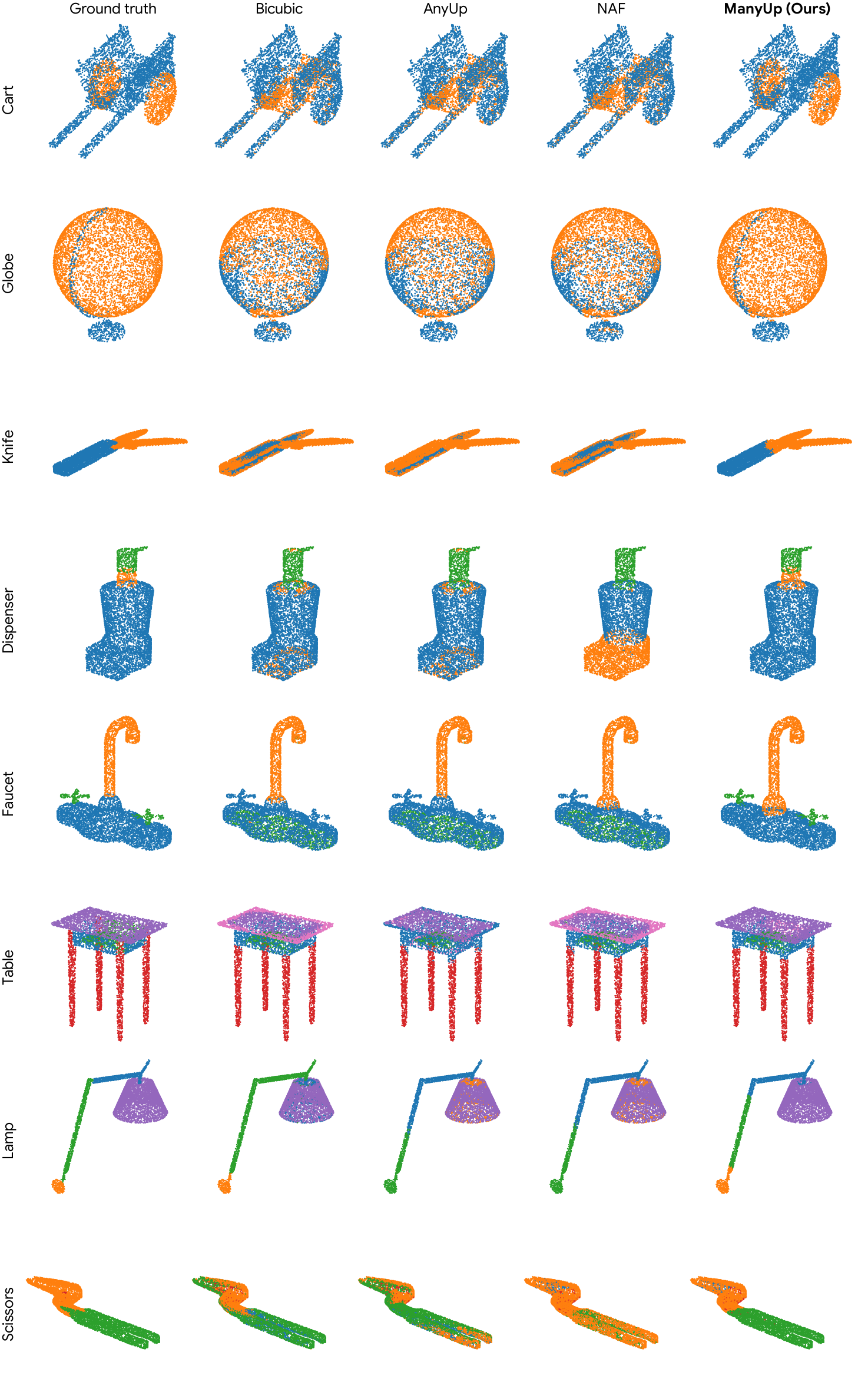}
\caption{\textbf{Qualitative results of training-free 3D part segmentation.}
On PartNetE, we use DINOv3 ViT-H+/16 under the 10-view COPS~\cite{garosi20253d} protocol without GFA. Predicted clusters are matched to ground-truth parts using the Hungarian algorithm and shown in the corresponding colors.}
\label{fig:supp_partseg_qual}
\end{figure*}

\paragrapht{Part segmentation.}
\Cref{fig:supp_partseg_qual} shows examples of training-free 3D part segmentation on PartNetE.
Compared with the per-view upsamplers, \ours{} better separates small or thin parts from adjacent regions and produces more consistent labels within larger parts.

\begin{figure*}[p]
\centering
\includegraphics[width=\linewidth,height=0.4\textheight,keepaspectratio]{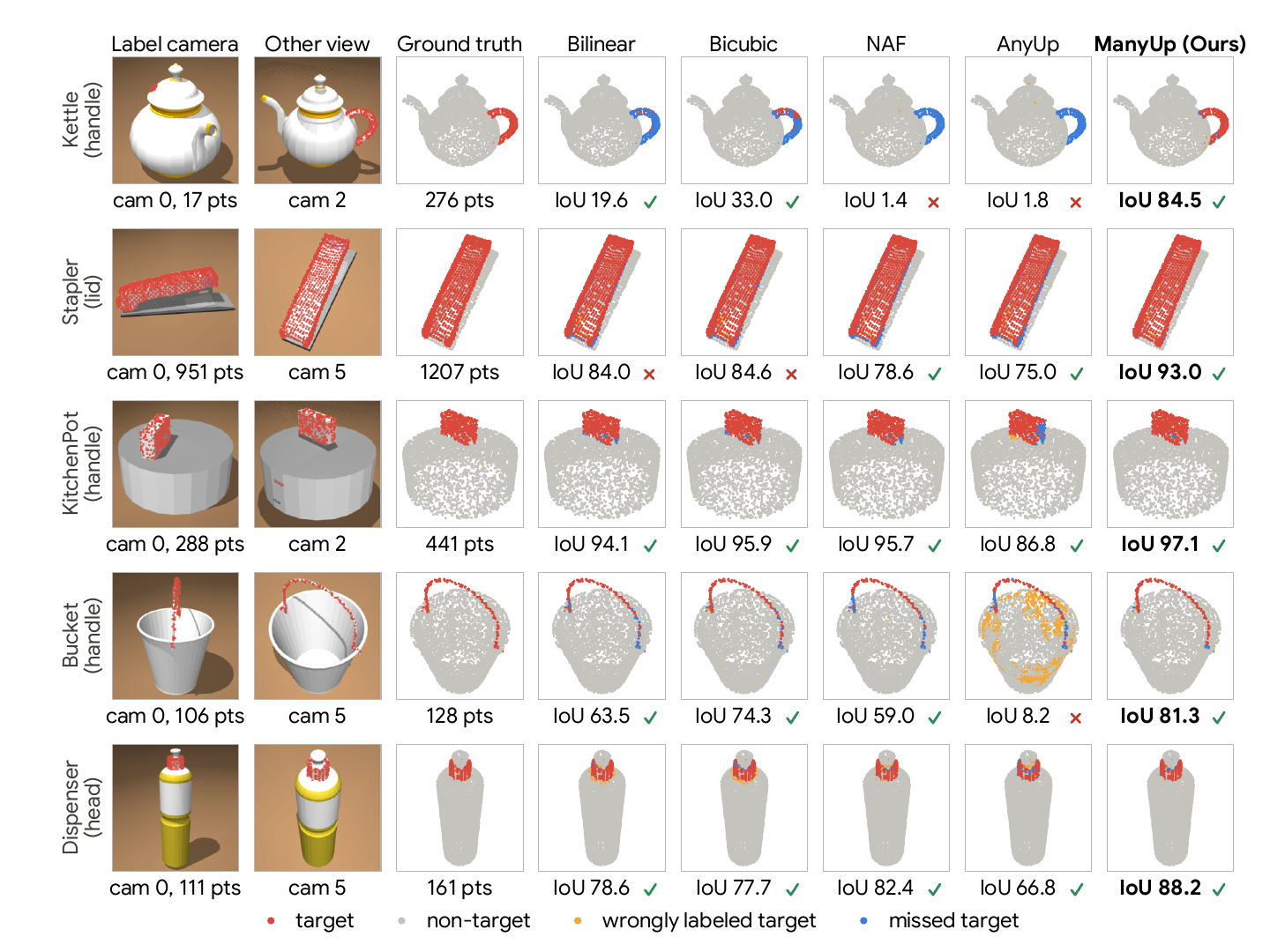}
\caption{\textbf{Part-aware grasping with DINOv3 ViT-H+/16.}
Part labels are provided only in the view shown in the first column. The point clouds are shown from the viewpoint in the second column.
In the predictions, red marks correctly identified target points, orange marks false positives, and blue marks missed target points.
\ding{51} and \ding{55} indicate success and failure on the first grasp attempt, respectively.
Compared with the baselines, the predictions from \ours{} more closely match the ground-truth target regions, including portions not visible in the annotated view.}
\label{fig:supp_grasp_dinov3}
\vspace{0.8em}
\nextfloat
\includegraphics[width=\linewidth,height=0.4\textheight,keepaspectratio]{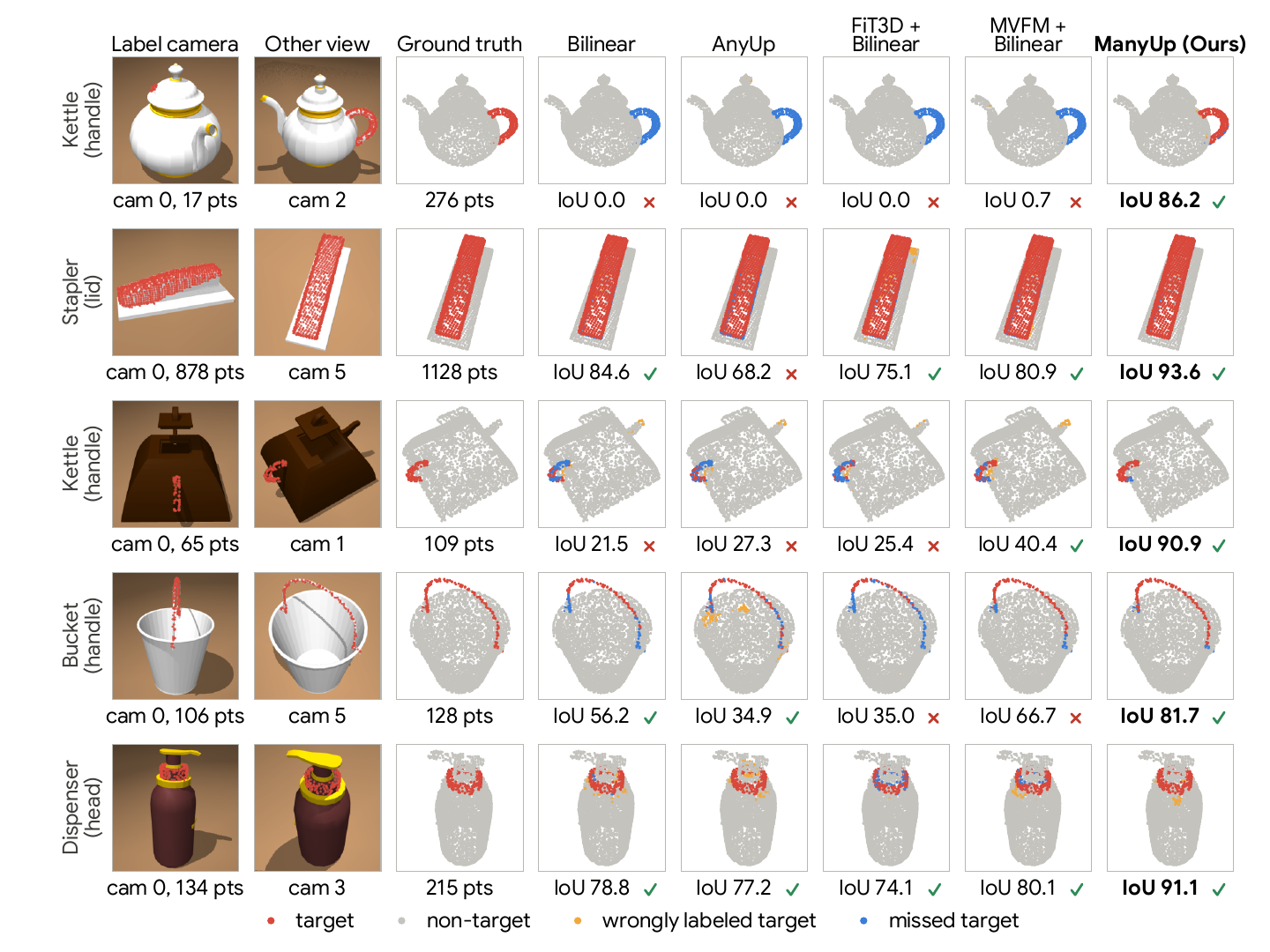}
\caption{\textbf{Part-aware grasping with DINOv2 ViT-S/14 (reg).}
The layout and colors follow \cref{fig:supp_grasp_dinov3}.
In the first row, \ours{} correctly labels most of the kettle handle in 3D even though only 17 points on the handle are visible in the annotated view.}
\label{fig:supp_grasp_dinov2}
\end{figure*}

\begin{figure*}[p]
\centering
\includegraphics[width=\linewidth,height=0.91\textheight,keepaspectratio]{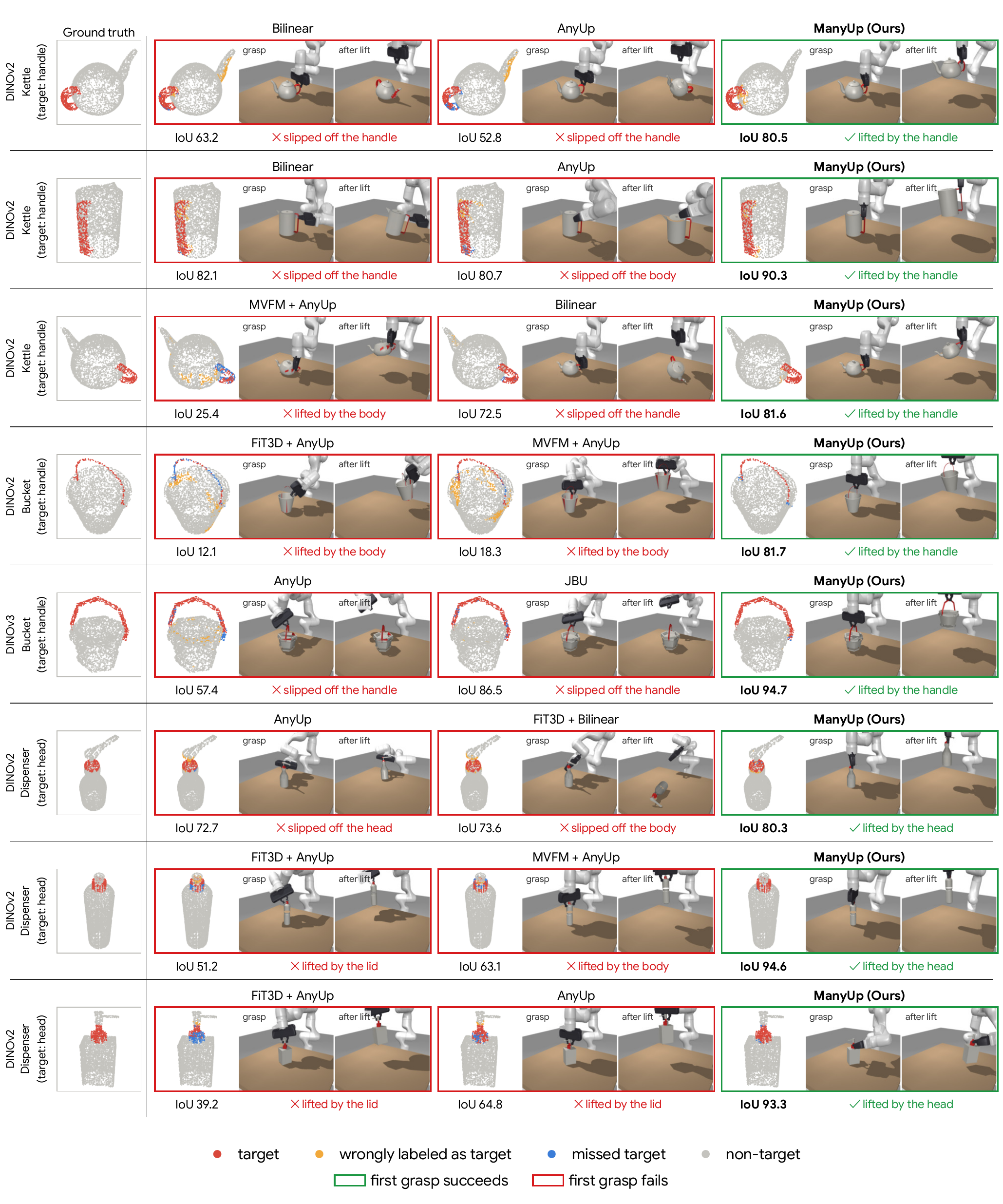}
\caption{\textbf{First-attempt grasp execution.}
Each row compares first grasp attempts on the same object using target-part predictions from \ours{} and two baselines.
The first column shows the ground-truth target part. For each method, we show the predicted target part and its IoU, the executed grasp, and the scene after the lift attempt. Green frames indicate a lift by the target part, and red frames indicate a slip or a lift by a different part.}
\label{fig:supp_grasp_combined}
\end{figure*}

\paragrapht{Part-aware grasping.}
\Cref{fig:supp_grasp_dinov3,fig:supp_grasp_dinov2} compare 3D target-part predictions on the small-part categories using DINOv3 and DINOv2, with part labels provided in a single view.
Compared with the baselines, \ours{} more closely matches the ground-truth extent of the target part, recovering regions not visible in the annotated view while limiting label leakage onto adjacent surfaces.
In the trials shown in \cref{fig:supp_grasp_combined}, grasps planned using predictions from \ours{} lift each object by its target part on the first attempt, while the baseline grasps either slip or lift it by a different part.

\subsection{Policy learning}
\label{supp:qual_policy}
\begin{figure*}[p]
\centering
\includegraphics[width=\linewidth,height=0.85\textheight,keepaspectratio]{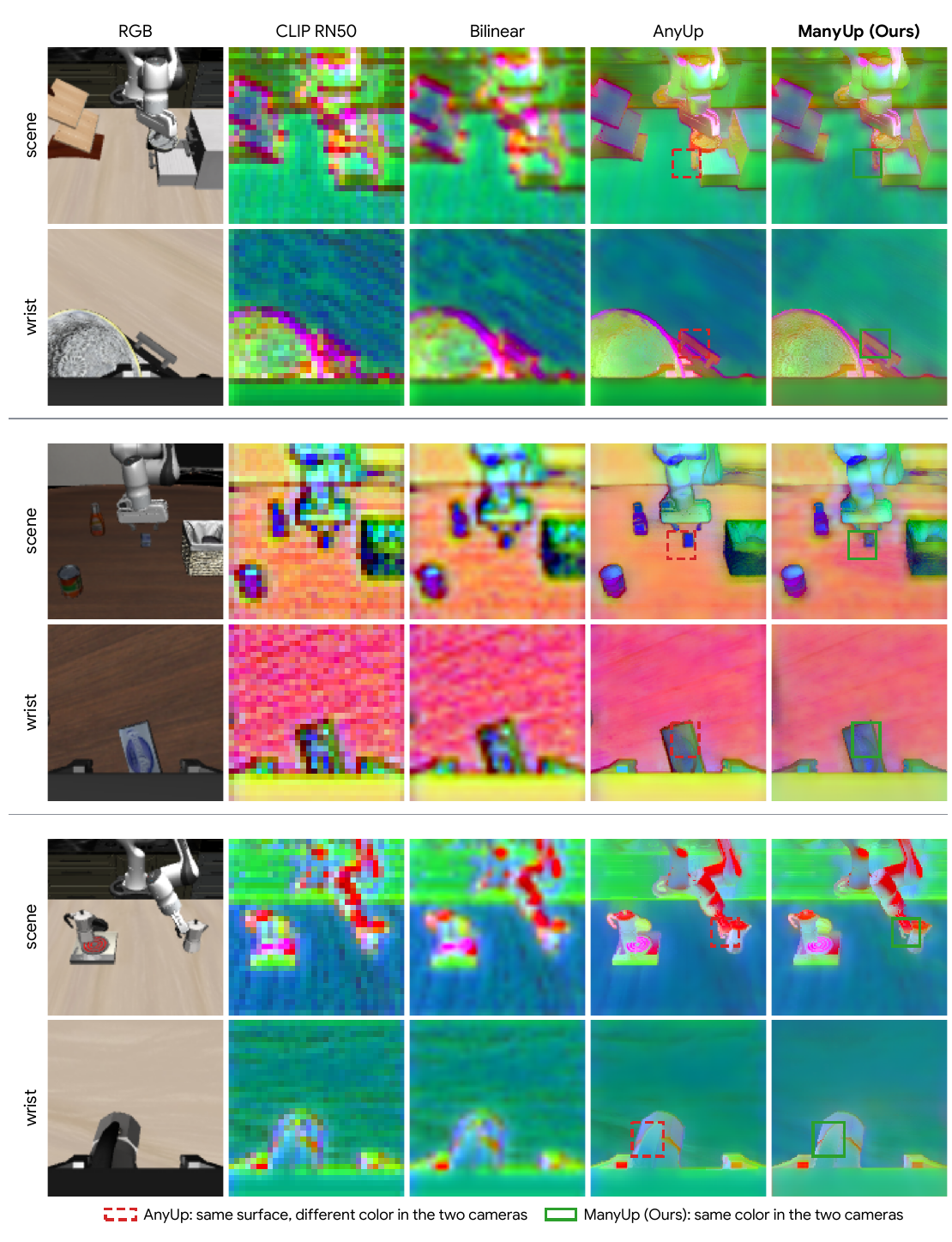}
\caption{\textbf{Cross-camera feature consistency in policy learning.}
We visualize Adapt3R's CLIP RN50 features for three LIBERO-10 training frames with overlapping scene (top) and wrist (bottom) camera views.
The feature maps are $32\times32$ at native resolution and $128\times128$ after upsampling. Within each frame, both cameras and all methods share the same PCA basis and color scale. In the boxed regions, corresponding surfaces have more similar PCA colors across cameras with \ours{} (solid green) than with AnyUp (dashed red).}
\label{fig:supp_policy_feat}
\end{figure*}

\Cref{fig:supp_policy_feat} compares the CLIP RN50 features from the scene and wrist cameras on LIBERO-10 before Adapt3R lifts them into a common 3D point cloud (\textbf{\S~\ref{supp:protocol_policy}}).
In the highlighted regions, corresponding surfaces have more similar PCA colors across views with \ours{} than with AnyUp.

\section{Limitations}
\label{sec:supp_limitation}

Because \ours{} computes upsampled features as attention-weighted averages of raw VFM tokens to preserve the native embedding space, \ours{} cannot recover concepts missed across all input views.
Although \ours{} is robust across off-the-shelf geometry estimators as shown in \textbf{\S~\ref{sec:supp_abl_geo}}, severe pointmap errors or object motion in dynamic scenes can misalign 3D neighborhoods and degrade cross-view aggregation.
Finally, associating each feature token with a local 3D patch assumes per-view 2D feature grids, which prevents directly applying \ours{} to spatiotemporally compressed representations such as video VAEs~\cite{zhao2024cv, yang2025cogvideox, wan2025wan} that jointly encode multiple frames.

\let\addtocontents\ManyUpAddToContents

\end{document}